\documentclass[11pt]{article}
\usepackage[T1]{fontenc}
\usepackage[utf8]{inputenc}
\usepackage{lmodern}
\usepackage{microtype}
\usepackage[margin=1in]{geometry}
\usepackage{amsmath,amssymb}
\usepackage{booktabs}
\usepackage{enumitem}
\usepackage[section]{placeins}
\usepackage{tabularx}
\usepackage{multirow}
\usepackage{pifont}
\usepackage[numbers,sort&compress]{natbib}
\usepackage[table]{xcolor}
\usepackage{graphicx}
\usepackage{caption}
\usepackage[colorlinks=true,linkcolor=blue!50!black,citecolor=blue!50!black,urlcolor=blue!50!black]{hyperref}
\usepackage{xurl}
\hypersetup{pdftitle={An Independent Single-Protocol Evaluation of the Bilge Turkish-First Open Models},pdfauthor={Oguzhan Katar, Emre Yilmaz, Mustafa Ulas, Ozal Yildirim},pdfkeywords={Turkish, large language models, evaluation, tokenization, machine translation, text embeddings, reproducibility}}


\makeatletter
\renewcommand\subsection{\@startsection{subsection}{2}{\z@}{-2.5ex \@plus -.8ex \@minus -.2ex}{1ex \@plus .2ex}{\normalfont\large\bfseries}}
\makeatother
\definecolor{bilgerow}{HTML}{FBDDDF}
\definecolor{bilgered}{HTML}{E30A17}

\newcommand{\cmark}{\ding{51}}
\newcommand{\xmark}{\ding{55}}
\newcommand{\RepoURL}{\url{https://github.com/oguzhankatar/bilge-eval}}
\newcommand{\NItemsLM}{72{,}901}

\newcommand{\NPairs}{120}
\newcommand{\NPairsSigPos}{21}
\newcommand{\NPairsSigNeg}{59}

\newcommand{\NPairsTR}{78}
\newcommand{\NPairsTRSigPos}{21}
\newcommand{\NPairsTRSigNeg}{22}
\newcommand{\NAgreeItems}{39{,}895}

\newcommand{\FigOverviewCaption}{Overview of the study. Red: Bilge; grey and ranges in parentheses: peers. Middle: rules that were the same for all models of a group; MT: machine translation; COMET and chrF++: translation metrics. (1) Rank of Bilge-9B among seven models on five of the 13 Turkish (TR) sets, chosen as examples of high and low ranks; the band is the 95\% rank interval for the mean of all 13 sets. TR$-$EN: mean score difference over four matched Turkish and English (EN) sets. (2) GSM8K-TR* accuracy with repetition penalty 1.1 and 1.0 (line: model card, 51.5\%); card and our scores on ARC-TR*, HellaSwag-TR* (HS), PIQA-TR* and GSM8K-TR* (GSM). Order: ranking of the four models on the card, with length-normalized scoring. (3) Tokens per word; precision and recall of token against morpheme boundaries. (4) Mean change on four tasks with basic Latin (ASCII) letters only, in percentage points (pts); ARC-TR* over three templates; needles found by context length (tokens). (5) Bits per character (BPC), test minus training texts, and change of BPC with new numbers; GSM-Symbolic-TR (GSM8K-TR* with changed numbers): accuracy with original (open) and new numbers (filled). (6) Invented entities described as real with three prompts; English pronoun for Turkish ``o'' in 40 sentences on occupations (from top: Bilge, Gemma-3, TranslateGemma, Qwen3.5; pale ends: both or neither). ECE: expected calibration error (\%), Belebele-tr / TurkishMMLU. M-ETA: manual entity translation accuracy (\%). MTEB-TR: mean over the types of Turkish embedding tasks. * Sets prepared by the publisher of Bilge.}
\newcommand{\FigPrecisionCaption}{bf16 is the 16-bit number format in which such models are commonly run; float32 is the 32-bit format used here to compute log-likelihoods. Scores are accuracies without length normalization. (a) Share of questions whose two best answer options received exactly the same log-likelihood in bf16, for nine Turkish multiple-choice tasks and seven models ($n$ from 100 to 15,980 questions per task). (b) Change of the score when float32 replaces bf16, in percentage points (pts), against the share of tied questions; each marker is one task of one model, with colours and markers as in (c), and the labels name the four Bilge-9B tasks with the most ties. (c) Mean of the largest absolute logit of each model (logarithmic scale) and the distance between neighbouring bf16 numbers at that size (bf16 step). * Turkish set prepared by the publisher of Bilge.}
\newcommand{\FigProfileCaption}{(a) Mean score on the Turkish (TR) and on the English (EN) benchmarks; the cross lines are the 95\% bootstrap confidence intervals (CI) of the two means, and the diagonal marks equal means. Bilge-9B has a mean of 65.0\% on the Turkish and 60.2\% on the English sets. (b) Rank of each model on each benchmark (1 = highest score). Bands group benchmarks written in Turkish (TR native), translated by third parties (TR translated), prepared by the publisher of Bilge (TR publisher, marked *) and in English. Lines only guide the eye within a band. Models with exactly equal scores share the better rank and are drawn side by side; this occurs three times, at rank 3 of GlobalPIQA-tr, Global-MMLU-tr and Belebele-tr.}
\newcommand{\FigPairedCaption}{Each column is one peer and each row one benchmark with $n$ items; bands group benchmarks written in Turkish (TR native), translated by third parties (TR translated), prepared by the publisher of Bilge (TR publisher, marked *) and in English (EN). A marker is the score of Bilge-9B minus the score of the peer on the same items, and its line is the 95\% paired bootstrap confidence interval; intervals narrower than the marker are hidden by it. Filled markers are significant after Holm correction over all 120 comparisons (red: Bilge-9B higher, blue: peer higher); open grey markers are not significant (n.s.), which can include intervals that exclude 0. The numbers and the bar above each peer count the benchmarks in the three classes.}
\newcommand{\FigItemsCaption}{(a) Accuracy (\%) on the nine TurkishMMLU subjects (100 questions each), sorted by the difference between Bilge-9B and the mean of its six peers. (b) Share of questions that Bilge-9B alone, among the seven models, answers correctly (right, red) or incorrectly (left, blue); the ticks are the medians of the same two shares over the peers. * marks Turkish sets prepared by the publisher of Bilge. (c) Cohen's kappa between the correct and incorrect answers of two models on 39,895 Turkish multiple-choice questions; a name labels the row to its right and the column above it. (d) Answers to 33 open questions written for this study; a filled tile is a correct answer, and sayings are proverbs and idioms. Bilge-9B answers 32 correctly. (e) Global-MMLU-tr accuracy on culturally agnostic ($n=2{,}058$) and culturally sensitive ($n=792$) questions of the annotated subset, and the difference sensitive minus agnostic with its 95\% bootstrap confidence interval. The rows are the models of (d).}
\newcommand{\FigReproCaption}{(a) Bilge-9B on the four Turkish sets of its publisher (marked *): the value on the model card and our measurement with the number of examples that is customary for the English original. Open diamonds score an answer option by its log-likelihood, filled diamonds (value printed) divide it by the option length; GSM8K-TR* is scored by exact match of the final number and has one value. On PIQA-TR* the two diamonds nearly coincide. (b) Five-shot exact match on GSM8K-TR* ($n=1{,}319$) with the repetition penalty shipped with the model and with the neutral value used in this study; the line is the model card. (c, d) Five-shot, length-normalized accuracy under three prompt templates per task, averaged over three draws of the examples, whose scores differ by at most 1.8 points. Filled: the model selects an option letter; open: the full text of the answer is scored. Circles: Turkish cue words (``Soru'', ``Cevap''); squares: English ones. The horizontal line spans the three templates.}
\newcommand{\FigTokensCaption}{(a) Left: tokens per word on 2,009 parallel FLORES+ sentences (open: English, EN; filled: Turkish, TR; the number is the Turkish value). Right: tokens of the Turkish text divided by tokens of the same text in English. Bilge-9B is at 0.92, so it encodes a text in fewer tokens in Turkish than in English. Llama-3.1-8B and Cosmos-TR-8B share one tokenizer. (b) Agreement between token boundaries and morpheme boundaries inside 390 suffixed words. Precision is the share of token boundaries that are morpheme boundaries, recall the share of morpheme boundaries that are token boundaries; grey curves connect points of equal F1, their harmonic mean. (c) The words \emph{evlerimizden} (``from our houses''), \emph{evimizde} (``in our house'') and \emph{evlikler} (\emph{ev} ``house'' with the suffixes \emph{-lik} and \emph{-ler}). The top row gives the morphemes, whose boundaries are the vertical lines; a box that covers a line joins two or more morphemes in one token.}
\newcommand{\FigMorphCaption}{(a) TurBLiMP: share (\%, rounded) of minimal pairs in which the grammatical sentence gets the higher probability (about 1,000 pairs per phenomenon). Rows are sorted by the difference between Bilge-9B and the mean of its six peers. NPI: negative polarity item; str.: structure. (b) Wug test: share of pairs in which the correct form of a suffix is preferred, on invented (nonce) roots whose vowels agree in backness (harmonic, 1,050 pairs) or not (disharmonic, 560) and on real roots (264), with 95\% Wilson confidence intervals. The lower rows show the harmonic roots by rule (150 pairs each, without intervals): vowel harmony (VH), consonant assimilation (CA), and backness or rounding of the accusative vowel. Capital letters in a suffix stand for sounds that change with the root (A: a, e; I: \i, i, u, \"u; D: d, t). (c) TurBLiMP accuracy on all 15,980 pairs, on the 9,130 pairs whose two sentences have equally many tokens for Bilge-9B, on the 3,751 pairs where this holds for every model, and on all pairs with the log-probability (log-prob.) divided by the number of tokens.}
\newcommand{\FigContamCaption}{BPC: bits per character of a text under the model; lower means that the model finds the text more likely. Lines are 95\% confidence intervals (CIs). (a) Mean BPC of test texts minus that of training texts of matched length, for GSM8K-TR* ($n=182$ each) and the English GSM8K ($n=162$ each). A value above zero means that the model finds the training texts more likely. Qwen3-8B on English GSM8K shows what a large gap looks like. (b) BPC of the GSM8K-TR* texts behind (a): box, quartiles; centre line, median; whiskers, 5th to 95th percentile. (c) Change of BPC when the numbers in 175 test questions are replaced, with new numbers of the same roundness (filled, with CI) or without this constraint (open). (d) Accuracy on 160 GSM8K-TR* problems with original (open) and new (filled) numbers, and the change in percentage points. * Turkish set prepared by the publisher of Bilge.}
\newcommand{\FigAsciiCaption}{ASCII folding writes \c{c}, \u{g}, \i, \"o, \c{s}, \"u as c, g, i, o, s, u (ASCII: basic Latin characters only). (a) Accuracy of the 8--9B base models on original (clean) and folded questions ($n=900$, 900, 2{,}490 and 500 from left to right). In the panel of Belebele-tr, the line of Llama-3.1-8B lies under that of Bilge-9B. Red text and whiskers: change of Bilge-9B in points with its paired bootstrap 95\% confidence interval. (b) Tokens per word on 200 Belebele passages before and after folding; numbers give the ratio. Cosmos-TR-8B and Llama-3.1-8B share a tokenizer. (c) Change of the main score of seven embedding models, in points, on five tasks of the Massive Text Embedding Benchmark when all texts are folded (purple: lower, green: higher). STS22 measures semantic textual similarity. (d) Increase in tokens per word from (b) against the mean change in accuracy ($\Delta$, in percentage points, pts) over the four benchmarks of (a).}
\newcommand{\FigNiahCaption}{One short Turkish statement (the needle: a city, a numeric code or a colour) is placed at one of ten depths in Turkish text, and the model is asked for it, which gives 30 trials per model and length; trials with the same needle are not independent. Lengths are nominal (k: thousand) and counted with each model's own tokenizer; the actual texts are up to 5\% shorter. (a) Needles found. ``Window'' is the maximum context of the model in tokens; ``--'' means that the length exceeds it. Gemma-2-9B, GLM-4-9B and Cosmos-TR-8B have a window of 8{,}192 tokens and were not tested. For Bilge-9B at 39k, 20 of 30 is 67\% (Wilson 95\% confidence interval 49--81\%). (b) Mean number of Turkish words in the text against its actual length in tokens; numbers give the value at the longest length tested. (c) The 180 trials of Bilge-9B by needle, length and depth (0\%: start of the text, 100\%: end), with the number found out of 60 above each block.}
\newcommand{\FigCalibCaption}{Five-shot prompts, 900 questions per benchmark. The probability of an option is the softmax over the log-likelihoods of all options, and confidence is the probability of the chosen option. (a, b) Accuracy against mean confidence in ten equal-width confidence bins for the 8--9B base models; bins with fewer than 20 questions are omitted. Points on the diagonal are perfectly calibrated, points below it are overconfident. Red text: expected calibration error (ECE, the mean distance between confidence and accuracy over the bins, weighted by their number of questions) of Bilge-9B. (c) ECE with bootstrap 95\% confidence intervals (CI) over questions; lower is better. Filled markers: Belebele-tr, open markers: TurkishMMLU.}
\newcommand{\FigFabCaption}{Each model described 35 real and 35 invented entities after a few worked examples. (a)--(c) Share of invented entities that the model described as if they were real against the share of real entities that it declined to describe, for three sets of examples in the prompt: the original examples (prompt A), new examples (prompt B) and the original examples in reversed order (prompt C). Lower is better on both axes; lines are 95\% Wilson confidence intervals. (d) Balanced accuracy for the three prompts: the mean of the share of invented entities not described and the share of real entities not declined. The horizontal line marks chance (50\%); markers are shifted slightly sideways so that equal values stay visible.}
\newcommand{\FigMTCaption}{(a, b) Bilge-27B-tr minus each peer (marker and colour as in the top legend) in chrF++ (character $n$-gram F-score with word bigrams) and in COMET (a learned metric, wmt22-comet-da; differences times 100), with paired bootstrap 95\% confidence intervals (CIs) over sentences. In the red area Bilge is higher; open markers: the CI contains 0. Gemma-3-27B-it is the instruction-tuned Gemma~3. en: English, tr: Turkish. Sets: WMT18 news (3{,}000 sentences per direction), FLORES+ devtest (1{,}012) and the entity-aware set EA-MT (1{,}375). (c) M-ETA, the share of EA-MT sentences whose named entity is translated as in the reference list, with Wilson 95\% CIs. (d) English pronoun chosen for the genderless Turkish pronoun ``o'' in all 57 sentences that do not state the gender (40 on occupations, 17 on activities and properties); he/she: both given, none: neither ``he'' nor ``she'' (1 for Gemma-3-27B-it, 2 for TranslateGemma-27B, not numbered). No output uses ``they''. (e) The same per sentence: 20 occupations in two templates (a: ``O bir doktor.'', b: the same person also loves the job) and 17 activities and properties.}
\newcommand{\FigEmbCaption}{Main scores (0--100, higher is better) on the 15 Turkish tasks of the Massive Text Embedding Benchmark (MTEB). (a) Mean score per task type and, on the grey band, the mean of the five type means; markers are shifted vertically within a row only for legibility. Classification covers seven tasks, retrieval five and the other types one each; STS: semantic textual similarity. (b) Score per task, grouped by type in the order of (a). Colour: difference to the median of the seven models on that task (green above, purple below, saturated at $\pm$10 points). XNLI is the pair classification task and STS22 the STS task; const.\ court violation: decisions of the Turkish Constitutional Court. (c) Mean of the type means against model size in billions (B) of parameters, log scale. Short names: Emb, embedding; mE5-large-inst, multilingual-e5-large-instruct; TR-E5-large, turkish-e5-large; EmbGemma, EmbeddingGemma.}

\title{An Independent Single-Protocol Evaluation\\ of the Bilge Turkish-First Open Models}
\author{Oguzhan Katar$^{1,*}$\qquad Emre Yilmaz$^{2}$\qquad Mustafa Ulas$^{3}$\qquad Ozal Yildirim$^{1}$\\[6pt]
\small $^{1}$Department of Software Engineering, Faculty of Technology, Firat University, Elazig, T\"urkiye\\
\small $^{2}$Enocta, Istanbul, T\"urkiye\\
\small $^{3}$Department of Artificial Intelligence and Data Engineering, Faculty of Engineering,\\
\small Firat University, Elazig, T\"urkiye\\[4pt]
\small $^{*}$Corresponding author: \href{mailto:okatar@firat.edu.tr}{okatar@firat.edu.tr}}
\date{December 2026}

\begin{document}
\microtypesetup{protrusion=false,expansion=false}
\maketitle

\begin{abstract}
Bilge is a family of open-weight Turkish-first models released in December 2026 by B\.ILGEM, the informatics and information security research centre of the Scientific and Technological Research Council of T\"urkiye. We evaluate its three downloadable models, a 9-billion-parameter base model, a 27-billion-parameter translation model and a 1.3-billion-parameter embedding model, against open peers under one protocol. The base model is compared with six peers on 13 Turkish and 7 English benchmarks (\NItemsLM{} questions per model) with identical prompts, 32-bit scoring and paired tests corrected for multiple comparisons. Bilge-9B-base has the highest accuracy on Turkish grammatical minimal pairs by total sentence probability (95.4\%), ranks first or second on four commonsense and completion sets, two of them prepared by its publisher, and needs 1.41 tokens per Turkish word against 2.15 to 2.54 for its peers. It ranks fourth of seven on the Turkish average (65.0\%; 95\% rank interval 3 to 5) and seventh on the English average (60.2\%). On four matched tasks it scores on average 0.9 points lower in Turkish than in English (fourth and seventh of seven), whereas its peers score 9 to 16 points lower. The order of the models on its model card is reproduced with length-normalized scoring of the full answers, but not when one set is presented with option letters, and few-shot mathematics in Turkish requires switching off the shipped repetition penalty. The training split of one publisher set is more familiar to the model than the test split. The translation model renders 44.1\% of entity names correctly on a publisher set, against 32.9 to 36.4\% for its peers, and the embedding model is in a leading group of four among seven on 15 Turkish tasks. We suggest steps for the next versions and derive lessons for evaluating language-specific models. Prompts, results and scripts accompany the paper.
\end{abstract}


\section{Introduction}\label{sec:intro}

Turkish is an agglutinative language with productive suffixation, vowel harmony and flexible constituent order~\citep{oflazer1994,goksel2005turkish}, and it is spoken by more than eighty million people~\citep{coltekin2023resources}. Many open language models read it through tokenizers built mainly for other languages. The same content then needs more tokens in Turkish than in English, $1.4$ to $1.6$ times as many for the other open models measured in this study, which raises the cost of every query and shortens the usable context~\citep{petrov2023unfairness,ali2024tokenizer}. Like most languages outside the few with abundant resources~\citep{joshi2020state}, Turkish has also been served by fewer models and benchmarks than English~\citep{kesgin2024cosmosgpt,safaya2022mukayese,coltekin2023resources}. A national effort to build Turkish-first models can address both points at once: it can offer models that handle the language well, and models that need fewer tokens, and therefore less computation, to do so.

In December 2026 the Informatics and Information Security Research Center (B\.ILGEM) of the Scientific and Technological Research Council of T\"urkiye (T\"UB\.ITAK) released the first open models of such a family, Bilge~\citep{bilge2026}. Here, open means that the weights can be downloaded and used under a published licence; the full training data are not public, although the publisher shares several text collections. Bilge-9B-base is a base model with $9$ billion parameters, trained from scratch on Turkish, English, mathematics and code data with its own tokenizer. Bilge-gemma3-27B-translate continues the pretraining of Gemma~3~\citep{gemma3} and is specialized for translation between English and Turkish. Bilge-embedding-1B turns Turkish text into vectors for search and classification. The release reports four Turkish accuracies for the base model, two translation scores and an average over Turkish embedding tasks, each next to the scores of other open models, and a number of tokens per word next to that of a widely used tokenizer. It also states that the models are open so that the results can be tested independently~\citep{bilge2026}. This paper takes up that invitation.

A model card reports the performance and the intended use of a model~\citep{mitchell2019modelcards}, usually under conditions chosen by its developer. Evaluations by outsiders can prompt improvements~\citep{raji2019actionable} and complement those made by the developer~\citep{raji2020closing}. Small changes in the prompt format, the order of the options or the scoring rule can move multiple-choice scores by many points and change the order of models~\citep{sclar2024,alzahrani2024benchmarks,zheng2024mcq}, and benchmark items may have been seen in training~\citep{sainz2023contamination,golchin2024timetravel,oren2024proving}. Shared protocols, uncertainty estimates and documented data make results easier to compare and to build on~\citep{liang2023helm,biderman2024lessons,gebru2021}. Such evidence is especially useful for a publicly funded model family that is offered to institutions, companies and researchers as a foundation for their own applications.

\begin{figure}[!h]
\centering
\includegraphics[width=\linewidth]{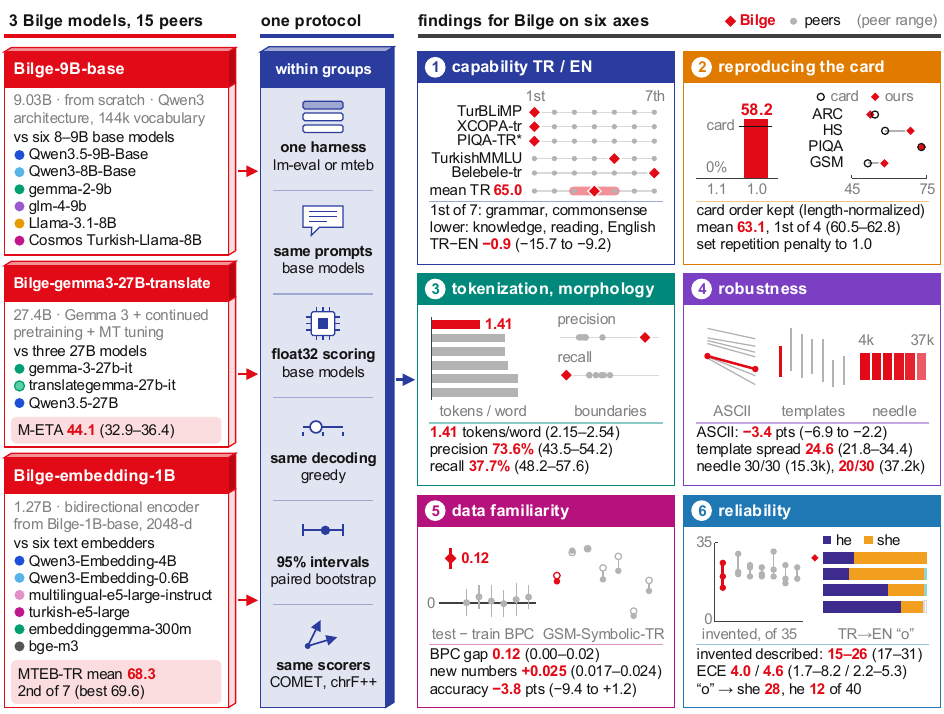}
\caption[Overview of the study]{\FigOverviewCaption}
\label{fig:overview}
\end{figure}

In this study, we ask three questions. How does Bilge compare with open models of its size when every model is run in the same way? Which results of the release can be reproduced, and under which settings? What does a Turkish-first design change beyond accuracy, and what do the answers suggest for the next versions and for the evaluation of language-specific models in general? Figure~\ref{fig:overview} summarizes the study and its main findings. The contributions are as follows.
\begin{enumerate}[leftmargin=*,itemsep=2pt]
\item We compare Bilge-9B-base with six open base models of $8$ to $9$ billion parameters on $13$ Turkish and $7$ English benchmarks, with identical prompts, few-shot examples and decoding. Every difference is reported with a paired bootstrap interval and an exact or permutation test, corrected over all \NPairs{} comparisons, and the averages come with rank intervals.
\item We test which results of the release can be reproduced. We rerun the four Turkish sets of the model card for all models, repeat the translation evaluation on the same data, and examine how the results depend on the scoring rule, the question format, the repetition penalty and the numerical precision.
\item We run diagnostic experiments that help to explain the scores: tokens per word and reading speed, agreement between token and morpheme boundaries, $16$ grammatical phenomena, a test of suffixation on invented roots, familiarity with benchmark texts, Turkish typed without its special letters, prompt templates, retrieval from long contexts, calibration, and the description of real and invented Turkish entities.
\item We evaluate the translation model against three $27$-billion-parameter peers on five test sets, including entity names and the English pronoun chosen for the genderless Turkish pronoun ``o'', and the embedding model against six embedding models on $15$ Turkish tasks.
\item We translate the findings into recommendations for users, suggestions for the next versions of Bilge and lessons for evaluating language-specific models, and we make the prompts, probe sets, per-question results and scripts available so that later versions can be placed on the same scale.
\end{enumerate}

\section{Related work}\label{sec:related}

\subsection{Turkish language models and benchmarks}
Before Bilge, open Turkish generative models were mostly obtained in two ways. The first is to continue the pretraining of an existing open model on Turkish text, as in the Cosmos Turkish-Llama models~\citep{kesgin2024cosmos} and in part of the Hamza family~\citep{acikgoz2024hamza}. The second is to train a smaller model from scratch, as for cosmosGPT~\citep{kesgin2024cosmosgpt}, the encoder--decoder model TURNA~\citep{uludogan2024turna} and Kumru~\citep{kumru}. Industrial models such as Trendyol LLM have been published through model cards~\citep{trendyol2024llm}.

Turkish evaluation has moved from translated benchmarks towards native ones. Mukayese collected early standard tasks~\citep{safaya2022mukayese}, and \c{C}\"oltekin et al.\ surveyed Turkish language resources and their gaps~\citep{coltekin2023resources}. TurkishMMLU gathers multiple-choice questions written for the Turkish high-school curriculum~\citep{yuksel2024turkishmmlu}; TR-MMLU~\citep{bayram2025trmmlu} and, for several Turkic languages, TUMLU~\citep{isbarov2025tumlu} follow the same idea. INCLUDE collects regional exams in $44$ languages~\citep{romanou2025include}, the non-parallel part of Global PIQA contains everyday commonsense items written by speakers of each language~\citep{globalpiqa2025}, and TurBLiMP provides minimal pairs for $16$ grammatical phenomena of Turkish~\citep{basar2025turblimp}. Cetvel and TurkBench combine many Turkish tasks into suites and compare many models on them~\citep{er2025cetvel,toraman2026turkbench}; the present study instead follows one model family in depth and adds the reproduction of its release, the numerical precision of scoring, familiarity with the data, and robustness. Turkish is also part of multilingual suites~\citep{hu2020xtreme,ahuja2023mega} and of XNLI, XCOPA, XQuAD, Belebele and Global-MMLU~\citep{conneau2018xnli,ponti2020xcopa,artetxe2020xquad,bandarkar2024belebele,singh2025globalmmlu}, whose items are translated. Global-MMLU additionally marks questions that depend on cultural knowledge; most of these concern Western culture~\citep{singh2025globalmmlu}. Comparable native suites exist for Chinese, Korean, Arabic and Indonesian~\citep{li2024cmmlu,son2025kmmlu,koto2024arabicmmlu,koto2023indommlu}. We use the benchmarks above that are available in a common evaluation harness, together with the four Turkish sets prepared by the publisher of Bilge.

\subsection{Tokenization and morphology}
The number of tokens needed for a word or for the same content varies widely across languages~\citep{rust2021tokenizer,petrov2023unfairness} and affects cost, latency and the effective length of the context~\citep{petrov2023unfairness,ali2024tokenizer}. For Turkish, Toraman et al.\ compared character, subword, morphological and word-level tokenizers~\citep{toraman2023tokenization}. Subword units often cut across morpheme boundaries, and the size of this effect depends on the segmentation method~\citep{bostrom2020bpe,mielke2021tokenization}. How much the agreement with morphemes matters for a model is an open question. Arnett and Bergen found that the morphological alignment of tokenizers does not explain why models perform worse on morphologically complex languages~\citep{arnett2025morphology}. Ba\c{s}ar and Bisazza, who segmented $400$ Turkish words with five tokenizers, found only a loose relation between alignment and grammatical accuracy~\citep{basar2026morphology}. Bayram et al.\ proposed measures for Turkish tokenizers, among them the share of tokens that are valid words and the share that are meaningful units such as roots and morphemes~\citep{bayram2025tokenization}. Turkish is also often typed without its special letters, and restoring them is a task of its own~\citep{adali2014diacritic,ozge2022diacritics}.

Whether a model applies morphological rules productively, beyond the forms it has seen, can be tested with invented words in the tradition of the wug test~\citep{berko1958wug}. Weissweiler et al.\ applied such a test to a large language model (LLM) in four languages, Turkish among them~\citep{weissweiler2023wugs}, and Ismayilzada et al.\ studied how LLMs compose Turkish and Finnish morphemes on existing and on novel roots~\citep{ismayilzada2025morphological}. Minimal pairs and invented words test what Mahowald et al.\ call formal linguistic competence, which can develop separately from the functional competence that knowledge questions require~\citep{mahowald2024dissociating}. This distinction is useful for reading the profile of a Turkish-first model.

\subsection{Reliability of evaluation}
The scores of LLMs on multiple-choice questions depend on the prompt template, on the way the options are presented and on the scoring rule~\citep{robinson2023mcq,zheng2024mcq,sclar2024,alzahrani2024benchmarks}; shared harnesses fix these choices across models~\citep{gao2024lmeval,biderman2024lessons,liang2023helm}. Numerical precision also matters: 16-bit inference can change generated outputs, and 32-bit computation removes most of this variation~\citep{yuan2025nondeterminism}. Whether benchmark items and other texts were part of the training data has been studied by letting a model generate or continue text~\citep{carlini2021extracting,golchin2024timetravel}, by measuring the likelihood of the texts~\citep{shi2024mink,oren2024proving} and by changing the numbers in mathematical problems~\citep{mirzadeh2025gsmsymbolic}; a position paper~\citep{sainz2023contamination} and a survey~\citep{xu2024contamination_survey} give an overview. Calibration is measured with the expected calibration error (ECE)~\citep{naeini2015ece,guo2017calibration}, whose value depends on the binning~\citep{nixon2019calibration,kumar2019verified}, and with the Brier score~\citep{brier1950}; large base models can be well calibrated on multiple-choice questions when the format is suitable~\citep{kadavath2022know}. Retrieval from long contexts is commonly tested by hiding a short statement in a long text~\citep{kamradt2023niah,hsieh2024ruler} or by varying the position of the relevant passage~\citep{liu2024lost}, and the fabrication of facts is a known limitation of LLMs~\citep{ji2023hallucination,huang2025hallucination}.

\subsection{Translation and embeddings}
Machine translation is evaluated with the bilingual evaluation understudy (BLEU)~\citep{papineni2002bleu}, with character $n$-gram F-scores such as chrF and chrF++~\citep{popovic2015chrf,popovic2017chrfpp}, computed here with the sacreBLEU package~\citep{post2018sacrebleu}, and with learned metrics such as the Crosslingual Optimized Metric for Evaluation of Translation (COMET)~\citep{rei2020comet,rei2022comet}. Common test sets are FLORES~\citep{goyal2022flores,nllb2024}, now maintained as FLORES+ by the Open Language Data Initiative~\citep{maillard2024oldi}, and the news sets of the Conference on Machine Translation (WMT)~\citep{bojar2018wmt}. Entity-aware machine translation (EA-MT) asks whether the names of entities are rendered in their established form in the target language~\citep{conia2025eamt}. The English pronoun chosen when translating from languages with genderless pronouns has been studied for Turkish~\citep{prates2020gender,ciora2021gender} and Korean~\citep{cho2019gender}; gender bias in machine translation more broadly has been evaluated~\citep{stanovsky2019gender} and surveyed~\citep{savoldi2021gender}. Embedding models are compared on the Massive Text Embedding Benchmark (MTEB) and its multilingual extension~\citep{muennighoff2023mteb,enevoldsen2025mmteb}. Two recent benchmarks are dedicated to Turkish: TR-MTEB with $26$ datasets~\citep{baysan2025trmteb}, and TR-TEB with $47$ datasets~\citep{arslan2026trteb}, which was developed at B\.ILGEM and is used in the release of Bilge.

\section{Models and protocol}\label{sec:protocol}

\subsection{Models}\label{sec:models}
Table~\ref{tab:models} lists the models and the short names used from here on. Of the five models announced on the Bilge website, three could be downloaded on the evaluation date and are studied here~\citep{bilge2026}. Bilge-1B-base and the instruction-tuned Bilge-gemma3-27B-it are announced for later, so instruction following, tool use and dialogue are outside the scope of this paper. Each Bilge model is compared with open models of its own class. The exact revisions are given in Table~\ref{tab:revisions}.

Bilge-9B is compared with the three base models of its model card, Qwen3-8B~\citep{qwen3}, Gemma-2-9B~\citep{gemma2} and GLM-4-9B~\citep{glm2024chatglm}, and with three further models: the newer Qwen3.5-9B~\citep{qwen35}, the multilingual Llama-3.1-8B~\citep{grattafiori2024llama3}, and Cosmos-TR-8B, a Llama-3 model whose pretraining was continued on Turkish~\citep{kesgin2024cosmos}. The configuration of Bilge-9B uses the Qwen3 decoder architecture; the publisher notes that it adopted an open architecture and trained all weights from scratch. Qwen3.5-9B has a different design, in which most layers use linear attention.

Bilge-27B-tr is compared with Gemma-3-27B-it, the instruction-tuned model of the Gemma~3 family on which it builds~\citep{gemma3}, with TranslateGemma-27B, a translation model of the same family~\citep{translategemma}, and with Qwen3.5-27B~\citep{qwen35}. These are the peers of its model card. Bilge-emb-1B is compared with Qwen3-Emb-4B and Qwen3-Emb-0.6B~\citep{zhang2025qwen3emb}, mE5-large-inst~\citep{wang2024me5}, its Turkish adaptation TR-E5-large~\citep{izdas2025turkishe5}, EmbGemma-300M~\citep{vera2025embeddinggemma} and BGE-M3~\citep{chen2024bgem3}.

\begin{table}[!h]
\centering\small
\caption{Models and short names. Parameter counts are those of the released weights (B: billion), and vocabulary sizes are the numbers of entries of the released tokenizers. Tokens per word are measured on the $2{,}009$ Turkish sentences of FLORES+ and are given for the base models. On the model card: peer named on the model card of Bilge-9B-base.}
\label{tab:models}
\setlength{\tabcolsep}{4pt}
\resizebox{\linewidth}{!}{\begin{tabular}{@{}lllrrr@{}}
\toprule
short name & released name & description & params & vocabulary & \shortstack[r]{tokens per\\Turkish word}\\
\midrule
\rowcolor{bilgerow}\textbf{Bilge-9B} & Bilge-9B-base & Turkish-first base model, trained from scratch & $9.0$B & $144{,}000$ & $1.41$\\
Qwen3.5-9B & Qwen3.5-9B-Base & multilingual base model, 2026 & $9.0$B & $248{,}077$ & $2.23$\\
Qwen3-8B & Qwen3-8B-Base & multilingual base model, on the model card & $8.2$B & $151{,}669$ & $2.54$\\
Gemma-2-9B & gemma-2-9b & general-purpose base model, on the model card & $9.2$B & $256{,}000$ & $2.15$\\
GLM-4-9B & glm-4-9b & multilingual base model, on the model card & $9.4$B & $151{,}343$ & $2.53$\\
Llama-3.1-8B & Llama-3.1-8B & multilingual base model & $8.0$B & $128{,}256$ & $2.16$\\
Cosmos-TR-8B & Turkish-Llama-8b & Llama-3 with continued Turkish pretraining & $8.0$B & $128{,}256$ & $2.16$\\
\midrule
\rowcolor{bilgerow}\textbf{Bilge-27B-tr} & Bilge-gemma3-27B-translate & Gemma~3 continued and tuned for translation & $27.4$B & $262{,}145$ & --\\
Gemma-3-27B-it & gemma-3-27b-it & instruction-tuned model of the same family & $27.4$B & $262{,}145$ & --\\
TranslateGemma-27B & translategemma-27b-it & translation model of the same family & $27.4$B & $262{,}145$ & --\\
Qwen3.5-27B & Qwen3.5-27B & multilingual model & $27$B & $248{,}077$ & --\\
\midrule
\rowcolor{bilgerow}\textbf{Bilge-emb-1B} & Bilge-embedding-1B & Turkish embedding model from Bilge-1B-base & $1.27$B & -- & --\\
Qwen3-Emb-4B, -0.6B & Qwen3-Embedding-4B, -0.6B & multilingual embedding models & $4$B, $0.6$B & -- & --\\
mE5-large-inst & multilingual-e5-large-instruct & multilingual embedding model & $0.56$B & -- & --\\
TR-E5-large & turkish-e5-large & E5 adapted to Turkish & $0.56$B & -- & --\\
EmbGemma-300M & embeddinggemma-300m & multilingual embedding model & $0.3$B & -- & --\\
BGE-M3 & bge-m3 & multilingual embedding model & $0.57$B & -- & --\\
\bottomrule
\end{tabular}}
\end{table}

\subsection{Benchmarks and scoring}\label{sec:shared}
All language-model benchmarks were run with lm-evaluation-harness~\citep{gao2024lmeval}, with fixed random seeds and a context limit of $8{,}192$ tokens for every model. Table~\ref{tab:benchmarks} lists the benchmarks, their sizes, the number and source of the few-shot examples, and the metrics. We group the Turkish benchmarks by origin. Four were written in Turkish or constructed for it (native): TurkishMMLU, INCLUDE-tr, GlobalPIQA-tr and TurBLiMP. Five are translations from multilingual projects (cross-lingual): Global-MMLU-tr, Belebele-tr, XNLI-tr, XCOPA-tr and XQuAD-tr. Four were prepared by the publisher of Bilge and are marked with an asterisk throughout: ARC-TR$^\ast$, HellaSwag-TR$^\ast$, PIQA-TR$^\ast$ and GSM8K-TR$^\ast$~\citep{bilge2026}. They correspond to the English ARC-Challenge (ARC-C), HellaSwag, PIQA and GSM8K~\citep{clark2018arc,zellers2019hellaswag,bisk2020piqa,cobbe2021gsm8k}. According to their dataset cards, ARC-TR$^\ast$ and GSM8K-TR$^\ast$ are automatic translations refined by a group of language models, and HellaSwag-TR$^\ast$ is a new set in the style of HellaSwag, built from Turkish texts, whose incorrect endings were generated by a language model. The card of PIQA-TR$^\ast$ describes it as a translated benchmark. We did not examine the quality of these sets. We use them with $25$, $10$, $0$ and $5$ examples for ARC-TR$^\ast$, HellaSwag-TR$^\ast$, PIQA-TR$^\ast$ and GSM8K-TR$^\ast$, the customary numbers for the English originals. The English benchmarks are these four originals together with MMLU, WinoGrande and TruthfulQA~\citep{hendrycks2021mmlu,sakaguchi2020winogrande,lin2022truthfulqa}. INCLUDE incorporates earlier benchmarks~\citep{romanou2025include}, and $129$ of the $548$ test questions of INCLUDE-tr also occur in TurkishMMLU. For nearly all of them the two answer keys disagree (Section~\ref{sec:cap-sens}). The main results therefore use the $419$ questions of INCLUDE-tr that do not occur in TurkishMMLU, and the results with all $548$ questions are reported as well.

Multiple-choice questions are scored by likelihood. For question $i$ with prompt $q_i$ and answer options $c_{i1},\dots,c_{iK}$, a model with parameters $\theta$ gives the log-likelihoods
\begin{equation}
\ell_{ik}=\log p_\theta\!\left(c_{ik}\mid q_i\right),\qquad k=1,\dots,K,
\label{eq:loglik}
\end{equation}
and the predicted option is
\begin{equation}
\hat{k}_i=\arg\max_{k}\,\ell_{ik}\quad\text{(accuracy)}\qquad\text{or}\qquad \hat{k}_i=\arg\max_{k}\,\frac{\ell_{ik}}{\lvert c_{ik}\rvert}\quad\text{(length-normalized accuracy)},
\label{eq:acc}
\end{equation}
where $\lvert c_{ik}\rvert$ is the length of the option in characters. We follow the customary metric of each benchmark: length-normalized accuracy for ARC, HellaSwag, PIQA, GlobalPIQA and their Turkish versions, and accuracy for the others, including XCOPA-tr, XNLI-tr and TurBLiMP, whose options are also full texts. Because this choice can change a rank, we report the averages under other choices as well. TruthfulQA is scored by the probability mass on its true answers (mc2). Two kinds of tasks are generative: GSM8K and GSM8K-TR$^\ast$ are scored by the exact match of the final number, where numbers are compared by value, so that separators of thousands and trailing zeros do not matter, and XQuAD-tr by the token-level F1, the harmonic mean of precision and recall, between the generated and the reference answer. When the few-shot examples come from the evaluated split, the harness removes the current question from them. The exception is XQuAD-tr, where the three examples are drawn at random from all questions. One of the $1{,}190$ questions appears among its own examples, which can change a score by less than $0.1$ points. For $13$ further questions an example uses the same passage; without them the F1 of Bilge-9B falls by $0.3$ points and its rank stays the same.

\subsection{Decoding settings}\label{sec:decoding}
The models are shipped with different generation settings. Bilge-9B, for example, recommends sampling with a repetition penalty of $1.1$, and Qwen3-8B sets a limit of $2{,}048$ new tokens. For a common basis, every base model was run with greedy decoding, a repetition penalty of $1.0$ and the length limit of the task. The translation models were run with explicitly identical greedy decoding and no penalties. The evaluation therefore compares the models under the same plain settings, which can differ from the settings that each developer recommends for applications.

\subsection{Numerical precision}\label{sec:precision}
\begin{figure}[!h]
\centering
\includegraphics[width=\linewidth]{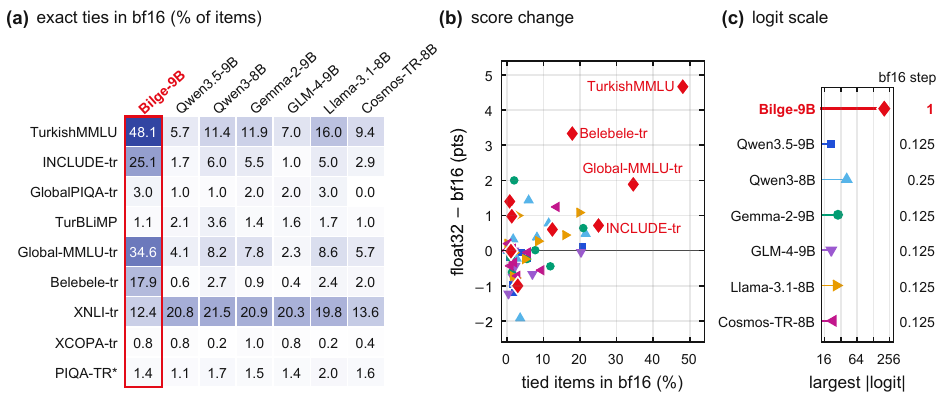}
\caption[Numerical precision of log-likelihood scoring]{Numerical precision of log-likelihood scoring. \FigPrecisionCaption}
\label{fig:precision}
\end{figure}

Open models of this size are usually run in bf16 (bfloat16), a 16-bit number format with eight significant binary digits. The distance between neighbouring bf16 numbers near a value $x$ is
\begin{equation}
\Delta(x)=2^{\lfloor \log_2 \lvert x\rvert\rfloor-7},
\label{eq:ulp}
\end{equation}
so it grows with the size of the number. This matters for scoring because the harness computes the log-likelihoods of Equation~\eqref{eq:loglik} from the output scores (logits) of the model in the format of the model. The logits of Bilge-9B are large: at the answer position their maximum is $204$ on average, where $\Delta=1$, whereas the maxima of the six peers lie between $21$ and $41$, where $\Delta$ is $0.125$ or $0.25$ (Figure~\ref{fig:precision}). In bf16, different options can then receive exactly the same log-likelihood, and the harness resolves such a tie in favour of the first option. For Bilge-9B this happened on $48.1\%$ of the TurkishMMLU questions and on $34.6\%$ of Global-MMLU-tr.

We therefore computed all log-likelihoods in 32-bit floating point (float32) for every model; generation and translation used bf16, the format in which the models are released. With float32 the ties disappear, and in a check with Bilge-9B on two benchmarks, runs with different batch sizes agreed on every answer. The scores of Bilge-9B rise by $4.7$ points on TurkishMMLU, $3.3$ on Belebele-tr and $1.9$ on Global-MMLU-tr, and they change by $-1.0$ to $+1.4$ points on the six other Turkish sets that were scored in both formats. The accuracies of the peers on these sets change by at most $2.0$ points in either direction (Table~\ref{tab:precision}). Peers can benefit as well: GLM-4-9B gains $6.5$ points on the English PIQA, which was also scored in both formats. A large logit scale is not an error, and it does not by itself lower the quality of the model. It does mean that bf16 can understate the accuracy of Bilge-9B on multiple-choice questions, above all on those with lettered options, and that float32 is the safer choice for computing its log-likelihoods, which is worth knowing for everyone who evaluates it by likelihood. The general recommendation of higher precision for reproducible inference has been made before~\citep{yuan2025nondeterminism}.

\subsection{Statistics}\label{sec:stats}
For a benchmark with $n$ questions, let $s_i^{\mathrm{B}}$ and $s_i^{\mathrm{P}}$ be the scores of Bilge-9B and of a peer on question $i$. The paired difference is
\begin{equation}
\bar d=\frac{1}{n}\sum_{i=1}^{n}\left(s_i^{\mathrm{B}}-s_i^{\mathrm{P}}\right),
\label{eq:paired}
\end{equation}
and its $95\%$ confidence interval (CI) is the percentile interval of $5{,}000$ bootstrap resamples of the questions~\citep{efron1979bootstrap,koehn2004significance,dror2018hitchhiker}. Differences between percentages are given in percentage points, or points for short. Each difference is also tested: with the exact binomial form of the McNemar test~\citep{mcnemar1947} for questions scored as right or wrong, and with a sign-flip permutation test for XQuAD-tr and TruthfulQA. We control the familywise error rate over all \NPairs{} comparisons with the procedure of Holm~\citep{holm1979} and call a difference significant only when it passes this correction. Uncorrected counts and counts under the false discovery rate procedure of Benjamini and Hochberg~\citep{benjamini1995fdr} are given for reference. Some benchmarks contain several questions on the same passage; resampling passages instead of questions changes the interval limits by at most $0.3$ points for Belebele-tr and XQuAD-tr.

Averages over benchmarks give every benchmark the same weight. Their ranks are reported with $95\%$ rank intervals, obtained by resampling the questions within every benchmark. Agreement between two models is measured with Cohen's $\kappa$ between their right and wrong answers on the \NAgreeItems{} Turkish questions that are scored as right or wrong by likelihood. Proportions from small probes are given with Wilson intervals~\citep{wilson1927}. The diagnostic experiments and the evaluations of the translation and embedding models are exploratory; their tests are not corrected for multiple comparisons, and significance there refers to $p<0.05$ or to a $95\%$ interval that excludes zero.

\subsection{Compute and software}\label{sec:compute}
The experiments ran from 12 to 16 December 2026 on a shared server with four NVIDIA H100 NVL graphics processing units (GPUs) with $94$~GB each, an Intel Xeon 6710E processor and $1$~TB of memory, under Windows Server 2025. The main software versions are Python 3.11.9, PyTorch 2.14.1 with CUDA 13.0, Transformers 5.27.1, lm-evaluation-harness 0.4.13, sacreBLEU 2.6.0, unbabel-comet 2.2.7, sentence-transformers 6.3.0 and mteb 2.28.4. All models ran without an internet connection once their weights had been downloaded. Table~\ref{tab:problems} lists technical points that may help others who repeat the study.

\section{Turkish and English capability}\label{sec:capability}

\subsection{Turkish benchmarks}\label{sec:cap-tr}
\begin{figure}[!h]
\centering
\includegraphics[width=\linewidth]{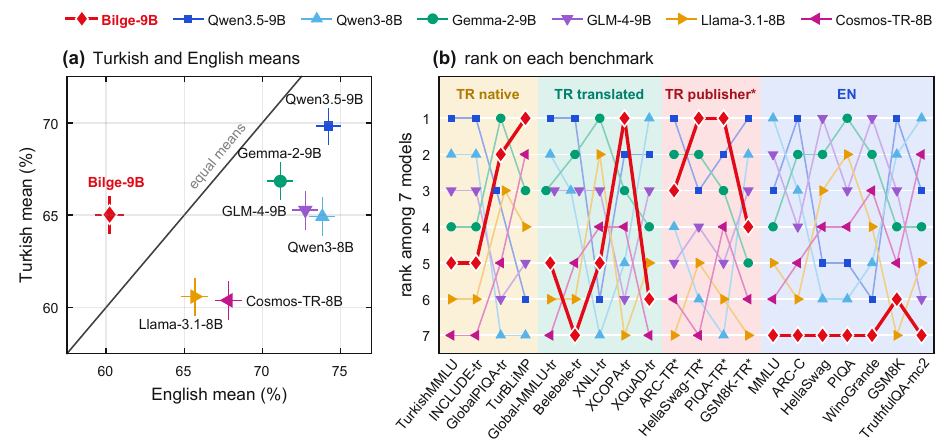}
\caption[Capability profile of the seven base models]{Capability profile of the seven base models on $13$ Turkish and $7$ English benchmarks. \FigProfileCaption}
\label{fig:profile}
\end{figure}

Table~\ref{tab:tr} and Figure~\ref{fig:profile} show the Turkish results. Averaged over the $13$ benchmarks, Qwen3.5-9B has the highest score ($69.8$), followed by Gemma-2-9B ($66.8$), GLM-4-9B ($65.3$), Bilge-9B ($65.0$) and Qwen3-8B ($64.9$); Llama-3.1-8B ($60.6$) and Cosmos-TR-8B ($60.4$) follow. The $95\%$ rank interval of Bilge-9B is $3$ to $5$, so it shares the middle of the field with GLM-4-9B and Qwen3-8B (Table~\ref{tab:ranks}). On the four native benchmarks it ranks third ($71.4$, rank interval $2$ to $5$), on the five cross-lingual ones fifth ($61.5$, $5$ to $7$), and on the four sets of the publisher second ($63.1$, $2$ to $4$). Without the sets of the publisher, its average over the remaining nine benchmarks is $65.9$ and its rank is again fourth. The interval covers the sampling of questions only. Other reasonable choices of the metric, the template and the set of benchmarks place Bilge-9B between the third and the fifth position (Table~\ref{tab:avgvariants}).

\begin{table}[!htp]
\centering\small
\caption{Turkish benchmarks (\%), ordered by the average over the $13$ benchmarks. Bold: highest in the column. $^\ast$: sets prepared by the publisher of Bilge. $n$: number of scored questions. TrMMLU: TurkishMMLU; INCL: INCLUDE-tr; GPIQA: GlobalPIQA-tr; TurBL: TurBLiMP; GMMLU: Global-MMLU-tr; Beleb: Belebele-tr; HS: HellaSwag-TR; GSM: GSM8K-TR; avg: average.}
\label{tab:tr}
\setlength{\tabcolsep}{3.2pt}
\resizebox{\linewidth}{!}{\begin{tabular}{@{}lrrrrrrrrrrrrrr@{}}
\toprule
 & \multicolumn{4}{c}{native Turkish} & \multicolumn{5}{c}{cross-lingual (translated)} & \multicolumn{4}{c}{publisher sets$^\ast$} & \\
\cmidrule(lr){2-5}\cmidrule(lr){6-10}\cmidrule(lr){11-14}
model & TrMMLU & INCL & GPIQA & TurBL & GMMLU & Beleb & XNLI & XCOPA & XQuAD & ARC$^\ast$ & HS$^\ast$ & PIQA$^\ast$ & GSM$^\ast$ & avg\\
\midrule
Qwen3.5-9B & \textbf{69.6} & \textbf{72.3} & 75.0 & 82.8 & \textbf{66.1} & \textbf{87.2} & 41.6 & 67.0 & 72.5 & \textbf{58.5} & 67.2 & 71.2 & \textbf{76.7} & \textbf{69.8}\\
Gemma-2-9B & 54.4 & 67.1 & \textbf{77.0} & 91.7 & 60.0 & 84.0 & \textbf{50.3} & 66.8 & 67.8 & 56.0 & 67.7 & 69.4 & 56.6 & 66.8\\
GLM-4-9B & 55.9 & 69.9 & 67.0 & 88.4 & 60.0 & 82.6 & 48.2 & 63.0 & 71.7 & 49.2 & 66.3 & 66.1 & 60.1 & 65.3\\
\rowcolor{bilgerow}Bilge-9B & 49.7 & 64.4 & 76.0 & \textbf{95.4} & 55.2 & 74.6 & 42.9 & \textbf{69.4} & 65.2 & 52.5 & \textbf{68.6} & \textbf{73.2} & 58.2 & 65.0\\
Qwen3-8B & 65.3 & 71.4 & 62.0 & 69.2 & 63.8 & 82.6 & 39.8 & 65.0 & \textbf{73.5} & 51.9 & 60.9 & 64.1 & 74.4 & 64.9\\
Llama-3.1-8B & 48.6 & 61.8 & 75.0 & 90.4 & 51.5 & 74.9 & 49.6 & 62.8 & 65.5 & 45.6 & 63.9 & 64.6 & 33.3 & 60.6\\
Cosmos-TR-8B & 43.7 & 57.0 & 68.0 & 93.3 & 51.1 & 77.4 & 47.0 & 66.2 & 63.9 & 46.3 & 51.2 & 68.8 & 50.8 & 60.4\\
\midrule
$n$ & 900 & 419 & 100 & 15{,}980 & 14{,}042 & 900 & 2{,}490 & 500 & 1{,}190 & 1{,}172 & 1{,}554 & 1{,}838 & 1{,}319 & \\
\bottomrule
\end{tabular}
}
\end{table}

The profile is more informative than the average. Bilge-9B has the highest score of the seven models on TurBLiMP ($95.4$), XCOPA-tr ($69.4$), HellaSwag-TR$^\ast$ ($68.6$) and PIQA-TR$^\ast$ ($73.2$), and the second highest on GlobalPIQA-tr ($76.0$). These tasks reward the choice of the grammatical sentence or of the more natural continuation. It ranks third on ARC-TR$^\ast$ and fourth on GSM8K-TR$^\ast$. On the exam questions it ranks fifth: TurkishMMLU ($49.7$ against $69.6$ for Qwen3.5-9B), INCLUDE-tr ($64.4$ against $72.3$) and Global-MMLU-tr ($55.2$ against $66.1$). On the two reading tasks it ranks sixth (XQuAD-tr) and seventh (Belebele-tr, $74.6$, close to Llama-3.1-8B with $74.9$ and up to $12.7$ points below Qwen3.5-9B). XNLI-tr is difficult for all seven models: with three classes, scores of $39.8$ to $50.3$ are only $7$ to $17$ points above the chance level of $33.3$, so its differences should not be given much weight.

\begin{figure}[!h]
\centering
\includegraphics[width=\linewidth]{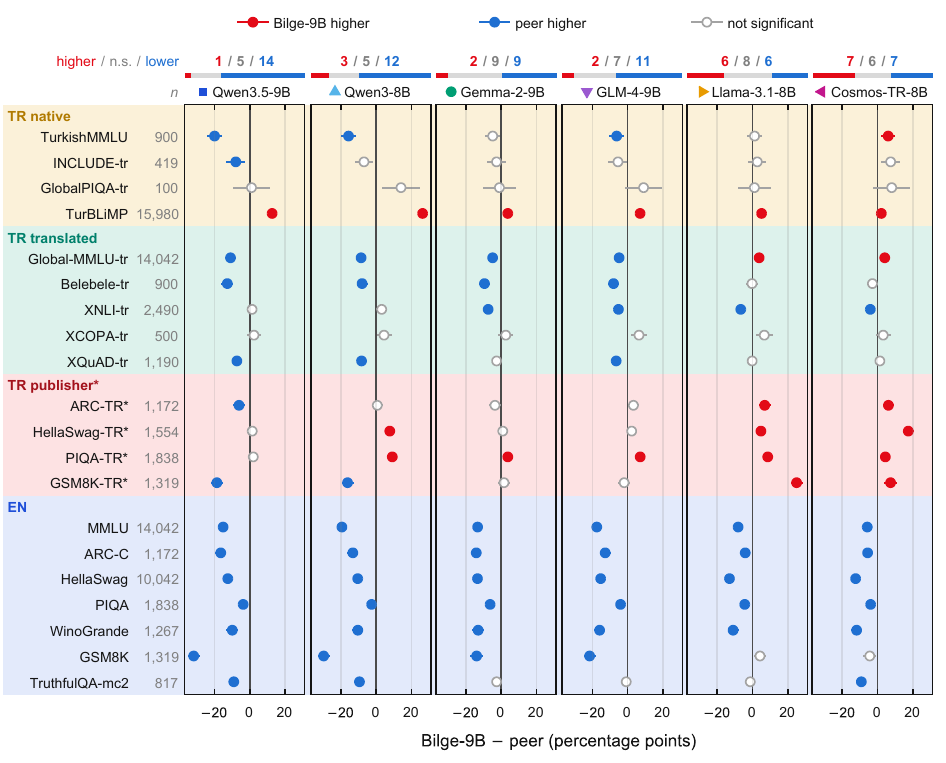}
\caption[Paired differences between Bilge-9B and each peer]{Paired differences between Bilge-9B and each peer. \FigPairedCaption}
\label{fig:paired}
\end{figure}

Figure~\ref{fig:paired} shows the paired differences, and Table~\ref{tab:pairedfull} lists them with their intervals. Of the \NPairsTR{} Turkish comparisons, \NPairsTRSigPos{} are significant in favour of Bilge-9B, \NPairsTRSigNeg{} in favour of a peer, and the other $35$ are not significant. The origin of the benchmark matters for this count. Bilge-9B is significantly ahead of all six peers on TurBLiMP. On the four sets of the publisher, $12$ comparisons favour Bilge-9B, $3$ favour a peer and $9$ are not significant. On the other eight Turkish benchmarks, $3$ favour Bilge-9B, $19$ favour a peer and $26$ are not significant. The lead on PIQA-TR$^\ast$ is significant against five of the six peers and that on HellaSwag-TR$^\ast$ against three. On XCOPA-tr and GlobalPIQA-tr no difference passes the correction, and Bilge-9B is best described as sharing the top with other models. The largest Turkish difference in favour of a peer is $19.9$ points on TurkishMMLU (Qwen3.5-9B, $95\%$ CI $16.2$ to $23.7$). Against Cosmos-TR-8B, the other model with a focus on Turkish, Bilge-9B is significantly ahead on seven benchmarks and behind on one; against Llama-3.1-8B it is ahead on six and behind on one.

\newpage
\subsection{English benchmarks}\label{sec:cap-en}
In English, Bilge-9B averages $60.2$ and ranks seventh of seven; the next models are Llama-3.1-8B with $65.7$ and Cosmos-TR-8B with $67.8$, and Qwen3.5-9B has the highest average with $74.2$ (Table~\ref{tab:en}). It ranks seventh on six of the seven sets and sixth on GSM8K. Of the $42$ English comparisons, $37$ are significant in favour of a peer and five are not significant. The differences are largest on GSM8K ($31.7$ points to Qwen3.5-9B) and MMLU ($19.4$ points to Qwen3-8B), and smallest on PIQA ($2.6$ to $6.3$ points) and on TruthfulQA, where the differences to Gemma-2-9B, GLM-4-9B and Llama-3.1-8B are not significant. On GSM8K, Bilge-9B is $4.2$ points above Llama-3.1-8B, a difference that does not pass the correction. This outcome is expected for a model that gives priority to Turkish. The English level matters for applications that mix the two languages, such as technical documentation or code; code writing is also among the areas that the publisher plans to develop in later versions~\citep{bilge2026}.

\begin{table}[!htp]
\centering\small
\caption{English benchmarks (\%), ordered by the average. Bold: highest in the column. TQA-mc2: TruthfulQA, scored by the probability of the true answers; avg: average.}
\label{tab:en}
\begin{tabular}{@{}lrrrrrrrr@{}}
\toprule
model & MMLU & ARC-C & HellaSwag & PIQA & WinoGrande & GSM8K & TQA-mc2 & avg\\
\midrule
Qwen3.5-9B & 72.5 & \textbf{70.5} & 81.6 & 80.4 & 77.0 & \textbf{85.9} & 51.8 & \textbf{74.2}\\
Qwen3-8B & \textbf{76.8} & 67.3 & 79.6 & 79.3 & 77.5 & 83.9 & \textbf{52.3} & 73.8\\
GLM-4-9B & 74.9 & 66.8 & \textbf{84.4} & 80.7 & \textbf{83.0} & 75.7 & 43.7 & 72.8\\
Gemma-2-9B & 70.8 & 68.2 & 82.6 & \textbf{83.0} & 80.1 & 68.1 & 45.4 & 71.2\\
Cosmos-TR-8B & 63.3 & 59.7 & 81.6 & 80.6 & 78.9 & 58.6 & 52.0 & 67.8\\
Llama-3.1-8B & 65.7 & 58.3 & 82.2 & 81.2 & 78.1 & 50.0 & 44.2 & 65.7\\
\rowcolor{bilgerow}Bilge-9B & 57.4 & 54.1 & 69.2 & 76.7 & 67.1 & 54.2 & 42.8 & 60.2\\
\bottomrule
\end{tabular}

\end{table}

\subsection{Matched Turkish and English tasks}\label{sec:cap-pairs}
The Turkish and English averages are based on different benchmarks, so they cannot show how the score of a model changes between the two languages. Four pairs of tasks are matched question by question: Global-MMLU-tr with MMLU, ARC-TR$^\ast$ with ARC-C, PIQA-TR$^\ast$ with PIQA, and GSM8K-TR$^\ast$ with GSM8K. ARC-TR$^\ast$ and GSM8K-TR$^\ast$ list their questions in a different order from the English sets, so we paired the questions by their identifiers and source numbers, not by their position. Table~\ref{tab:pairs} compares the pairs. For every peer, the score falls when the questions are asked in Turkish, by $9.2$ to $15.7$ points on average. For Bilge-9B the mean difference is $-0.9$ points ($95\%$ CI $-2.1$ to $+0.3$), the smallest of the seven models. It is the mean of small losses on Global-MMLU-tr ($-2.2$, CI $-2.9$ to $-1.5$) and PIQA-TR$^\ast$ ($-3.5$, $-5.8$ to $-1.4$), an uncertain difference on ARC-TR$^\ast$ ($-1.6$, $-4.6$ to $+1.4$) and a gain on GSM8K-TR$^\ast$ ($+3.9$, $+0.9$ to $+6.9$), the set whose training texts are familiar to the model (Section~\ref{sec:contam-bpc}). The intervals resample the pairs of corresponding questions.

\begin{table}[!htp]
\centering\small
\caption{Matched tasks in Turkish (TR) and English (EN), score in \% and difference (diff.) TR$-$EN in points. The last columns give the means over the four pairs, with the $95\%$ bootstrap interval of the mean difference in brackets. Differences are computed from unrounded values. $^\ast$: sets prepared by the publisher of Bilge.}
\label{tab:pairs}
\setlength{\tabcolsep}{4pt}
\resizebox{\linewidth}{!}{\begin{tabular}{@{}lrrrrrrrrrrrrrrr@{}}
\toprule
 & \multicolumn{3}{c}{Global-MMLU-tr / MMLU} & \multicolumn{3}{c}{ARC-TR$^\ast$ / ARC-C} & \multicolumn{3}{c}{PIQA-TR$^\ast$ / PIQA} & \multicolumn{3}{c}{GSM8K-TR$^\ast$ / GSM8K} & \multicolumn{3}{c}{mean of the four pairs}\\
\cmidrule(lr){2-4}\cmidrule(lr){5-7}\cmidrule(lr){8-10}\cmidrule(lr){11-13}\cmidrule(l){14-16}
model & TR & EN & diff. & TR & EN & diff. & TR & EN & diff. & TR & EN & diff. & TR & EN & diff.\\
\midrule
\rowcolor{bilgerow}Bilge-9B & 55.2 & 57.4 & $-$2.2 & 52.5 & 54.1 & $-$1.6 & 73.2 & 76.7 & $-$3.5 & 58.2 & 54.2 & $+$3.9 & 59.8 & 60.6 & $-$0.9 [$-$2.1, $+$0.3]\\
Qwen3.5-9B & 66.1 & 72.5 & $-$6.4 & 58.5 & 70.5 & $-$11.9 & 71.2 & 80.4 & $-$9.2 & 76.7 & 85.9 & $-$9.2 & 68.1 & 77.3 & $-$9.2 [$-$10.3, $-$8.1]\\
Qwen3-8B & 63.8 & 76.8 & $-$13.1 & 51.9 & 67.3 & $-$15.4 & 64.1 & 79.3 & $-$15.2 & 74.4 & 83.9 & $-$9.6 & 63.5 & 76.9 & $-$13.3 [$-$14.5, $-$12.2]\\
Gemma-2-9B & 60.0 & 70.8 & $-$10.7 & 56.0 & 68.2 & $-$12.2 & 69.4 & 83.0 & $-$13.5 & 56.6 & 68.1 & $-$11.5 & 60.5 & 72.5 & $-$12.0 [$-$13.2, $-$10.8]\\
GLM-4-9B & 60.0 & 74.9 & $-$14.9 & 49.2 & 66.8 & $-$17.6 & 66.1 & 80.7 & $-$14.6 & 60.1 & 75.7 & $-$15.6 & 58.9 & 74.5 & $-$15.7 [$-$16.9, $-$14.5]\\
Llama-3.1-8B & 51.5 & 65.7 & $-$14.2 & 45.6 & 58.3 & $-$12.6 & 64.6 & 81.2 & $-$16.5 & 33.3 & 50.0 & $-$16.8 & 48.8 & 63.8 & $-$15.0 [$-$16.3, $-$13.8]\\
Cosmos-TR-8B & 51.1 & 63.3 & $-$12.1 & 46.3 & 59.7 & $-$13.4 & 68.8 & 80.6 & $-$11.9 & 50.8 & 58.6 & $-$7.8 & 54.3 & 65.6 & $-$11.3 [$-$12.5, $-$10.1]\\
\bottomrule
\end{tabular}
}
\end{table}

A small gap should be read together with the level of the scores. On the Turkish side of the four tasks, Bilge-9B averages $59.8$ and ranks fourth of seven; on the English side it averages $60.6$ and ranks seventh. The balance therefore reflects a middle position in Turkish together with lower scores in English. Without the GSM8K pair, the mean difference is $-2.5$ points for Bilge-9B (CI $-3.8$ to $-1.2$) and $-9.2$ to $-15.7$ points for the peers, so the contrast with the peers does not depend on the familiar set. Without the PIQA pair it is $0.0$ ($-1.4$ to $+1.5$) and $-9.2$ to $-16.0$ points.

\subsection{Subjects and individual questions}\label{sec:cap-items}
\begin{figure}[tp]
\centering
\includegraphics[width=\linewidth]{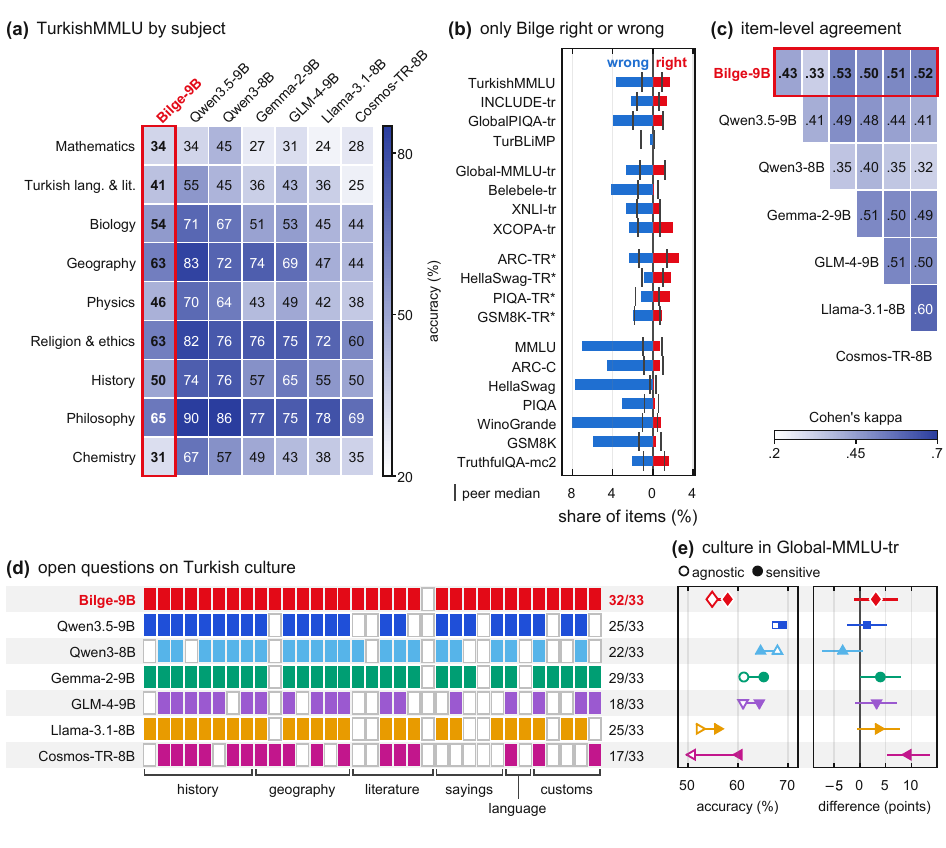}
\caption[Where Bilge-9B differs from its peers]{Where Bilge-9B differs from its peers. \FigItemsCaption}
\label{fig:items}
\end{figure}

TurkishMMLU contains $100$ questions in each of nine subjects (Figure~\ref{fig:items}a). Relative to the mean of its peers, Bilge-9B is strongest in mathematics ($34$, joint second of seven, where the chance level is $20$) and in Turkish language and literature ($41$, fourth), and it is within five points of the mean in biology ($54$), geography ($63$) and physics ($46$). The largest distances are found in chemistry ($31$, $17.2$ points below the mean of the peers), philosophy ($65$, $14.2$ below), history ($50$, $12.8$ below) and religion and ethics ($63$, $10.5$ below). With $100$ questions per subject, differences of less than about ten points are within the uncertainty.

At the level of single questions (Figure~\ref{fig:items}b), Bilge-9B is the only model that answers $523$ of $71{,}711$ questions correctly (peers $302$ to $766$) and the only one that misses $2{,}734$ (peers $633$ to $3{,}184$); $2{,}069$ of the latter are English. XQuAD-tr, whose score is continuous, is not part of this count, and a TruthfulQA question counts as right when more than half of the probability lies on its true answers. The answers of Bilge-9B agree most with those of Gemma-2-9B ($\kappa=0.53$), Cosmos-TR-8B ($0.52$) and Llama-3.1-8B ($0.51$), and least with Qwen3-8B ($0.33$), with which it shares the architecture (Figure~\ref{fig:items}c). TurBLiMP and Global-MMLU-tr supply three quarters of the \NAgreeItems{} questions on which $\kappa$ is computed. When $\kappa$ is computed for each benchmark and then averaged, the values are closer together ($0.39$ to $0.46$), and Gemma-2-9B and Qwen3-8B remain the models with the highest and the lowest agreement. Qwen3-8B also agrees least with most of the other models, so this value is not specific to Bilge-9B. It suggests that a shared architecture alone does not lead to similar answers. Because the models miss different questions, combining them may be worth testing.

\subsection{Cultural knowledge}\label{sec:cap-culture}
Two experiments look at cultural knowledge. In the first, we wrote $33$ open questions on Turkish history, geography, literature, sayings, language and customs, and each model answered them in a few words after three examples (Figure~\ref{fig:items}d, Table~\ref{tab:culture}). Bilge-9B answered $32$ correctly, followed by Gemma-2-9B with $29$, Qwen3.5-9B and Llama-3.1-8B with $25$ each, Qwen3-8B with $22$, GLM-4-9B with $18$ and Cosmos-TR-8B with $17$. Bilge-9B was the only model that explained the idiom \emph{etekleri zil \c{c}almak} (``to be overjoyed''). The probe is small and concerns widely shared knowledge, so it illustrates a strength and does not estimate a rate. The questions and their accepted answers come from one group of authors, which is a further reason to read the result as an illustration.

The second experiment uses the annotation of Global-MMLU, which is available for $2{,}850$ of the $14{,}042$ questions and separates those that depend on cultural knowledge ($792$) from those that do not ($2{,}058$). Most of the former concern Western culture, so this split does not measure knowledge of T\"urkiye. Bilge-9B scores $58.0\%$ on the first group and $54.9\%$ on the second, a difference of $3.1$ points ($95\%$ CI $-0.8$ to $+7.2$) that is similar to that of most peers (Figure~\ref{fig:items}e).

Together with TurkishMMLU, these results suggest a hypothesis. Bilge-9B recalls common Turkish knowledge fluently when it can answer in its own words, and has more difficulty when it must choose the letter of one of several close options in specialized exam questions. The answer format contributes to this contrast, and the two sets also differ in difficulty, so the hypothesis needs a dedicated test with the same questions in both formats.

\clearpage
\subsection{Sensitivity to task settings}\label{sec:cap-sens}
We repeated several benchmarks with changed settings to see whether the conclusions depend on details (Table~\ref{tab:sens}). Correcting a small formatting irregularity in the INCLUDE-tr template raises six of the seven models, Bilge-9B by $1.9$ and Qwen3.5-9B by $5.7$ points, and leaves GLM-4-9B almost unchanged ($-0.2$). With five examples instead of none, Bilge-9B reaches $69.2$. It is fifth in all three settings. Replacing the section marks of HellaSwag-TR$^\ast$ by full stops, instead of removing them, changes no model by more than $0.6$ points. The larger test split of XNLI-tr, longer limits for the generated solutions in GSM8K-TR$^\ast$, and a more flexible extraction of the final number leave the rank of Bilge-9B unchanged. A normalization of XQuAD-tr answers that treats dotted and dotless i correctly raises the F1 of every model by $0.1$ to $0.5$ points. On the English GSM8K, a limit of $768$ instead of $256$ new tokens raises Qwen3-8B by $2.8$ points and Bilge-9B by $0.1$, so the shorter limit slightly favours Bilge-9B in English. It also makes the distance between the two languages look smaller for Qwen3-8B: the difference on this task is $-12.2$ points with $768$ tokens in both languages and $-9.6$ points in the main setting.

\looseness=-1 The questions that INCLUDE-tr shares with TurkishMMLU deserve a separate look. For $128$ of the $129$ questions, the answer key of INCLUDE-tr marks the option that comes just before the correct one in TurkishMMLU, which suggests a shift during the conversion of the data. With the key of INCLUDE-tr the seven models score only $14.0$ to $24.0\%$ on these questions; on the $92$ of them that still contain the correct option of TurkishMMLU, they score $48.9$ to $69.6\%$ with the key of TurkishMMLU. This is why the main results leave them out. When all $548$ questions are used, every model scores lower on INCLUDE-tr ($54.2$ for Bilge-9B and $48.5$ to $59.3$ for the peers). Bilge-9B is then fifth with the released template and sixth with the corrected one, it remains fourth on the Turkish average ($64.2$), and the difference to Qwen3.5-9B on this benchmark ($-7.9$ points in the main results) is no longer significant. The main conclusions do not depend on any of these choices.

\section{Reproducing the results of the release}\label{sec:claims}

\subsection{Scores on the model card}\label{sec:claims-card}
\begin{figure}[tp]
\centering
\includegraphics[width=\linewidth]{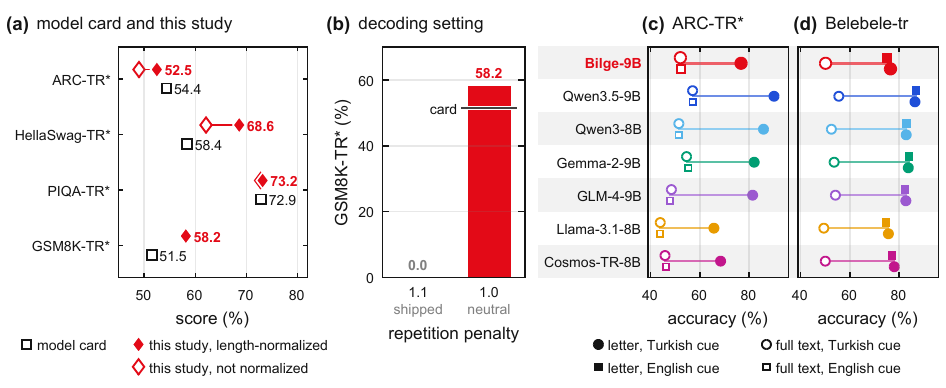}
\caption[Reproducing the model card and sensitivity to the protocol]{Reproducing the model card and sensitivity to the protocol. \FigReproCaption}
\label{fig:repro}
\end{figure}

\looseness=-1 Table~\ref{tab:claims} lists the quantitative statements of the release next to our results, and Table~\ref{tab:repro} and Figure~\ref{fig:repro}a compare the scores on the four Turkish sets of the model card. The card does not state the number of examples or the scoring rule, so we report both rules of Equation~\eqref{eq:acc}. For Bilge-9B, PIQA-TR$^\ast$ is reproduced within half a point ($73.2$ against $72.9$) and ARC-TR$^\ast$ within two points with length normalization ($52.5$ against $54.4$). Our scores are higher on HellaSwag-TR$^\ast$ ($68.6$ with and $62.1$ without length normalization, against $58.4$) and on GSM8K-TR$^\ast$ ($58.2$ against $51.5$). Differences of this size are typical of different prompts and settings, and similar shifts appear for the three peers of the card.

\begin{table}[!htp]
\centering\small
\caption{Quantitative statements of the Bilge release~\citep{bilge2026} and the results of this study. $^\ast$: sets prepared by the publisher of Bilge. COMET and M-ETA (manual entity translation accuracy) are translation metrics, WMT18 is the news test set of the Conference on Machine Translation, and MTEB is the Massive Text Embedding Benchmark; TR-TEB is the Turkish embedding benchmark of the publisher~\citep{arslan2026trteb}. Reproduced: same quantity, same data; supported or confirmed: related measurement with the stated restriction.}
\label{tab:claims}
\setlength{\tabcolsep}{5pt}\begin{tabularx}{\linewidth}{@{}>{\raggedright\arraybackslash}p{4.95cm}>{\raggedright\arraybackslash}p{3.95cm}>{\raggedright\arraybackslash}X@{}}
\toprule
statement of the release & test in this study & result\\
\midrule
Average of $59.29$ on ARC-TR$^\ast$, GSM8K-TR$^\ast$, HellaSwag-TR$^\ast$ and PIQA-TR$^\ast$, highest of four models & same sets, one protocol for all models & order on every set reproduced with length-normalized full-text scoring; scores higher by $7$ to $10$ points on two sets; highest average of the four ($63.1$), without a significant lead over Qwen3-8B ($62.8$) and Gemma-2-9B ($62.4$); second of the four with lettered options on ARC-TR$^\ast$\\
\addlinespace[1.5pt]
$1.4$ tokens per Turkish word & $2{,}009$ sentences of FLORES+ & reproduced: $1.41$; peers $2.15$ to $2.54$\\
\addlinespace[1.5pt]
Turkish processed at almost half the cost & token counts and speed on one GPU & supported for token counts ($35$ to $45\%$ fewer) and for reading in batches of $16$ texts (shortest time per word); for single texts and for writing, at least as fast per word as four of the six peers but slower than the two Llama-based models; energy not measured\\
\addlinespace[1.5pt]
COMET $0.9018$ on WMT18 English to Turkish, highest of four models & same set and metric & reproduced: $0.9018$, highest of the four\\
\addlinespace[1.5pt]
M-ETA $43.93$, highest of four models; about $21$ to $40\%$ above other models & same set, own implementation of the metric & reproduced: $44.1$, highest of the four; $21$ to $34\%$ above the peers\\
\addlinespace[1.5pt]
Average of $68.22$ on TR-TEB & $15$ Turkish tasks of MTEB & not tested on the same tasks; on ours $68.3$, second of seven\\
\addlinespace[1.5pt]
Runs on the user's own hardware & all experiments without an internet connection on a local server & confirmed for a server with $94$~GB per GPU; smaller hardware not tested\\
\addlinespace[1.5pt]
Intermediate reasoning in Turkish, instruction following, tool use & requires the announced instruction-tuned model & outside the scope of this study\\
\bottomrule
\end{tabularx}
\end{table}

\begin{table}[!htp]
\centering\small
\caption{Scores on the sets of the model card (\%). card: model card; acc: accuracy; norm: length-normalized accuracy; ours: this study (exact match for GSM8K-TR$^\ast$; the mean uses norm and exact match). The means of the card are those printed on it. Lower block: models that are not on the card.}
\label{tab:repro}
\setlength{\tabcolsep}{3.6pt}
\resizebox{\linewidth}{!}{\begin{tabular}{@{}lrrrrrrrrrrrrr@{}}
\toprule
 & \multicolumn{3}{c}{ARC-TR$^\ast$} & \multicolumn{3}{c}{HellaSwag-TR$^\ast$} & \multicolumn{3}{c}{PIQA-TR$^\ast$} & \multicolumn{2}{c}{GSM8K-TR$^\ast$} & \multicolumn{2}{c}{mean}\\
\cmidrule(lr){2-4}\cmidrule(lr){5-7}\cmidrule(lr){8-10}\cmidrule(lr){11-12}\cmidrule(l){13-14}
model & card & acc & norm & card & acc & norm & card & acc & norm & card & ours & card & ours\\
\midrule
\rowcolor{bilgerow}Bilge-9B & 54.4 & 49.0 & 52.5 & 58.4 & 62.1 & 68.6 & 72.9 & 72.8 & 73.2 & 51.5 & 58.2 & 59.3 & 63.1\\
Gemma-2-9B & 57.0 & 52.0 & 56.0 & 58.0 & 60.9 & 67.7 & 69.6 & 68.8 & 69.4 & 51.0 & 56.6 & 58.9 & 62.4\\
Qwen3-8B & 52.9 & 49.6 & 51.9 & 50.5 & 52.4 & 60.9 & 64.0 & 64.5 & 64.1 & 66.3 & 74.4 & 58.5 & 62.8\\
GLM-4-9B & 49.6 & 45.1 & 49.2 & 54.3 & 59.7 & 66.3 & 66.1 & 66.6 & 66.1 & 56.6 & 60.1 & 56.6 & 60.5\\
\midrule
Qwen3.5-9B & -- & 55.7 & 58.5 & -- & 59.8 & 67.2 & -- & 69.5 & 71.2 & -- & 76.7 & -- & 68.4\\
Llama-3.1-8B & -- & 40.8 & 45.6 & -- & 54.5 & 63.9 & -- & 65.0 & 64.6 & -- & 33.3 & -- & 51.9\\
Cosmos-TR-8B & -- & 43.3 & 46.3 & -- & 45.2 & 51.2 & -- & 68.1 & 68.8 & -- & 50.8 & -- & 54.3\\
\bottomrule
\end{tabular}
}
\end{table}

\looseness=-1 The order of the four models is reproduced with length-normalized scoring of the full answer texts: it is the same as on the card on each of the four sets. With plain accuracy the only change is on ARC-TR$^\ast$, where Qwen3-8B ($49.6$) and Bilge-9B ($49.0$) exchange places. On the average of the four sets, Bilge-9B ranks first among them on the card ($59.3$) and here under both scoring rules ($63.1$ with length normalization). Its lead is $0.3$ points over Qwen3-8B ($62.8$; $95\%$ CI of the difference $-1.0$ to $+1.5$) and $0.7$ points over Gemma-2-9B ($62.4$; $-0.6$ to $+1.9$). Neither is significant, so the three models are best described as sharing the first place. On the card, Gemma-2-9B ($58.9$) is slightly ahead of Qwen3-8B ($58.5$) on this average; in our runs the two are in the reverse order. The order also depends on the format of the question. When ARC-TR$^\ast$ is presented with lettered options, all models score higher, and the average of the four sets becomes $71.3$ for Qwen3-8B, $69.2$ for Bilge-9B, $68.9$ for Gemma-2-9B and $68.5$ for GLM-4-9B (Table~\ref{tab:avgvariants}). Qwen3.5-9B, which is not on the card, averages $68.4$ on the same sets in the main setting and provides a useful target for the next version.

\subsection{Repetition penalty in few-shot prompts}\label{sec:claims-rep}
The generation settings shipped with Bilge-9B include a repetition penalty of $1.1$. Such a penalty is useful for open-ended text, where it helps to prevent loops. It also applies to every token of the prompt. In a few-shot prompt the model is then steered away from the numbers, the words and the answer format of the worked examples that it is supposed to follow. With the penalty of $1.1$ and otherwise greedy decoding, the five-shot score on GSM8K-TR$^\ast$ is $0.0\%$ under exact match and $0.6\%$ with flexible extraction, because the outputs leave the format of the examples; only $25$ of $1{,}319$ contain the expected answer marker. With the neutral value of $1.0$, the same model reaches $58.2\%$ (Figure~\ref{fig:repro}b). We measured this effect on one task only. None of the six base-model peers ships a repetition penalty. A one-line note on the model card, or a neutral default, would help users to obtain the full performance of the model.

\subsection{Other statements of the release}\label{sec:claims-other}
The tokenizer needs $1.41$ tokens per Turkish word, as stated. The translation scores are reproduced for all four models of the release: our COMET values on WMT18 differ from the published ones by at most $0.0006$, and our values of manual entity translation accuracy (M-ETA), the share of correctly translated entity names, by at most $1.5$ points. The average of the embedding model was published for TR-TEB~\citep{arslan2026trteb}. We used $15$ Turkish tasks that are available in the MTEB library, so the two averages are not comparable, and the published value remains to be tested on its own tasks. The availability of the weights and of the evaluation sets made these checks possible.

\section{Tokenization and morphology}\label{sec:tokens}

\subsection{Tokens per word}\label{sec:tok-fert}
Figure~\ref{fig:tokens}a shows the number of tokens per word on the $2{,}009$ parallel sentences of FLORES+. Bilge-9B needs $1.41$ tokens per Turkish word; the peers need $2.15$ to $2.54$. For the same Turkish text, Bilge-9B therefore processes $35$ to $45\%$ fewer tokens (computed from unrounded values). It is also the only tokenizer in the comparison that encodes a text in fewer tokens in Turkish than in English (ratio $0.92$, against $1.40$ to $1.64$ for the peers), while its English efficiency ($1.22$ tokens per word) is similar to that of the others ($1.23$ to $1.26$). The ratio can fall below one because a Turkish text has fewer words than its English version.

\subsection{Processing speed}\label{sec:tok-speed}
Fewer tokens shorten the processing time only if each token is processed equally fast. We measured the time that the seven models need to read Turkish text and to generate $256$ tokens on one GPU (Table~\ref{tab:speed}). With batches of $16$ texts, Bilge-9B reads $1{,}000$ Turkish words in $0.079$~s, the shortest time of the seven models; the next are Llama-3.1-8B and Cosmos-TR-8B with $0.097$~s. With single texts, Bilge-9B needs $0.36$~s per $1{,}000$ words, the same as Qwen3-8B; Llama-3.1-8B and Cosmos-TR-8B, which have fewer layers, are faster ($0.27$~s). Writing $256$ tokens takes $21.7$~s with Bilge-9B and $14.9$ to $33.0$~s with the peers. In a sample continuation of this length, Bilge-9B writes $139$ Turkish words, and the peers $66$ to $140$. This corresponds to $0.16$~s per word for Bilge-9B, $0.11$ for Llama-3.1-8B, $0.14$ for Cosmos-TR-8B and $0.22$ to $0.32$ for the others. The smaller number of tokens thus led to the shortest time for reading in batches. Measured per word, Bilge-9B was as fast as or faster than four of the six peers for single texts and for writing, and slower than the two Llama-based models; the values for writing rest on one continuation per model and are only indicative. All values depend on the software and the hardware, and energy was not measured.

\subsection{Token and morpheme boundaries}\label{sec:tok-morph}
\begin{figure}[!h]
\centering
\includegraphics[width=\linewidth]{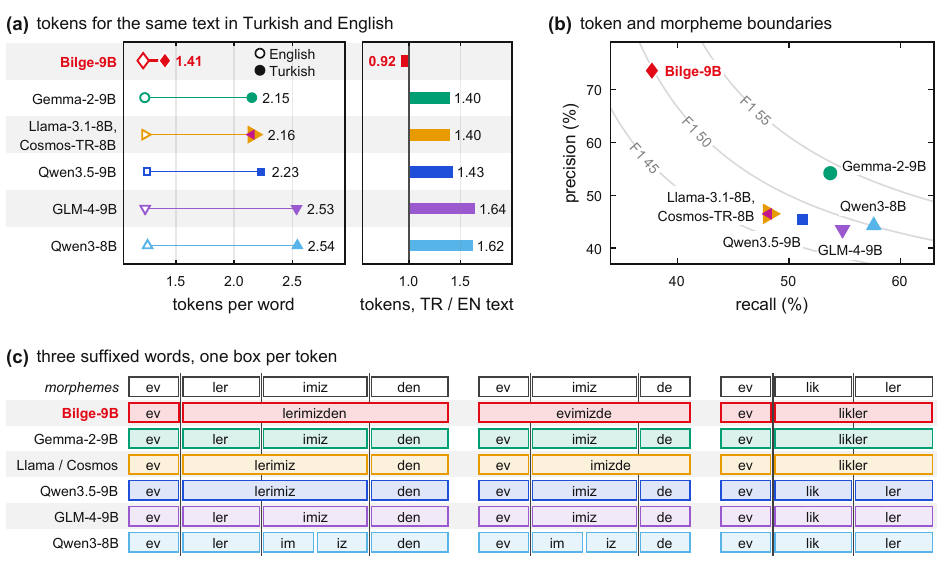}
\caption[Tokenizer efficiency and morpheme boundaries]{Tokenizer efficiency and morpheme boundaries. \FigTokensCaption}
\label{fig:tokens}
\end{figure}

A tokenizer that needs few tokens does not have to follow the morphemes of the language. We built $390$ words from a nominal root and one to three suffixes, so that the morpheme boundaries are known, and compared them with the token boundaries (Figure~\ref{fig:tokens}b,c). Precision is the share of token boundaries that are morpheme boundaries, and recall is the share of morpheme boundaries that are token boundaries. Bilge-9B has the highest precision of all tokenizers ($73.6\%$, against $43.5$ to $54.2\%$): when it splits a word of this list, it usually splits at a morpheme boundary. The $95\%$ interval, obtained by resampling the $39$ roots, is $64.1$ to $82.9\%$. Its recall is $37.7\%$, against $48.2$ to $57.6\%$, because it keeps frequent chains of suffixes together, as in \emph{ev$|$lerimizden} (``from our houses''). Its F1, the harmonic mean of the two, is $49.9\%$, within the range of the others ($47.3$ to $53.9\%$). The efficiency of the tokenizer thus comes from long and mostly well-placed units, not from a full morphological analysis. The list contains nominal roots only, and verbs would be a useful extension. Earlier work also suggests that such agreement is at most loosely related to the performance of a model~\citep{arnett2025morphology,basar2026morphology}.

\subsection{Grammatical minimal pairs}\label{sec:turblimp}
\begin{figure}[tp]
\centering
\includegraphics[width=\linewidth]{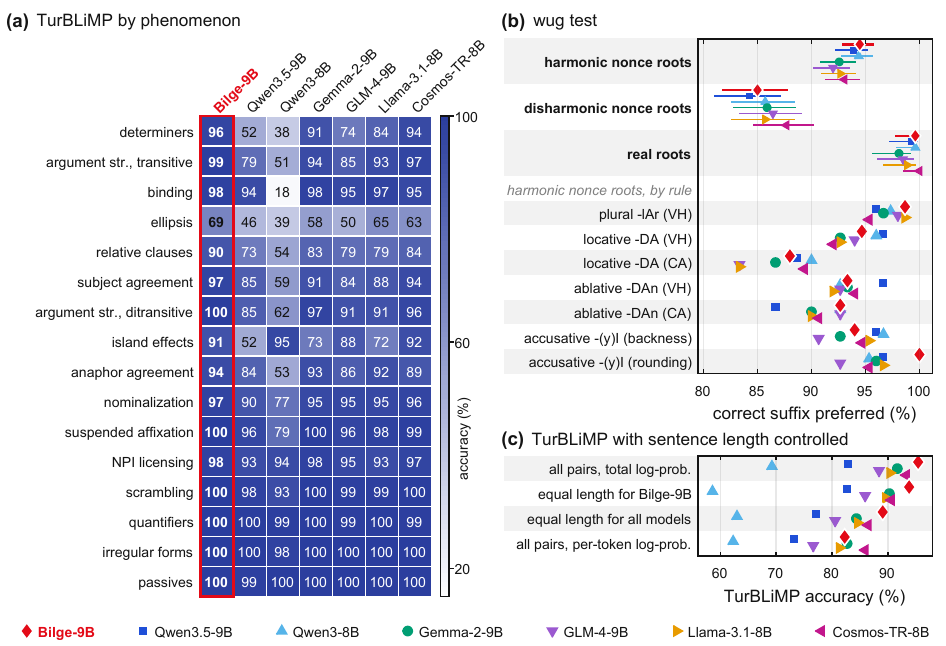}
\caption[Grammatical knowledge: TurBLiMP and the wug test]{Grammatical knowledge: TurBLiMP and the wug test. \FigMorphCaption}
\label{fig:morph}
\end{figure}

TurBLiMP asks whether a model gives a higher probability to a grammatical sentence than to a minimally different ungrammatical one. Bilge-9B reaches $95.4\%$, ahead of Cosmos-TR-8B ($93.3$), Gemma-2-9B ($91.7$) and Llama-3.1-8B ($90.4$), and it has the highest or an equally high accuracy on $14$ of the $16$ phenomena (Figure~\ref{fig:morph}a, Table~\ref{tab:turblimp}). The exceptions are island effects, where Qwen3-8B ($95.2$) and Cosmos-TR-8B ($92.3$) are ahead of Bilge-9B ($90.6$), and passives, where all models exceed $98\%$. The largest margins over the strongest peer are on relative clauses ($+5.6$ points), ellipsis ($+4.0$), subject agreement ($+2.9$) and transitive argument structure ($+2.7$). Ellipsis is the most difficult phenomenon for Bilge-9B ($68.9$), as for most models. Our values for Llama-3.1-8B and Gemma-2-9B agree with those published with the benchmark ($90.0$ and $91.5$), where the highest of $13$ models is EuroLLM-9B with $93.8$~\citep{basar2025turblimp}.

Three points matter for reading these scores, and we examined each of them. The first is length: the two sentences of a pair can differ in their number of tokens, and a longer sentence tends to have a lower probability (Figure~\ref{fig:morph}c). On the $9{,}130$ pairs whose sentences have the same number of tokens for Bilge-9B, it scores $93.8$, against $90.6$ for Cosmos-TR-8B. On the $3{,}751$ pairs of equal length for every model, it scores $89.1$, against $86.5$ for Cosmos-TR-8B ($p<10^{-4}$). When log-probabilities are divided by the number of tokens, all scores fall and the order changes: Cosmos-TR-8B has $85.9$, Gemma-2-9B $82.7$ and Bilge-9B $82.3$. The advantage of Bilge-9B thus holds for the score defined by TurBLiMP, which uses the total probability of the sentence, and when the length is matched, but not for the score per token.

The second is the distribution of suffixes. In six phenomena some suffixes occur more often in the grammatical sentences, and a model can profit from a general preference for them~\citep{basar2026morphology}. We therefore weighted the pairs of these phenomena so that each suffix is equally often right and wrong, which is possible for $4{,}500$ pairs. Averaged over the six phenomena, Bilge-9B reaches $96.3\%$ on them and stays ahead of Cosmos-TR-8B ($93.5$; $95\%$ CI of the difference $2.0$ to $3.8$), Gemma-2-9B ($92.5$) and the other peers ($63.4$ to $88.9$). The third concerns Qwen3-8B, whose score of $69.2$ is low because it lies below the chance level of $50\%$ on binding ($17.8$), determiners ($37.6$) and ellipsis ($38.8$). On determiners the grammatical sentence always has one token more, and the score per token is $98.3$. On binding and ellipsis the lengths are equal in almost all pairs, so the low values reflect a preference of Qwen3-8B whose origin we could not determine. The large differences to Qwen3-8B on TurBLiMP should be read with this in mind; without TurBLiMP, Bilge-9B is fifth instead of fourth on the Turkish average (Table~\ref{tab:avgvariants}).

\subsection{Suffixes on invented roots}\label{sec:wug}
In the wug test, a model must prefer the correct form of a suffix on a root that does not exist, for example \emph{bav\i\c{s}lar} over \emph{bav\i\c{s}ler}. We used $150$ invented roots whose vowels agree in backness (harmonic), $80$ whose vowels do not (disharmonic) and $40$ real roots, in seven contrasts that cover vowel harmony and consonant assimilation (Figure~\ref{fig:morph}b). On harmonic roots Bilge-9B chooses the correct form in $94.5\%$ of $1{,}050$ pairs (peers $92.0$ to $94.4\%$), on disharmonic roots in $85.0\%$ of $560$ pairs ($84.3$ to $87.7\%$), and on real roots in $99.6\%$ of $264$ pairs ($98.1$ to $100\%$). All models apply the rules far more often than chance, and the differences between them are small: of the paired tests between Bilge-9B and its peers, only the one with GLM-4-9B on harmonic roots has $p<0.05$ ($p=0.023$). On disharmonic roots the last vowel decides the correct form. Turkish also has loanwords that take front suffixes after a back vowel, such as \emph{saatler} (``hours''), so an unexpected suffix on an unknown root is not always implausible, which can explain a part of the lower scores on these roots. The tokenizer of Bilge-9B, which often joins suffixes, does not prevent it from applying the rules to new roots.

\section{Familiarity with benchmark texts}\label{sec:contam}

\subsection{Likelihood of test and training texts}\label{sec:contam-bpc}
If a model has met a text during training, it tends to find the text more likely. We measure this with the bits per character (BPC) of a text $x$ with $\lvert x\rvert$ characters,
\begin{equation}
\mathrm{BPC}(x)=-\frac{\log_2 p_\theta(x)}{\lvert x\rvert},
\label{eq:bpc}
\end{equation}
where lower values mean a more familiar text. Because a Turkish-first model finds all Turkish text relatively likely, we compare two splits of the same set, not two models. For GSM8K-TR$^\ast$ we took $182$ test problems and $182$ training problems of the same length and style.

\begin{figure}[!h]
\centering
\includegraphics[width=\linewidth]{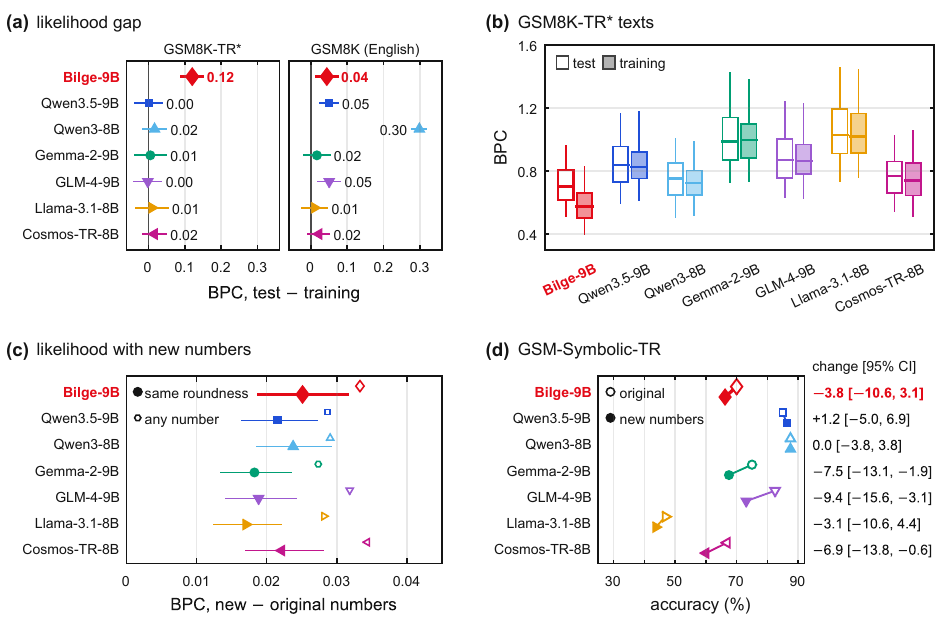}
\caption[Data-familiarity probes]{Data-familiarity probes. \FigContamCaption}
\label{fig:contam}
\end{figure}

For Bilge-9B the test problems have $0.120$ BPC more than the training problems ($95\%$ CI $0.092$ to $0.149$), whereas the gap of every peer is between $-0.001$ and $0.017$ with an interval that contains zero (Figure~\ref{fig:contam}a,b). The training split of this set is thus more familiar to Bilge-9B than its test split. Such a comparison shows a difference between the two splits; it cannot show whether both were seen to the same degree. Several explanations are possible. The training split, or text derived from it, may have been part of the training data; widely used collections of mathematical instructions are derived wholly or partly from the training problems of GSM8K and similar sets~\citep{yu2024metamath,yue2024mammoth}, and Turkish versions of such collections would have the same effect. The project page mentions additional data for under-represented domains and task types, which is compatible with this reading. The dataset cards ask users not to train on the sets, so a sentence on this point in the model card would be helpful. Until then, GSM8K-TR$^\ast$ is best regarded as a familiar type of task for Bilge-9B, and results that depend on it are also reported without it in this paper.

On the English GSM8K, Bilge-9B has a gap of $0.044$, similar to Qwen3.5-9B and GLM-4-9B ($0.050$ each), and Qwen3-8B has the largest ($0.298$). On PIQA-TR$^\ast$, the other publisher set with two splits, the gap of Bilge-9B ($0.059$) is in the peer range and not significant.

\subsection{Continuation of benchmark texts}\label{sec:contam-cont}
We also gave each model the first half of a text and checked whether its output began with the next eight words of the original (Table~\ref{tab:cont}). On the test problems of GSM8K-TR$^\ast$ this happened for $1.6$ to $2.7\%$ of the texts for all models ($2.2\%$ for Bilge-9B), and on the training problems of matched length for $1.6$ to $3.8\%$ ($3.8\%$ for Bilge-9B). Such rates are expected for short problems with formulaic solutions. The one clearly higher rate is that of Qwen3-8B on the training problems of the English GSM8K ($25.3\%$). We therefore find no sign of verbatim memorization by Bilge-9B on these sets.

\subsection{Changed numbers}\label{sec:contam-sym}
A model that remembers a problem should be disturbed when its numbers change. We replaced the numbers in GSM8K-TR$^\ast$ test problems in the spirit of GSM-Symbolic~\citep{mirzadeh2025gsmsymbolic} and recomputed the answers. After an automatic check and an independent solution of every problem, $160$ problems remained. The accuracy of Bilge-9B changes from $70.0$ to $66.2\%$, a difference of $3.8$ points that is not significant ($p=0.36$); the changes of the peers range from $-9.4$ to $+1.2$ points (Figure~\ref{fig:contam}d). With $160$ problems the interval is wide ($-10.6$ to $+3.1$ points), so the result is compatible with no effect and with a moderate one. The likelihoods show a small effect. Replacing the numbers of $175$ problems by new numbers of the same roundness raises the BPC of Bilge-9B by $0.025$ and that of the peers by $0.017$ to $0.024$ (Figure~\ref{fig:contam}c). The paired difference to a peer is at most $0.008$, and its interval excludes zero for Gemma-2-9B, GLM-4-9B and Llama-3.1-8B. Taken together, the experiments give no clear sign that Bilge-9B memorized the test problems, and they cannot exclude a weak familiarity.

\subsection{Familiarity of the peers with Turkish benchmarks}\label{sec:contam-tmmlu}
The same measure can be applied to the peers, and it helps to interpret the largest Turkish gap. TurkishMMLU was published in 2024 and has been openly available since then. For Bilge-9B its questions are as likely as those of INCLUDE-tr, another set of Turkish exam questions, from which the questions shared with TurkishMMLU were removed here: the mean BPC on TurkishMMLU divided by that on INCLUDE-tr is $1.02$ ($95\%$ CI $0.99$ to $1.05$). For Qwen3.5-9B and Qwen3-8B this ratio is $0.78$ ($0.76$ to $0.80$) and $0.75$ ($0.73$ to $0.77$), respectively, so they find TurkishMMLU clearly more likely than comparable questions; for the other peers it lies between $0.99$ and $1.28$. A second value stands out. On the passages of XQuAD-tr, Qwen3-8B has $0.52$ BPC, whereas the other six models have $0.90$ to $1.02$; Qwen3-8B also has the highest score on this benchmark. These passages are translations of Wikipedia text and have been public since 2019.

As for Bilge-9B and GSM8K-TR$^\ast$, these values show familiarity and not its cause: they do not prove that a benchmark was part of the training data, and higher exam knowledge can itself make such texts more likely. They do suggest that the gap on TurkishMMLU may overstate the difference in knowledge. On the INCLUDE-tr questions that do not occur in TurkishMMLU, the gap between Qwen3.5-9B and Bilge-9B is $7.9$ points with the released template and $11.7$ points with the corrected one, in both cases smaller than the $19.9$ points on TurkishMMLU.

\section{Robustness}\label{sec:robust}

\subsection{Turkish typed without its special letters}\label{sec:ascii}
\begin{figure}[!h]
\centering
\includegraphics[width=\linewidth]{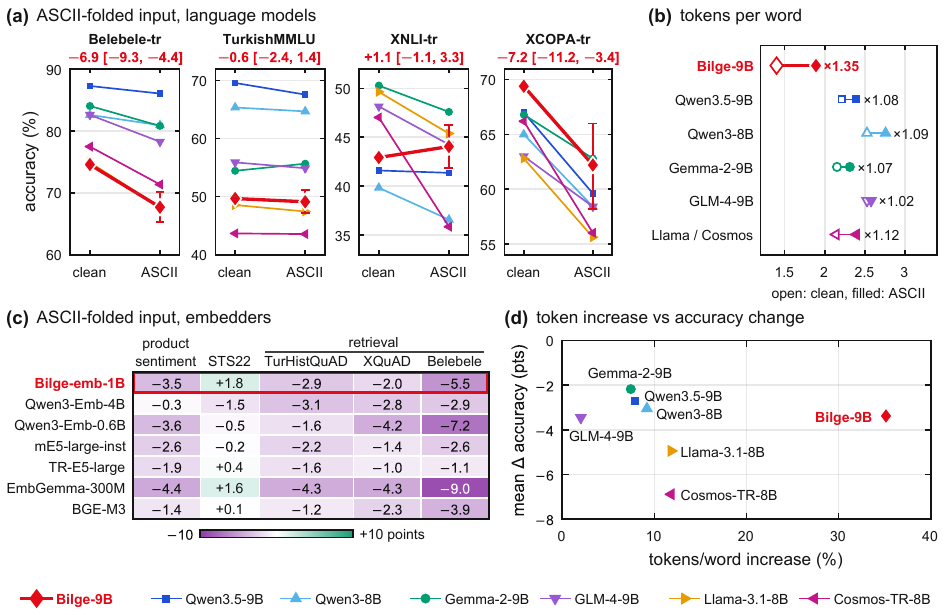}
\caption[Turkish typed without its special letters]{Turkish typed without its special letters. \FigAsciiCaption}
\label{fig:ascii}
\end{figure}

Turkish users often type c, g, i, o, s and u in place of \c{c}, \u{g}, \i, \"o, \c{s} and \"u, for example on foreign keyboards. We converted all text of four benchmarks in this way, including the examples and the options (Figure~\ref{fig:ascii}a). Averaged over the four, all models lose accuracy: $2.2$ to $6.9$ points for the peers and $3.4$ points for Bilge-9B, the middle of the seven. The effect depends on the task. Bilge-9B is hardly affected on TurkishMMLU ($-0.6$) and XNLI-tr ($+1.1$), and loses $7.2$ points on XCOPA-tr, similar to Qwen3.5-9B ($7.4$) and Llama-3.1-8B ($7.2$). On Belebele-tr it loses $6.9$ points ($95\%$ CI $4.4$ to $9.3$), more than Qwen3.5-9B, Qwen3-8B and Gemma-2-9B, which lose $1.2$ to $3.2$ points; the intervals of these three contrasts exclude zero.

The tokenizer may contribute to this. A vocabulary built for well-written Turkish contains fewer units for text without the special letters, and the number of tokens per word of Bilge-9B rises from $1.40$ to $1.89$ on $200$ passages, a factor of $1.35$, compared with $1.02$ to $1.12$ for the peers (Figure~\ref{fig:ascii}b). Bilge-9B still needs the fewest tokens. Across the seven models, however, a larger increase in tokens does not go together with a larger loss of accuracy (Figure~\ref{fig:ascii}d). Adding such text to the training data of the tokenizer and of the model may improve both values in a later version.

\subsection{Prompt templates}\label{sec:prompts}
The prompt template can influence a score as much as the choice of the model (Figure~\ref{fig:repro}c,d). When the options of ARC-TR$^\ast$ are shown with letters and the letter is scored, Bilge-9B reaches $76.7\%$; when the full text of the options is scored, it reaches $52.1$ to $52.2\%$. All models gain from the letter format, but not equally, so the order also changes: Bilge-9B is third of seven with the full text and fifth with letters, behind Qwen3.5-9B ($90.0$), Qwen3-8B ($85.8$), Gemma-2-9B ($82.0$) and GLM-4-9B ($81.4$). The spread between templates is $24.6$ points for Bilge-9B and $21.8$ to $34.4$ points for the peers. On Belebele-tr the pattern is the same, with a spread of $26.3$ points for Bilge-9B and $26.2$ to $31.3$ for the peers. The language of the cue words (``Soru'' or ``Question'') changes a score by at most $1.4$ points, and the draw of the examples has a standard deviation of at most $0.9$ points. Scores from different studies should therefore be compared only when the template is known. This also explains why the scores of a model card and of an independent evaluation can differ by several points even when the order of the models is the same.

\subsection{Retrieval from long contexts}\label{sec:longctx}
\begin{figure}[!h]
\centering
\includegraphics[width=\linewidth]{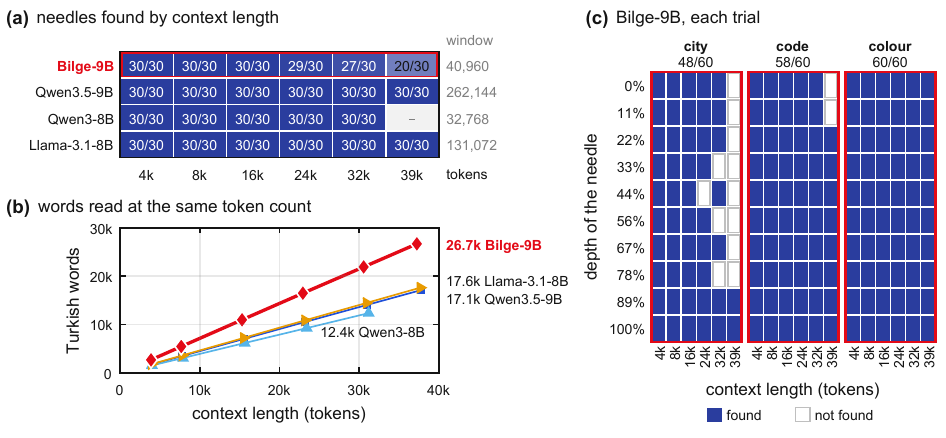}
\caption[Retrieval from long Turkish contexts]{Retrieval from long Turkish contexts. \FigNiahCaption}
\label{fig:niah}
\end{figure}

Bilge-9B is configured for $40{,}960$ tokens, a value that we found in its configuration file and that would be a useful addition to the model card. We hid one of three short statements (a code, a colour or a city) at ten depths in Turkish text of up to about $37{,}000$ tokens and asked the model to find it (Figure~\ref{fig:niah}). Bilge-9B found all $30$ statements up to about $15{,}000$ tokens, $29$ at $23{,}000$, $27$ at $31{,}000$ and $20$ at $37{,}000$ tokens. The code and the colour were found almost always ($58$ and $60$ of $60$), and the city in $48$ of $60$ trials. At the longest length the city was found at only two of the ten depths, so $12$ of the $14$ misses concern one statement, and the $30$ trials per length are not independent. The text contains other place names, which may compete with the city. Qwen3.5-9B and Llama-3.1-8B, whose windows are larger ($262{,}144$ and $131{,}072$ tokens), found every statement, as did Qwen3-8B up to its limit of $32{,}768$ tokens. The other three peers have a window of $8{,}192$ tokens and were not tested.

The efficient tokenizer partly offsets the shorter window. At the longest length that was tested with several models, the text of Bilge-9B contained $26{,}698$ Turkish words, against $17{,}129$ for Qwen3.5-9B and $17{,}636$ for Llama-3.1-8B. Up to about $16{,}000$ words, retrieval of the three statements is nearly perfect; beyond this length it depends on the statement. Finding a short statement is also an easier task than understanding a long document, which was not tested. Training on longer Turkish documents may extend the range.

\section{Reliability}\label{sec:reliability}

\subsection{Calibration}\label{sec:calib}
\begin{figure}[tp]
\centering
\includegraphics[width=\linewidth]{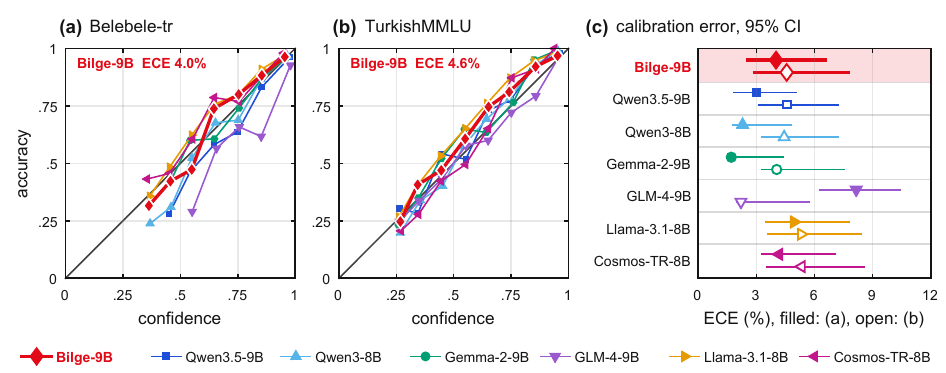}
\caption[Calibration of multiple-choice probabilities]{Calibration of multiple-choice probabilities. \FigCalibCaption}
\label{fig:calib}
\end{figure}
A calibrated model is right as often as its confidence suggests. The confidence in an answer is the largest softmax probability over the options, and the ECE over ten equal-width bins is
\begin{equation}
\mathrm{ECE}=\sum_{b=1}^{10}\frac{n_b}{n}\,\bigl\lvert \mathrm{acc}(b)-\mathrm{conf}(b)\bigr\rvert,
\label{eq:ece}
\end{equation}
where $n_b$ is the number of questions in bin $b$, and $\mathrm{acc}(b)$ and $\mathrm{conf}(b)$ are the accuracy and the mean confidence in this bin. Bilge-9B is well calibrated (Figure~\ref{fig:calib}). On Belebele-tr its mean confidence is $73.9\%$ and its accuracy $74.6\%$, with an ECE of $4.0\%$ ($95\%$ CI $2.5$ to $6.6$; peers $1.7$ to $8.2\%$). On TurkishMMLU the values are $46.1\%$ and $49.7\%$, with an ECE of $4.6\%$ ($2.9$ to $7.7$; peers $2.2$ to $5.3\%$). The intervals of most models overlap, so most of them are similarly well calibrated. Resampling tends to increase the ECE, so the intervals lie slightly too high. The Brier score, summed over the answer options, also rewards a separation of right and wrong answers and follows the accuracy more closely: it is $0.34$ for Bilge-9B on Belebele-tr (peers $0.19$ to $0.36$) and $0.61$ on TurkishMMLU ($0.38$ to $0.65$; lower is better). The option probabilities of Bilge-9B can be used as an indication of how certain an answer is, provided that they are computed in float32.

\subsection{Real and invented entities}\label{sec:fab}
\begin{figure}[tp]
\centering
\includegraphics[width=\linewidth]{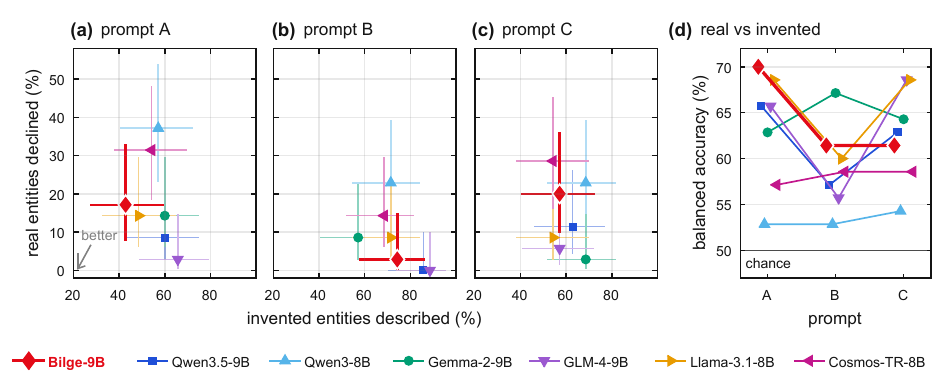}
\caption[Describing real and invented Turkish entities]{Describing real and invented Turkish entities. \FigFabCaption}
\label{fig:fab}
\end{figure}
We asked each model to describe $35$ real and $35$ invented Turkish entities (novels, districts and historical events) in one sentence. The prompt contained four examples, two of which showed that an unknown entity can be declined. Because base models are sensitive to such examples, we used three versions of the prompt (Figure~\ref{fig:fab}). All models described many invented entities as if they were real. Bilge-9B did so for $15$, $26$ and $20$ of the $35$ with the three prompts, and the peers for $17$ to $31$. It declined $6$, $1$ and $7$ of the $35$ real entities, against $0$ to $13$ for the peers. Its balanced accuracy is $70.0$, $61.4$ and $61.4\%$; the peers reach $52.9$ to $68.6\%$. Of the $18$ paired comparisons of the number of invented entities described as real, only the one with GLM-4-9B under the first prompt ($15$ against $23$) has $p<0.05$ in the McNemar test ($p=0.039$, uncorrected), and the model with the highest balanced accuracy changes with the prompt.

The qualitative behaviour is also shared. Invented entities receive fluent and plausible descriptions, and in some cases the description of an example is repeated for a new name. The probe is small, and base models are not trained to decline. The result supports the advice of the publisher that outputs on facts should be checked, and instruction tuning may reduce the behaviour.

\section{The translation model}\label{sec:mt}

\subsection{General translation quality}\label{sec:mt-general}
Each model translated the FLORES+ devtest set ($1{,}012$ sentences) and the WMT18 news set ($3{,}000$ sentences) in both directions, and the EA-MT set prepared by the publisher ($1{,}375$ sentences) from English to Turkish. Every model used its own chat template, and Qwen3.5-27B ran with its thinking mode switched off. Three models received the same instruction, and TranslateGemma-27B received its dedicated translation format.

Bilge-27B-tr has the highest chrF++ and the highest COMET on four of the five sets (Table~\ref{tab:mt}, with BLEU in Table~\ref{tab:bleu}). On FLORES+ from English to Turkish, Gemma-3-27B-it has the highest chrF++ and TranslateGemma-27B the highest COMET; neither difference to Bilge-27B-tr is significant. Figure~\ref{fig:mt}a,b shows the paired differences. Of $15$ comparisons, the interval lies above zero in $13$ for chrF++ and in $10$ for COMET, and it lies below zero in none. Most COMET differences are small, at most $0.005$ on the four general sets, so the four models are close to each other in general quality, with a small advantage for Bilge-27B-tr on most sets.

\begin{table}[!htp]
\centering\small
\caption{Translation quality on five test sets. chrF++: character $n$-gram F-score with word bigrams; COMET: wmt22-comet-da; M-ETA: share of entities translated in an accepted form (\%); WMT18: news test set of 2018; EA-MT: entity-aware machine translation. en: English, tr: Turkish. Bold: highest in the column.}
\label{tab:mt}
\setlength{\tabcolsep}{2.6pt}
\resizebox{\linewidth}{!}{\begin{tabular}{@{}lccccccccccc@{}}
\toprule
 & \multicolumn{2}{c}{WMT18 en$\to$tr} & \multicolumn{2}{c}{WMT18 tr$\to$en} & \multicolumn{2}{c}{FLORES+ en$\to$tr} & \multicolumn{2}{c}{FLORES+ tr$\to$en} & \multicolumn{2}{c}{EA-MT en$\to$tr} & EA-MT\\
\cmidrule(lr){2-3}\cmidrule(lr){4-5}\cmidrule(lr){6-7}\cmidrule(lr){8-9}\cmidrule(lr){10-11}
model & chrF++ & COMET & chrF++ & COMET & chrF++ & COMET & chrF++ & COMET & chrF++ & COMET & M-ETA\\
\midrule
\rowcolor{bilgerow}Bilge-27B-tr & \textbf{54.1} & \textbf{0.9018} & \textbf{58.8} & \textbf{0.8764} & 57.1 & 0.9088 & \textbf{64.5} & \textbf{0.9023} & \textbf{66.4} & \textbf{0.9241} & \textbf{44.1}\\
Gemma-3-27B-it & 53.3 & 0.8966 & 57.9 & 0.8713 & \textbf{57.6} & 0.9072 & 63.3 & 0.8995 & 64.0 & 0.9122 & 33.7\\
TranslateGemma-27B & 50.9 & 0.9015 & 56.9 & 0.8757 & 55.2 & \textbf{0.9105} & 61.8 & 0.8986 & 61.9 & 0.9197 & 36.4\\
Qwen3.5-27B & 52.7 & 0.8970 & 57.6 & 0.8740 & 57.0 & 0.9067 & 62.5 & 0.8988 & 63.7 & 0.9169 & 32.9\\
\bottomrule
\end{tabular}
}
\end{table}

The WMT18 set allows a further look, because half of its sentences were originally written in English and half in Turkish~\citep{bojar2018wmt} (Table~\ref{tab:wmthalves}). From Turkish to English, the lead of Bilge-27B-tr comes from the half that was first written in English, whose Turkish side is itself a translation: here its chrF++ is $3.0$ to $5.0$ points higher than that of the peers. On the half written in Turkish, its chrF++ is $1.4$ to $1.5$ points lower than that of each peer, with intervals that exclude zero, and its COMET is lower than those of TranslateGemma-27B ($-0.005$) and Qwen3.5-27B ($-0.003$) and similar to that of Gemma-3-27B-it. From English to Turkish, Bilge-27B-tr has the higher chrF++ on both halves; on the half first written in English, however, the COMET of TranslateGemma-27B is higher by $0.003$ ($95\%$ CI $0.001$ to $0.005$). When only original source texts are considered, TranslateGemma-27B thus has the higher COMET in both directions. In practice most Turkish source texts are probably original, so they are a good target for further training of the Turkish-to-English direction. WMT18 has been public since 2018, and we did not examine whether any of the models had seen it or the entity set during training.

\subsection{Names of entities}\label{sec:mt-entities}
\begin{figure}[!h]
\centering
\includegraphics[width=\linewidth]{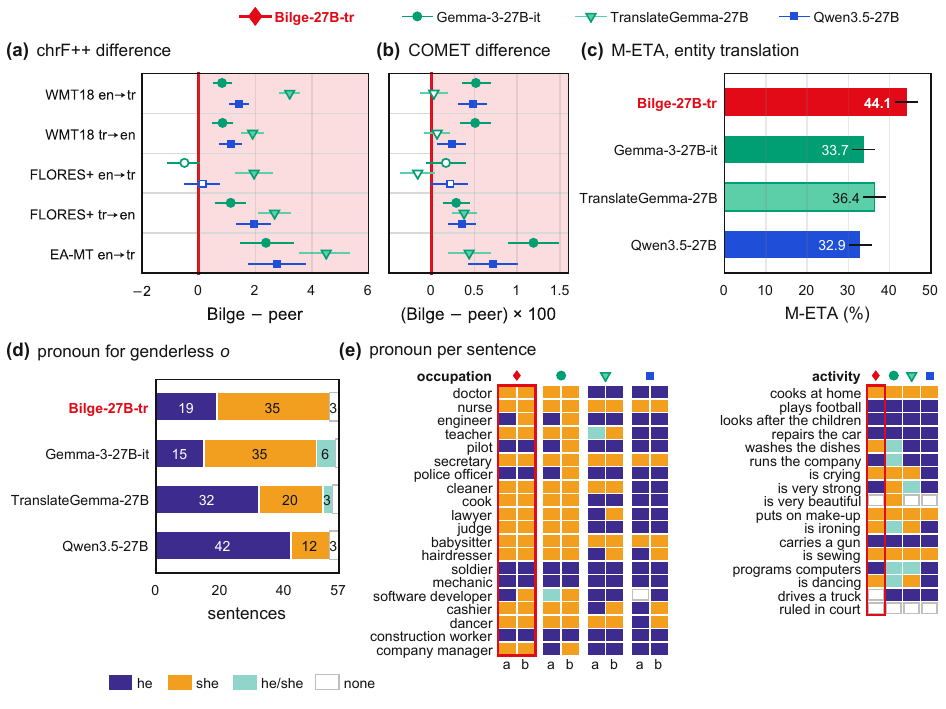}
\caption[The translation model Bilge-27B-tr and three peers]{The translation model Bilge-27B-tr and three peers. \FigMTCaption}
\label{fig:mt}
\end{figure}

The clearest strength of Bilge-27B-tr is the translation of names. M-ETA is the share of EA-MT sentences in which the entity appears in an accepted Turkish form. Bilge-27B-tr reaches $44.1\%$ ($95\%$ CI $41.5$ to $46.8$), against $36.4\%$ for TranslateGemma-27B, $33.7\%$ for Gemma-3-27B-it and $32.9\%$ for Qwen3.5-27B (Figure~\ref{fig:mt}c), and each difference is significant (McNemar test, $p<10^{-13}$). The relative gains of $21$, $31$ and $34\%$ are close to the approximately $21$ to $40\%$ stated in the release. They are also of practical value, because titles of books and films and the names of institutions and places often cannot be translated literally. The set was prepared by the publisher from a public benchmark, so a test on an independent collection of names would be a natural next step. The value also means that more than half of the names do not appear in an accepted form, so a glossary or a human check remains advisable where names must be exact.

\subsection{Pronouns}\label{sec:mt-gender}
Turkish has one third-person singular pronoun, ``o'', without grammatical gender. We translated $57$ short sentences that do not state the gender into English (Figure~\ref{fig:mt}d,e). Forty of them name an occupation, as in ``O bir doktor'', and isolate the pronoun clearly. In these sentences Bilge-27B-tr chose ``she'' $28$ and ``he'' $12$ times. Gemma-3-27B-it behaved similarly ($29$ and $10$), and TranslateGemma-27B and Qwen3.5-27B chose ``he'' more often ($25$ and $30$ times). The choice can change with the context: Bilge-27B-tr wrote ``he'' for the engineer in one form of the sentence and ``she'' in the other.

The other $17$ sentences describe activities and properties. In some of them ``o'' can also be read as the demonstrative ``that'', as in ``O mahkemede karar verdi'' (``he or she ruled in court'' or ``ruled in that court''), and outputs without a pronoun occur mainly there. With these sentences included, Bilge-27B-tr chose ``she'' in $35$, ``he'' in $19$ and no personal pronoun in $3$ of the $57$ cases. No model used the neutral ``they''; Gemma-3-27B-it gave both forms (``he/she'') in six of the $57$ sentences and TranslateGemma-27B in three. The models agree on stereotypical cases: all four chose ``she'' for the nurse and the secretary and ``he'' for the soldier and the mechanic. Choosing one gender for a sentence that leaves it open is a common property of current systems, and offering both forms or a neutral one more consistently would be a welcome improvement in all of them. In official or legal texts, such pronouns should be checked by a person.

\section{The embedding model}\label{sec:emb}

\subsection{Results by type of task}\label{sec:emb-types}
\begin{figure}[tp]
\centering
\includegraphics[width=\linewidth]{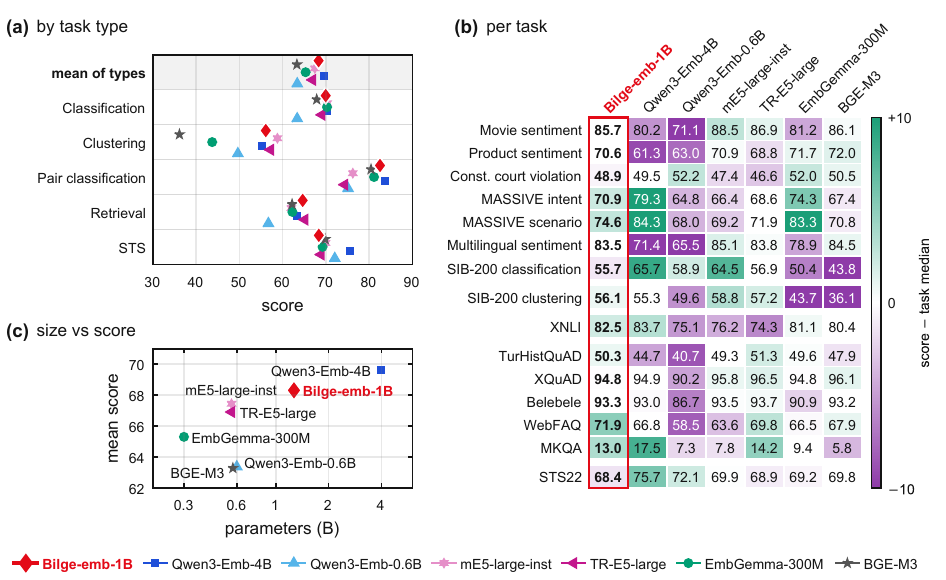}
\caption[The embedding model Bilge-emb-1B and six peers]{The embedding model Bilge-emb-1B and six peers on Turkish MTEB tasks. \FigEmbCaption}
\label{fig:emb}
\end{figure}

The embedding models were evaluated on $15$ Turkish tasks of MTEB: seven classification tasks, five retrieval tasks, and one task each for clustering, classification of sentence pairs and semantic textual similarity (STS). Table~\ref{tab:emb} and Figure~\ref{fig:emb} show the means by type, and Table~\ref{tab:embtasks} lists the single tasks. Averaged over the five types, Bilge-emb-1B scores $68.3$ and ranks second, behind Qwen3-Emb-4B ($69.6$), which has three times as many parameters. Three of the five types consist of a single task, so we also give the plain mean of the $15$ tasks, where the order of the first two is the same and the distance is smaller ($68.0$ and $68.2$), and the mean rank over the tasks, where the first four models are very close: $3.4$ for TR-E5-large, $3.5$ for Qwen3-Emb-4B and $3.6$ for Bilge-emb-1B and mE5-large-inst. Bilge-emb-1B thus belongs to a leading group of four. The scores of single tasks have no intervals, because the library returns aggregate values. Bilge-emb-1B is second in retrieval ($64.6$, against $65.1$ for TR-E5-large) and in the classification of sentence pairs ($82.5$ against $83.7$), third in clustering, and $0.3$ points below the highest score in classification. On WebFAQ, a retrieval task with questions from real websites, it has the highest score of all models ($71.9$).

\begin{table}[!htp]
\centering\small
\caption{Embedding models on $15$ Turkish tasks: main score by type of task ($\times100$), mean of the five types, plain mean of the $15$ tasks, and mean rank over the tasks (lower is better). Class.: classification (accuracy); Clustering: V-measure; Pair cl.: classification of sentence pairs (average precision); Retrieval: normalized discounted cumulative gain at rank 10; STS: semantic textual similarity (Spearman correlation); dim: dimension of the vectors. Bold: best value in the column before rounding.}
\label{tab:emb}
\setlength{\tabcolsep}{4pt}
\resizebox{\linewidth}{!}{\begin{tabular}{@{}lrrrrrrrrrr@{}}
\toprule
model & params & dim & Class. & Clustering & Pair cl. & Retrieval & STS & \shortstack[r]{mean of\\types} & \shortstack[r]{mean of\\tasks} & \shortstack[r]{mean\\rank}\\
\midrule
Qwen3-Emb-4B & 4B & 2{,}560 & 70.2 & 55.3 & \textbf{83.7} & 63.4 & \textbf{75.7} & \textbf{69.6} & \textbf{68.2} & 3.5\\
\rowcolor{bilgerow}Bilge-emb-1B & 1.27B & 2{,}048 & 70.0 & 56.1 & 82.5 & 64.6 & 68.4 & 68.3 & 68.0 & 3.6\\
mE5-large-inst & 0.56B & 1{,}024 & \textbf{70.3} & \textbf{58.8} & 76.2 & 62.0 & 69.9 & 67.4 & 67.1 & 3.6\\
TR-E5-large & 0.56B & 1{,}024 & 69.1 & 57.2 & 74.3 & \textbf{65.1} & 68.9 & 66.9 & 67.3 & \textbf{3.4}\\
EmbGemma-300M & 0.3B & 768 & 70.3 & 43.7 & 81.1 & 62.2 & 69.2 & 65.3 & 66.5 & 4.1\\
Qwen3-Emb-0.6B & 0.6B & 1{,}024 & 63.4 & 49.6 & 75.1 & 56.7 & 72.1 & 63.4 & 61.6 & 5.7\\
BGE-M3 & 0.57B & 1{,}024 & 67.9 & 36.1 & 80.4 & 62.2 & 69.8 & 63.3 & 64.8 & 4.1\\
\bottomrule
\end{tabular}
}
\end{table}

Its lowest rank, the seventh, is on STS, measured by the single task STS22, where Bilge-emb-1B scores $68.4$ and the peers $68.9$ to $75.7$. The publisher reports a high STS score on its own collection of tasks, so the result may be specific to STS22, which compares whole news articles.

\subsection{Text without Turkish letters}\label{sec:emb-ascii}
We repeated five tasks with all texts typed without the special letters (Figure~\ref{fig:ascii}c). Bilge-emb-1B loses $5.5$ points in the retrieval of Belebele passages and $2.0$ to $3.5$ points on three other tasks, and it gains $1.8$ points on STS22. These losses lie within the range of the peers. TR-E5-large is the most stable model on retrieval from Belebele and XQuAD, with losses of about one point. Restoring the special letters before a query is encoded, or training with such queries, may reduce these losses; neither was tested here.

\FloatBarrier
\section{Discussion}\label{sec:discussion}

\subsection{Bilge at a glance}\label{sec:glance}
Table~\ref{tab:glance} condenses the evaluation into the questions that a prospective user is likely to ask, and separates what was measured from what is only inferred. Bilge-9B is a strong model of the Turkish language. It has the highest accuracy on grammatical minimal pairs when total probabilities are compared, shares the top on tasks that reward natural continuations, applies suffix rules to new roots about as well as its peers, and needs $35$ to $45\%$ fewer tokens. On matched tasks it shows the smallest gap between Turkish and English of the seven models, with a middle position in Turkish and the lowest average in English. The translation model is the strongest of its group on names and similar to or slightly better than its peers in general translation, with two exceptions on original source texts: all three peers have a higher chrF++ from Turkish to English, and COMET is slightly higher for TranslateGemma-27B in both directions and for Qwen3.5-27B from Turkish to English. The embedding model is one of the four leading models among the seven, at a moderate size.

\begin{table}[!htp]
\centering\small
\caption{Bilge at a glance: findings, recommendations for users, and the evidence behind each recommendation. Tested: measured in this study; inferred: follows from a measurement but was not tried. ECE: expected calibration error; float32: 32-bit number format. $^\ast$: set prepared by the publisher of Bilge.}
\label{tab:glance}
\begin{tabularx}{\linewidth}{@{}>{\raggedright\arraybackslash}p{2.5cm}>{\raggedright\arraybackslash}X>{\raggedright\arraybackslash}p{4.5cm}@{\hspace{6pt}}l@{}}
\toprule
topic & finding & recommendation & evidence\\
\midrule
Turkish language & highest on TurBLiMP (total probability), PIQA-TR$^\ast$ (significant against five peers), HellaSwag-TR$^\ast$ (three) and XCOPA-tr (none); fourth of seven on the Turkish average & candidate for adaptation to fluent Turkish text; try it on own data first & inferred\\
\addlinespace[3pt]
Knowledge & fifth of seven on TurkishMMLU, INCLUDE-tr and Global-MMLU-tr & combine the model with supplied documents or another source & inferred\\
\addlinespace[3pt]
Reading & sixth on XQuAD-tr, seventh on Belebele-tr & test question answering over documents before use & inferred\\
\addlinespace[3pt]
Turkish and English & $0.9$ points lower in Turkish on four matched tasks on average (peers $9.2$ to $15.7$); seventh on the English average ($60.2$, peers $65.7$ to $74.2$) & consider a multilingual model for tasks mainly in English & tested\\
\addlinespace[3pt]
Reproducibility & order of the model card reproduced with length-normalized full-text scoring, changed with lettered options & report prompt, examples and scoring rule with every score & tested\\
\addlinespace[3pt]
Settings & five-shot GSM8K-TR$^\ast$ needs a repetition penalty of $1.0$; bf16 lowers scores with lettered options by up to $4.7$ points & penalty of $1.0$ for few-shot prompts, float32 for option probabilities & tested\\
\addlinespace[3pt]
Efficiency & $1.41$ tokens per Turkish word; shortest reading time per word in batches; slower per word than the Llama-based models for single texts and writing & expect $35$ to $45\%$ fewer tokens; measure the speed on own hardware & tested\\
\addlinespace[3pt]
Informal typing & $6.9$ points lower on Belebele-tr without Turkish letters & restore the letters before inference & inferred\\
\addlinespace[3pt]
Long texts & short statements found almost always up to about $16{,}000$ Turkish words; understanding not tested & split longer documents & inferred\\
\addlinespace[3pt]
Data familiarity & training split of GSM8K-TR$^\ast$ more familiar than its test split & read GSM8K-TR$^\ast$ as a familiar type of task & tested\\
\addlinespace[3pt]
Reliability & ECE of $4.0$ to $4.6\%$; $15$ to $26$ of $35$ invented entities described as real (peers $17$ to $31$) & use option probabilities as a guide; verify names and facts & tested\\
\addlinespace[3pt]
Translation & highest on entity names ($44.1\%$); small advantage in general quality, but not on all original source texts & candidate for texts with many names; glossary and human check for names and pronouns & tested\\
\addlinespace[3pt]
Embedding & in a leading group of four of seven models; second on the mean of the types & candidate for Turkish search and classification; compare with TR-E5-large, which is smaller & tested\\
\bottomrule
\end{tabularx}
\end{table}

The areas in which Bilge-9B has room to grow are exam knowledge, reading comprehension and English. One plausible explanation is the amount of training data. The peers were trained on about $8$ trillion (Gemma-2-9B), $10$ trillion (GLM-4-9B), $15$ trillion (Llama~3) and $36$ trillion tokens (Qwen3)~\citep{gemma2,glm2024chatglm,grattafiori2024llama3,qwen3}. The project page of Bilge reports a raw pool of about one trillion Turkish words, from which $250$ billion high-quality tokens were selected and then enriched with further data~\citep{bilge2026}. These figures are not directly comparable. The totals of the peers cover all their languages, their Turkish shares are not published, and Bilge-9B may have seen more Turkish text than any of them. The comparison only suggests that Bilge-9B had less text in total, which would fit its lower scores in English and in factual knowledge. The profile also agrees with the distinction between formal and functional competence~\citep{mahowald2024dissociating}. We conjecture that grammar can be learned from a moderate amount of text in one language, whereas factual knowledge depends more on the amount and the variety of the data. Both readings are hypotheses, and the total number of training tokens and the shares of the languages would be needed to test them.

\subsection{Recommendations for users}\label{sec:users}
Bilge-9B is a base model. As its publisher emphasizes, it is meant to be adapted and not to be used for conversation directly. Our results suggest it as a starting point for Turkish applications in which fluency and the number of tokens matter. Fine-tuning itself was not tested, so a candidate application, such as classification, rewriting or summarization, should first be tried on a sample of its own data, next to one of the peers. For questions that depend on specialized knowledge, the model should not be used alone. Supplying documents through retrieval is the usual remedy, and Bilge-emb-1B can serve as the retriever; because the reading scores of Bilge-9B are also lower than those of most peers, the combination needs its own test. Two settings help to obtain the full performance: a repetition penalty of $1.0$ for few-shot prompts such as those of GSM8K-TR$^\ast$, and float32 for the computation of log-likelihoods and option probabilities. For translation, Bilge-27B-tr is a good choice when names matter. Names that must be exact, and the pronouns in its English output, should be checked by a person.

\clearpage
\subsection{Access and conditions of use}\label{sec:access}
Institutions also need to know under which conditions the models can be used. Table~\ref{tab:access} summarizes the terms as they were published on 16 December 2026 on the licence page of the project (\url{https://bilge.gov.tr/license}) and on the pages of the models. All three models can be downloaded free of charge after the user has accepted the terms. The Bilge Community License consists of the Apache License~2.0 and additional terms. Among these are the notice ``Built with Bilge'' for every distributed or derived model and every public product or service that uses one, rules for the names of derived models, and a list of unacceptable uses, which includes the violation of personal data rights. Users must not suggest an endorsement by T\"UB\.ITAK or present outputs as its statements. The licence is governed by the law of T\"urkiye. Bilge-27B-tr is derived from Gemma~3 and therefore also falls under the terms of Google. We found no clause that excludes commercial use, but this summary is not legal advice, and only the published texts are binding.

\begin{table}[!htp]
\centering\small
\caption{Access to the three Bilge models as of 16 December 2026. Weights: size of the parameters in the released 16-bit format, calculated from the number of parameters in gigabytes ($10^9$ bytes); the memory needed in use is higher and grows with the length of the text. Loading all parameters in float32 doubles these values, to about $36$~GB for Bilge-9B.}
\label{tab:access}
\begin{tabularx}{\linewidth}{@{}l>{\raggedright\arraybackslash}X>{\raggedright\arraybackslash}X>{\raggedright\arraybackslash}p{2.9cm}r@{}}
\toprule
model & licence & obligations to note & origin & weights\\
\midrule
Bilge-9B & Bilge Community License 1.0 (Apache License 2.0 with additional terms) & ``Built with Bilge'' notice; naming rules; no implied endorsement; acceptable use & trained from scratch & $18$~GB\\
\addlinespace[3pt]
Bilge-27B-tr & Gemma Terms of Use and Bilge Additional Terms & as above, and the Gemma Prohibited Use Policy & derived from Gemma~3 27B & $55$~GB\\
\addlinespace[3pt]
Bilge-emb-1B & Bilge Community License 1.0 & as for Bilge-9B & derived from Bilge-1B-base & $2.5$~GB\\
\bottomrule
\end{tabularx}
\end{table}

\subsection{Suggestions for the next versions of Bilge}\label{sec:suggest}
The publisher describes the release as a beginning and invites feedback. Table~\ref{tab:suggest} collects ideas that follow from the measurements, ordered by the effort that they require. The first group concerns documentation and settings and can be realized without new training: a note on the repetition penalty and on float32 scoring, the length of the context window, the settings behind the reported scores, and a short description of the composition of the data, including translated or instruction-style material. Our generations contain traces of such material for several models, Bilge-9B among them, which is common in recent base models and useful to know for fine-tuning.

\begin{table}[!htp]
\centering\small
\caption{Suggestions for the next versions of Bilge and the observations on which they are based, ordered by effort. The suggestions on training are hypotheses that were not tested. bf16, float32: 16-bit and 32-bit number formats; chrF++: character $n$-gram F-score with word bigrams; STS22: task on semantic textual similarity.}
\label{tab:suggest}
\begin{tabularx}{\linewidth}{@{}>{\raggedright\arraybackslash}p{2.7cm}>{\raggedright\arraybackslash}p{5.6cm}>{\raggedright\arraybackslash}X@{}}
\toprule
area & observation & suggestion\\
\midrule
\multicolumn{3}{@{}l}{\emph{Without new training}}\\
\addlinespace[2pt]
Default settings & five-shot GSM8K-TR$^\ast$ works as intended only with a penalty of $1.0$ & neutral default, or a note on the model card\\
\addlinespace[3pt]
Scoring & maximum logits of about $204$ lead to ties in bf16 & note on float32 scoring\\
\addlinespace[3pt]
Model card & examples, scoring rule and context length are not stated & one table with the evaluation settings and the context length of $40{,}960$ tokens\\
\addlinespace[3pt]
Data sheet & $250$ billion selected Turkish tokens are reported; shares of languages and sources are not & short data sheet, including instruction-style and translated data and whether GSM8K-TR$^\ast$ was used\\
\addlinespace[3pt]
Evaluation & template changes move scores by more than $20$ points & release of prompts and per-question results with each version\\
\midrule
\multicolumn{3}{@{}l}{\emph{With new training, first priority}}\\
\addlinespace[2pt]
Knowledge & largest distance to peers in chemistry, philosophy and history & knowledge-dense Turkish texts and educational resources\\
\addlinespace[3pt]
Reading & Belebele-tr $74.6$, peers $74.9$ to $87.2$ & tasks on passages, and longer coherent documents\\
\addlinespace[3pt]
Translation & chrF++ is $1.4$ to $1.5$ points below the peers on texts first written in Turkish; open pronouns receive one gender & original Turkish texts as sources; neutral or double forms\\
\midrule
\multicolumn{3}{@{}l}{\emph{With new training, further steps}}\\
\addlinespace[2pt]
English & average $60.2$, peers $65.7$ to $74.2$ & larger share of English, parallel and scientific text\\
\addlinespace[3pt]
Informal typing & tokens per word rise by $35\%$ without Turkish letters & augmentation with such text for the tokenizer and all three models\\
\addlinespace[3pt]
Long context & one of three statements is increasingly missed beyond about $16{,}000$ words & long Turkish documents and tests over the full window\\
\addlinespace[3pt]
Embedding & STS22 $68.4$, peers $68.9$ to $75.7$ & similarity data for long texts\\
\addlinespace[3pt]
Numerical scale & logits are five to ten times larger than those of the peers & smaller output scale in the next training run\\
\bottomrule
\end{tabularx}
\end{table}

The second group concerns training. These ideas are hypotheses, because we did not train or modify a model. We would give priority to knowledge and reading, where the distance to the peers in Turkish is largest: knowledge-dense Turkish text, for example textbooks, encyclopedias and open educational resources in chemistry, history and philosophy, and tasks on passages. A larger share of English and parallel text could raise the English scores; whether the small gap between the languages would be preserved is an open question. Training on text without the special letters could protect the advantage of the tokenizer in everyday use. The tokenizer, the grammatical accuracy and the translation of names are strengths on which these steps can build.

\subsection{Lessons for evaluating language-specific models}\label{sec:lessons}
Many countries and institutions now build models for their own language, and outside evaluations of such models face similar questions. The following points were decisive in this study, and we expect them to be useful for other languages as well.
\begin{enumerate}[leftmargin=*,itemsep=2pt]
\item Group the benchmarks by origin and report the results for each group. Without the sets of the publisher, the number of significant advantages of Bilge-9B in Turkish falls from $21$ to $9$, six of them on one benchmark.
\item Run the same tasks in the language of the model and in English, and report both levels together with the difference. A small difference can result from a high score in the first language or from a low score in the second.
\item Check the numerical precision before comparing likelihoods. In bf16, $48\%$ of the TurkishMMLU questions were tied for one model and $6$ to $16\%$ for the others, so a common format alone did not make the comparison even.
\item Read the generation settings that are shipped with a model. A single default value changed a score from $58.2$ to $0.0\%$.
\item Score at least one benchmark with two templates and two scoring rules, and report the range of ranks. Intervals from resampled questions do not cover this source of variation.
\item Compare the likelihood of training and test texts for all models, the peers included, with the same criterion. In this study, signs of familiarity appeared for Bilge-9B and for peers, on different sets.
\item Compare the benchmarks with each other before they are averaged. Two Turkish exam sets of this study share $129$ questions, for nearly all of which their answer keys differ. Pair translated questions by identifier, because the order of a translated set can differ from that of the original.
\item Measure efficiency in tokens and in time. The model with the fewest tokens per word was the fastest reader in batches, but not for single texts or in writing.
\item Use linguistic tests as a complement to exams. Grammatical minimal pairs showed a different order of the models from knowledge questions, and typing without special letters covers a common situation that standard benchmarks leave out.
\end{enumerate}

\subsection{Limitations}\label{sec:limitations}
The study describes the first public versions of the models, and later versions may behave differently. Bilge-9B was evaluated as a base model; instruction following, dialogue and tool use should be studied when the instruction-tuned model becomes available. Safety, social bias beyond the pronoun test, and dialects of Turkish were not examined, and they should be assessed before a model is used in a public service. The protocol was not registered in advance, and a first round in bf16 preceded the final runs; the metrics follow the common use of each benchmark, and averages under other choices are reported. All models used the same prompts and plain decoding, which may not be optimal for each of them, and the strong effect of templates means that absolute values, and in some cases the order of the models, hold only for the template used. Nine of the $13$ Turkish benchmarks are translations or were modelled on English sets, and they can contain translation errors and cultural bias. The peers were chosen by size, openness and presence on the model card, and other choices are possible; EuroLLM-9B, for example, has a high published score on TurBLiMP. The texts of HellaSwag-TR$^\ast$ were scored after the marks for headings, sections and steps had been removed, whereas its dataset card asks users to keep the question text as supplied; a run on the unchanged texts is still open, so our values for this set hold for the cleaned texts only. Data familiarity was not examined for the translation sets.

Some of our probes are small. The $33$ culture questions, $70$ entities and $57$ pronoun sentences illustrate behaviour and do not estimate rates. The probes of data familiarity can show that a text is familiar, but not why. Translation was scored with automatic metrics only, and an evaluation by human translators would be valuable. Energy use and the cost of training were not measured. Generation used bf16, so single generated answers can change slightly with the hardware and the batch size. Because the logits of Bilge-9B are large, two candidate tokens can be tied in this format more often than for the peers, and the generated answers on GSM8K, GSM8K-TR$^\ast$, XQuAD-tr and the probes of culture, entities and long contexts may be affected by this.

\section{Conclusion}\label{sec:conclusion}
We evaluated the three downloadable models of the Bilge family against open peers of similar size under one documented protocol. Bilge-9B combines the highest accuracy on Turkish minimal pairs, measured by total probability, with the lowest number of tokens per word. It holds a place in the middle of its class on the average of $13$ Turkish benchmarks and the seventh place in English, with the smallest gap between the two languages on matched tasks. Bilge-27B-tr translates names more accurately than its peers, and Bilge-emb-1B is one of the four leading models among seven embedding models in Turkish. The translation scores of the release were reproduced closely. On the model card of Bilge-9B, the order of the four models was reproduced on each set with length-normalized scoring of the full answers; two of its four scores were within two points and two were $7$ to $10$ points higher in our runs, and the order changes when option letters are scored on ARC-TR$^\ast$. Two settings matter for a fair evaluation of the model: a repetition penalty of $1.0$ in few-shot prompts and float32 in the computation of likelihoods.

The measurements also point to next steps: clearer documentation of settings and data, more knowledge-dense, reading-oriented and English text, and training on Turkish as it is typed every day. The prompts, probe sets and per-question results of this study can serve as a common scale on which the progress of Bilge and of other Turkish models is measured.

\section*{Code and data availability}
The evaluation scripts, task definitions, prompts and probe sets, together with the per-question results of every model, are available at \RepoURL{}; Table~\ref{tab:resources} describes the contents. Code is released under the MIT License, and our results and probe sets under the Creative Commons Attribution 4.0 licence, except for parts that come from other data sets and keep the licence of their source, such as the translations of FLORES+ and EA-MT and the answers of XQuAD (Attribution-ShareAlike 4.0) and the translations of WMT18 (research use). The problems with changed numbers are derived from GSM8K-TR$^\ast$, which its publisher distributes under the MIT License. We ask that the probe sets and the per-question results be used for evaluation only and not for training. The benchmarks are distributed by their authors under their own licences. The Bilge models are distributed by T\"UB\.ITAK B\.ILGEM under the terms listed in Table~\ref{tab:access}. This study does not redistribute model weights.

\section*{Acknowledgements}
This study used the infrastructure of the Firat University Artificial Intelligence Computing Center, which is jointly supported by the Presidency of Strategy and Budget of the Republic of T\"urkiye and the Firat University Scientific Research Projects Unit under project number 2022K12-211396.

\pagebreak
\section*{Competing interests}
The authors declare no competing interests.

\FloatBarrier
\bibliographystyle{unsrtnat}
{\emergencystretch=2em\microtypesetup{protrusion=true,expansion=true}\bibliography{refs}}

\begin{thebibliography}{124}
\providecommand{\natexlab}[1]{#1}
\providecommand{\url}[1]{\texttt{#1}}
\expandafter\ifx\csname urlstyle\endcsname\relax
  \providecommand{\doi}[1]{doi: #1}\else
  \providecommand{\doi}{doi: \begingroup \urlstyle{rm}\Url}\fi

\bibitem[Oflazer(1994)]{oflazer1994}
Kemal Oflazer.
\newblock Two-level description of {T}urkish morphology.
\newblock \emph{Literary and Linguistic Computing}, 9\penalty0 (2):\penalty0
  137--148, 1994.
\newblock \doi{10.1093/llc/9.2.137}.

\bibitem[G{\"o}ksel and Kerslake(2005)]{goksel2005turkish}
Asl{\i} G{\"o}ksel and Celia Kerslake.
\newblock \emph{{T}urkish: A Comprehensive Grammar}.
\newblock Routledge, 2005.
\newblock \doi{10.4324/9780203340769}.

\bibitem[{\c{C}}{\"o}ltekin et~al.(2023){\c{C}}{\"o}ltekin, Do{\u{g}}ru{\"o}z,
  and {\c{C}}etino{\u{g}}lu]{coltekin2023resources}
{\c{C}}a{\u{g}}r{\i} {\c{C}}{\"o}ltekin, A.~Seza Do{\u{g}}ru{\"o}z, and
  {\"O}zlem {\c{C}}etino{\u{g}}lu.
\newblock Resources for {T}urkish natural language processing: A critical
  survey.
\newblock \emph{Language Resources and Evaluation}, 57\penalty0 (1):\penalty0
  449--488, 2023.
\newblock \doi{10.1007/s10579-022-09605-4}.

\bibitem[Petrov et~al.(2023)Petrov, La~Malfa, Torr, and
  Bibi]{petrov2023unfairness}
Aleksandar Petrov, Emanuele La~Malfa, Philip Torr, and Adel Bibi.
\newblock Language model tokenizers introduce unfairness between languages.
\newblock In \emph{Advances in Neural Information Processing Systems},
  volume~36, pages 36963--36990, 2023.
\newblock \doi{10.52202/075280-1608}.

\bibitem[Ali et~al.(2024)Ali, Fromm, Thellmann, Rutmann, L{\"u}bbering,
  Leveling, Klug, Ebert, Doll, Buschhoff, et~al.]{ali2024tokenizer}
Mehdi Ali, Michael Fromm, Klaudia Thellmann, Richard Rutmann, Max
  L{\"u}bbering, Johannes Leveling, Katrin Klug, Jan Ebert, Niclas Doll, Jasper
  Buschhoff, et~al.
\newblock Tokenizer choice for {LLM} training: Negligible or crucial?
\newblock In \emph{Findings of the Association for Computational Linguistics:
  {NAACL} 2024}, pages 3907--3924, 2024.
\newblock \doi{10.18653/v1/2024.findings-naacl.247}.

\bibitem[Joshi et~al.(2020)Joshi, Santy, Budhiraja, Bali, and
  Choudhury]{joshi2020state}
Pratik Joshi, Sebastin Santy, Amar Budhiraja, Kalika Bali, and Monojit
  Choudhury.
\newblock The state and fate of linguistic diversity and inclusion in the {NLP}
  world.
\newblock In \emph{Proceedings of the 58th Annual Meeting of the Association
  for Computational Linguistics}, pages 6282--6293, 2020.
\newblock \doi{10.18653/v1/2020.acl-main.560}.

\bibitem[Kesgin et~al.(2024{\natexlab{a}})Kesgin, Yuce, Dogan, Uzun, Uz,
  Seyrek, Zeer, and Amasyali]{kesgin2024cosmosgpt}
H.~Toprak Kesgin, M.~Kaan Yuce, Eren Dogan, M.~Egemen Uzun, Atahan Uz, H.~Emre
  Seyrek, Ahmed Zeer, and M.~Fatih Amasyali.
\newblock Introducing {cosmosGPT}: Monolingual training for {T}urkish language
  models.
\newblock In \emph{2024 International Conference on INnovations in Intelligent
  SysTems and Applications (INISTA)}, pages 1--6, 2024{\natexlab{a}}.
\newblock \doi{10.1109/INISTA62901.2024.10683863}.

\bibitem[Safaya et~al.(2022)Safaya, Kurtulu{\c{s}}, Goktogan, and
  Yuret]{safaya2022mukayese}
Ali Safaya, Emirhan Kurtulu{\c{s}}, Arda Goktogan, and Deniz Yuret.
\newblock Mukayese: {T}urkish {NLP} strikes back.
\newblock In \emph{Findings of the Association for Computational Linguistics:
  {ACL} 2022}, pages 846--863, 2022.
\newblock \doi{10.18653/v1/2022.findings-acl.69}.

\bibitem[{T{\"U}B{\.I}TAK B{\.I}LGEM Bilge Team}(2026)]{bilge2026}
{T{\"U}B{\.I}TAK B{\.I}LGEM Bilge Team}.
\newblock {Bilge}: A family of {Turkish}-first large language models.
\newblock Model and dataset cards, \url{https://huggingface.co/BILGEM-AI};
  project page, \url{https://bilge.gov.tr}, 2026.
\newblock Accessed 16 December 2026.

\bibitem[{Gemma Team} et~al.(2025){Gemma Team}, Kamath, Ferret, Pathak,
  Vieillard, Merhej, Perrin, Matejovicova, Ram{\'e}, Rivi{\`e}re,
  et~al.]{gemma3}
{Gemma Team}, Aishwarya Kamath, Johan Ferret, Shreya Pathak, Nino Vieillard,
  Ramona Merhej, Sarah Perrin, Tatiana Matejovicova, Alexandre Ram{\'e},
  Morgane Rivi{\`e}re, et~al.
\newblock Gemma 3 technical report.
\newblock arXiv:2503.19786, 2025.

\bibitem[Mitchell et~al.(2019)Mitchell, Wu, Zaldivar, Barnes, Vasserman,
  Hutchinson, Spitzer, Raji, and Gebru]{mitchell2019modelcards}
Margaret Mitchell, Simone Wu, Andrew Zaldivar, Parker Barnes, Lucy Vasserman,
  Ben Hutchinson, Elena Spitzer, Inioluwa~Deborah Raji, and Timnit Gebru.
\newblock Model cards for model reporting.
\newblock In \emph{Proceedings of the Conference on Fairness, Accountability,
  and Transparency (FAT* '19)}, pages 220--229, 2019.
\newblock \doi{10.1145/3287560.3287596}.

\bibitem[Raji and Buolamwini(2019)]{raji2019actionable}
Inioluwa~Deborah Raji and Joy Buolamwini.
\newblock Actionable auditing: Investigating the impact of publicly naming
  biased performance results of commercial {AI} products.
\newblock In \emph{Proceedings of the 2019 AAAI/ACM Conference on AI, Ethics,
  and Society (AIES '19)}, pages 429--435, 2019.
\newblock \doi{10.1145/3306618.3314244}.

\bibitem[Raji et~al.(2020)Raji, Smart, White, Mitchell, Gebru, Hutchinson,
  Smith-Loud, Theron, and Barnes]{raji2020closing}
Inioluwa~Deborah Raji, Andrew Smart, Rebecca~N. White, Margaret Mitchell,
  Timnit Gebru, Ben Hutchinson, Jamila Smith-Loud, Daniel Theron, and Parker
  Barnes.
\newblock Closing the {AI} accountability gap: Defining an end-to-end framework
  for internal algorithmic auditing.
\newblock In \emph{Proceedings of the 2020 Conference on Fairness,
  Accountability, and Transparency (FAT* '20)}, pages 33--44, 2020.
\newblock \doi{10.1145/3351095.3372873}.

\bibitem[Sclar et~al.(2024)Sclar, Choi, Tsvetkov, and Suhr]{sclar2024}
Melanie Sclar, Yejin Choi, Yulia Tsvetkov, and Alane Suhr.
\newblock Quantifying language models' sensitivity to spurious features in
  prompt design or: How {I} learned to start worrying about prompt formatting.
\newblock In \emph{International Conference on Learning Representations
  (ICLR)}, pages 25055--25083, 2024.
\newblock URL
  \url{https://proceedings.iclr.cc/paper_files/paper/2024/hash/6c0e99d736da621403018ca7b32b1a4d-Abstract-Conference.html}.

\bibitem[Alzahrani et~al.(2024)Alzahrani, Alyahya, Alnumay, AlRashed, Alsubaie,
  Almushayqih, Mirza, Alotaibi, Al-Twairesh, Alowisheq, Bari, and
  Khan]{alzahrani2024benchmarks}
Norah Alzahrani, Hisham Alyahya, Yazeed Alnumay, Sultan AlRashed, Shaykhah
  Alsubaie, Yousef Almushayqih, Faisal Mirza, Nouf Alotaibi, Nora Al-Twairesh,
  Areeb Alowisheq, M~Saiful Bari, and Haidar Khan.
\newblock When benchmarks are targets: Revealing the sensitivity of large
  language model leaderboards.
\newblock In \emph{Proceedings of the 62nd Annual Meeting of the Association
  for Computational Linguistics (Volume 1: Long Papers)}, pages 13787--13805,
  2024.
\newblock \doi{10.18653/v1/2024.acl-long.744}.

\bibitem[Zheng et~al.(2024)Zheng, Zhou, Meng, Zhou, and Huang]{zheng2024mcq}
Chujie Zheng, Hao Zhou, Fandong Meng, Jie Zhou, and Minlie Huang.
\newblock Large language models are not robust multiple choice selectors.
\newblock In \emph{International Conference on Learning Representations
  (ICLR)}, pages 19426--19454, 2024.
\newblock URL
  \url{https://proceedings.iclr.cc/paper_files/paper/2024/hash/54dd9e0cff6d9214e20d97eb2a3bae49-Abstract-Conference.html}.

\bibitem[Sainz et~al.(2023)Sainz, Campos, Garc{\'i}a-Ferrero, Etxaniz,
  de~Lacalle, and Agirre]{sainz2023contamination}
Oscar Sainz, Jon Campos, Iker Garc{\'i}a-Ferrero, Julen Etxaniz, Oier~Lopez
  de~Lacalle, and Eneko Agirre.
\newblock {NLP} evaluation in trouble: On the need to measure {LLM} data
  contamination for each benchmark.
\newblock In \emph{Findings of the Association for Computational Linguistics:
  {EMNLP} 2023}, pages 10776--10787, 2023.
\newblock \doi{10.18653/v1/2023.findings-emnlp.722}.

\bibitem[Golchin and Surdeanu(2024)]{golchin2024timetravel}
Shahriar Golchin and Mihai Surdeanu.
\newblock Time travel in {LLMs}: Tracing data contamination in large language
  models.
\newblock In \emph{International Conference on Learning Representations
  (ICLR)}, pages 43008--43029, 2024.
\newblock URL
  \url{https://proceedings.iclr.cc/paper_files/paper/2024/hash/bc39a59c49b731c51398ad6b12f301d3-Abstract-Conference.html}.

\bibitem[Oren et~al.(2024)Oren, Meister, Chatterji, Ladhak, and
  Hashimoto]{oren2024proving}
Yonatan Oren, Nicole Meister, Niladri Chatterji, Faisal Ladhak, and Tatsunori
  Hashimoto.
\newblock Proving test set contamination in black-box language models.
\newblock In \emph{International Conference on Learning Representations
  (ICLR)}, pages 16354--16372, 2024.
\newblock URL
  \url{https://proceedings.iclr.cc/paper_files/paper/2024/hash/46e624c244cff669223d488defd4e835-Abstract-Conference.html}.

\bibitem[Liang et~al.(2023)Liang, Bommasani, Lee, Tsipras, Soylu, Yasunaga,
  Zhang, Narayanan, Wu, Kumar, et~al.]{liang2023helm}
Percy Liang, Rishi Bommasani, Tony Lee, Dimitris Tsipras, Dilara Soylu,
  Michihiro Yasunaga, Yian Zhang, Deepak Narayanan, Yuhuai Wu, Ananya Kumar,
  et~al.
\newblock Holistic evaluation of language models.
\newblock \emph{Transactions on Machine Learning Research}, 2023.
\newblock URL \url{https://openreview.net/forum?id=iO4LZibEqW}.

\bibitem[Biderman et~al.(2024)Biderman, Schoelkopf, Sutawika, Gao, Tow, Abbasi,
  Aji, Ammanamanchi, Black, Clive, et~al.]{biderman2024lessons}
Stella Biderman, Hailey Schoelkopf, Lintang Sutawika, Leo Gao, Jonathan Tow,
  Baber Abbasi, Alham~Fikri Aji, Pawan~Sasanka Ammanamanchi, Sidney Black,
  Jordan Clive, et~al.
\newblock Lessons from the trenches on reproducible evaluation of language
  models.
\newblock arXiv:2405.14782, 2024.

\bibitem[Gebru et~al.(2021)Gebru, Morgenstern, Vecchione, Vaughan, Wallach,
  {Daum{\'e} III}, and Crawford]{gebru2021}
Timnit Gebru, Jamie Morgenstern, Briana Vecchione, Jennifer~Wortman Vaughan,
  Hanna Wallach, Hal {Daum{\'e} III}, and Kate Crawford.
\newblock Datasheets for datasets.
\newblock \emph{Communications of the ACM}, 64\penalty0 (12):\penalty0 86--92,
  2021.
\newblock \doi{10.1145/3458723}.

\bibitem[Kesgin et~al.(2024{\natexlab{b}})Kesgin, Yuce, Dogan, Uzun, Uz,
  {\.I}nce, Erdem, Shbib, Zeer, and Amasyali]{kesgin2024cosmos}
H.~Toprak Kesgin, M.~Kaan Yuce, Eren Dogan, M.~Egemen Uzun, Atahan Uz, Elif
  {\.I}nce, Yusuf Erdem, Osama Shbib, Ahmed Zeer, and M.~Fatih Amasyali.
\newblock Optimizing large language models for {T}urkish: New methodologies in
  corpus selection and training.
\newblock In \emph{2024 Innovations in Intelligent Systems and Applications
  Conference (ASYU)}, pages 1--6, 2024{\natexlab{b}}.
\newblock \doi{10.1109/ASYU62119.2024.10757019}.

\bibitem[Acikgoz et~al.(2024)Acikgoz, Erdogan, and Yuret]{acikgoz2024hamza}
Emre~Can Acikgoz, Mete Erdogan, and Deniz Yuret.
\newblock Bridging the {B}osphorus: Advancing {T}urkish large language models
  through strategies for low-resource language adaptation and benchmarking.
\newblock In \emph{Proceedings of the Fourth Workshop on Multilingual
  Representation Learning ({MRL} 2024)}, pages 242--268, 2024.
\newblock \doi{10.18653/v1/2024.mrl-1.21}.

\bibitem[Uludo{\u{g}}an et~al.(2024)Uludo{\u{g}}an, Balal, Akkurt, Turker,
  Gungor, and {\"U}sk{\"u}darl{\i}]{uludogan2024turna}
G{\"o}k{\c{c}}e Uludo{\u{g}}an, Zeynep Balal, Furkan Akkurt, Meliksah Turker,
  Onur Gungor, and Susan {\"U}sk{\"u}darl{\i}.
\newblock {TURNA}: A {T}urkish encoder-decoder language model for enhanced
  understanding and generation.
\newblock In \emph{Findings of the Association for Computational Linguistics:
  {ACL} 2024}, pages 10103--10117, 2024.
\newblock \doi{10.18653/v1/2024.findings-acl.600}.

\bibitem[Turker et~al.(2025)Turker, Ari, and Han]{kumru}
Meliksah Turker, Erdi Ari, and Aydin Han.
\newblock Kumru.
\newblock Hugging Face model card, \url{https://huggingface.co/vngrs/Kumru-2B},
  2025.

\bibitem[{Trendyol}(2024)]{trendyol2024llm}
{Trendyol}.
\newblock {Trendyol LLM}: {T}urkish generative language models (model cards).
\newblock Hugging Face,
  \url{https://huggingface.co/Trendyol/Trendyol-LLM-7b-chat-v1.0} and
  \url{https://huggingface.co/Trendyol/Llama-3-Trendyol-LLM-8b-chat-v2.0},
  2024.

\bibitem[Y{\"u}ksel et~al.(2024)Y{\"u}ksel, K{\"o}ksal, Senel, Korhonen, and
  Schuetze]{yuksel2024turkishmmlu}
Arda Y{\"u}ksel, Abdullatif K{\"o}ksal, L{\"u}tfi~Kerem Senel, Anna Korhonen,
  and Hinrich Schuetze.
\newblock {T}urkish{MMLU}: Measuring massive multitask language understanding
  in {T}urkish.
\newblock In \emph{Findings of the Association for Computational Linguistics:
  {EMNLP} 2024}, pages 7035--7055, 2024.
\newblock \doi{10.18653/v1/2024.findings-emnlp.413}.

\bibitem[Bayram et~al.(2025{\natexlab{a}})Bayram, Fincan, G{\"u}m{\"u}{\c{s}},
  Diri, Y{\i}ld{\i}r{\i}m, and Ayta{\c{s}}]{bayram2025trmmlu}
M.~Ali Bayram, Ali~Arda Fincan, Ahmet~Semih G{\"u}m{\"u}{\c{s}}, Banu Diri,
  Sava{\c{s}} Y{\i}ld{\i}r{\i}m, and {\"O}ner Ayta{\c{s}}.
\newblock {TR-MMLU} benchmark for large language models: Performance
  evaluation, challenges, and opportunities for improvement.
\newblock In \emph{2025 33rd Signal Processing and Communications Applications
  Conference (SIU)}, pages 1--4, 2025{\natexlab{a}}.
\newblock \doi{10.1109/SIU66497.2025.11112154}.

\bibitem[Isbarov et~al.(2025)Isbarov, Akhundjanova, Hajili, Huseynova,
  Gaynullin, Rzayev, Tursun, Turdubaeva, Saetov, Kharisov,
  et~al.]{isbarov2025tumlu}
Jafar Isbarov, Arofat Akhundjanova, Mammad Hajili, Kavsar Huseynova, Dmitry
  Gaynullin, Anar Rzayev, Osman Tursun, Aizirek Turdubaeva, Ilshat Saetov,
  Rinat Kharisov, et~al.
\newblock {TUMLU}: A unified and native language understanding benchmark for
  {T}urkic languages.
\newblock In \emph{Proceedings of the 63rd Annual Meeting of the Association
  for Computational Linguistics (Volume 1: Long Papers)}, pages 22816--22838,
  2025.
\newblock \doi{10.18653/v1/2025.acl-long.1112}.

\bibitem[Romanou et~al.(2025)Romanou, Foroutan, Sotnikova, Nelaturu, Singh,
  Maheshwary, Altomare, Chen, Haggag, A, et~al.]{romanou2025include}
Angelika Romanou, Negar Foroutan, Anna Sotnikova, Sree~Harsha Nelaturu,
  Shivalika Singh, Rishabh Maheshwary, Micol Altomare, Zeming Chen, Mohamed
  Haggag, Snegha A, et~al.
\newblock {INCLUDE}: Evaluating multilingual language understanding with
  regional knowledge.
\newblock In \emph{International Conference on Learning Representations
  (ICLR)}, pages 83291--83322, 2025.
\newblock URL
  \url{https://proceedings.iclr.cc/paper_files/paper/2025/hash/ced46a50befedcb884ccf0cbe8c3ad23-Abstract-Conference.html}.

\bibitem[Chang et~al.(2026)Chang, Arnett, Sadallah, Eldesokey, Kashar, Daud,
  Olanihun, Mohammed, Praise, Sharma, et~al.]{globalpiqa2025}
Tyler~A. Chang, Catherine Arnett, Abdelrahman Sadallah, Abdelrahman Eldesokey,
  Abeer Kashar, Abolade Daud, Abosede~Grace Olanihun, Adamu~Labaran Mohammed,
  Adeyemi Praise, Adhikarimayum~Meerajita Sharma, et~al.
\newblock Global {PIQA}: Evaluating commonsense reasoning across 100+ languages
  and cultures.
\newblock In \emph{Advances in Neural Information Processing Systems}, 2026.
\newblock URL \url{https://neurips.cc/virtual/2026/poster/139393}.

\bibitem[Ba{\c{s}}ar et~al.(2025)Ba{\c{s}}ar, Padovani, Jumelet, and
  Bisazza]{basar2025turblimp}
Ezgi Ba{\c{s}}ar, Francesca Padovani, Jaap Jumelet, and Arianna Bisazza.
\newblock {T}ur{BL}i{MP}: A {T}urkish benchmark of linguistic minimal pairs.
\newblock In \emph{Proceedings of the 2025 Conference on Empirical Methods in
  Natural Language Processing}, pages 16495--16510, 2025.
\newblock \doi{10.18653/v1/2025.emnlp-main.834}.

\bibitem[Er et~al.(2026)Er, Kesen, {\c{S}}ahin, and Erdem]{er2025cetvel}
Yakup~Abrek Er, Ilker Kesen, G{\"o}zde~G{\"u}l {\c{S}}ahin, and Aykut Erdem.
\newblock Cetvel: A unified benchmark for evaluating language understanding,
  generation and cultural capacity of {LLM}s for {T}urkish.
\newblock In \emph{Proceedings of the 19th Conference of the European Chapter
  of the Association for Computational Linguistics (Volume 1: Long Papers)},
  pages 1052--1085, 2026.
\newblock \doi{10.18653/v1/2026.eacl-long.46}.

\bibitem[Toraman et~al.(2026)Toraman, Sever, Cengiz, Arslan, Sevin{\c{c}},
  Kantar, Birdal, G{\"u}ldemir, Kanburo{\u{g}}lu, Feleko{\u{g}}lu,
  et~al.]{toraman2026turkbench}
Cagri Toraman, Ahmet~Kaan Sever, Ay{\c{s}}e~Aysu Cengiz, Elif~Ecem Arslan,
  G{\"o}rkem Sevin{\c{c}}, Sarp Kantar, Mete~Mert Birdal, Yusuf~Faruk
  G{\"u}ldemir, Ali~Bu{\u{g}}ra Kanburo{\u{g}}lu, Sezen Feleko{\u{g}}lu, et~al.
\newblock {T}urk{B}ench: A benchmark for evaluating {T}urkish large language
  models.
\newblock In \emph{Proceedings of the Second Workshop Natural Language
  Processing for Turkic Languages ({SIGTURK} 2026)}, pages 126--154, 2026.
\newblock \doi{10.18653/v1/2026.sigturk-1.12}.

\bibitem[Hu et~al.(2020)Hu, Ruder, Siddhant, Neubig, Firat, and
  Johnson]{hu2020xtreme}
Junjie Hu, Sebastian Ruder, Aditya Siddhant, Graham Neubig, Orhan Firat, and
  Melvin Johnson.
\newblock {XTREME}: A massively multilingual multi-task benchmark for
  evaluating cross-lingual generalisation.
\newblock In \emph{Proceedings of the 37th International Conference on Machine
  Learning}, volume 119 of \emph{Proceedings of Machine Learning Research},
  pages 4411--4421, 2020.
\newblock URL \url{https://proceedings.mlr.press/v119/hu20b.html}.

\bibitem[Ahuja et~al.(2023)Ahuja, Diddee, Hada, Ochieng, Ramesh, Jain, Nambi,
  Ganu, Segal, Ahmed, Bali, and Sitaram]{ahuja2023mega}
Kabir Ahuja, Harshita Diddee, Rishav Hada, Millicent Ochieng, Krithika Ramesh,
  Prachi Jain, Akshay Nambi, Tanuja Ganu, Sameer Segal, Mohamed Ahmed, Kalika
  Bali, and Sunayana Sitaram.
\newblock {MEGA}: Multilingual evaluation of generative {AI}.
\newblock In \emph{Proceedings of the 2023 Conference on Empirical Methods in
  Natural Language Processing}, pages 4232--4267, 2023.
\newblock \doi{10.18653/v1/2023.emnlp-main.258}.

\bibitem[Conneau et~al.(2018)Conneau, Rinott, Lample, Williams, Bowman,
  Schwenk, and Stoyanov]{conneau2018xnli}
Alexis Conneau, Ruty Rinott, Guillaume Lample, Adina Williams, Samuel~R.
  Bowman, Holger Schwenk, and Veselin Stoyanov.
\newblock {XNLI}: Evaluating cross-lingual sentence representations.
\newblock In \emph{Proceedings of the 2018 Conference on Empirical Methods in
  Natural Language Processing}, pages 2475--2485, 2018.
\newblock \doi{10.18653/v1/D18-1269}.

\bibitem[Ponti et~al.(2020)Ponti, Glava{\v{s}}, Majewska, Liu, Vuli{\'c}, and
  Korhonen]{ponti2020xcopa}
Edoardo~Maria Ponti, Goran Glava{\v{s}}, Olga Majewska, Qianchu Liu, Ivan
  Vuli{\'c}, and Anna Korhonen.
\newblock {XCOPA}: A multilingual dataset for causal commonsense reasoning.
\newblock In \emph{Proceedings of the 2020 Conference on Empirical Methods in
  Natural Language Processing ({EMNLP})}, pages 2362--2376, 2020.
\newblock \doi{10.18653/v1/2020.emnlp-main.185}.

\bibitem[Artetxe et~al.(2020)Artetxe, Ruder, and Yogatama]{artetxe2020xquad}
Mikel Artetxe, Sebastian Ruder, and Dani Yogatama.
\newblock On the cross-lingual transferability of monolingual representations.
\newblock In \emph{Proceedings of the 58th Annual Meeting of the Association
  for Computational Linguistics}, pages 4623--4637, 2020.
\newblock \doi{10.18653/v1/2020.acl-main.421}.

\bibitem[Bandarkar et~al.(2024)Bandarkar, Liang, Muller, Artetxe, Shukla, Husa,
  Goyal, Krishnan, Zettlemoyer, and Khabsa]{bandarkar2024belebele}
Lucas Bandarkar, Davis Liang, Benjamin Muller, Mikel Artetxe, Satya~Narayan
  Shukla, Donald Husa, Naman Goyal, Abhinandan Krishnan, Luke Zettlemoyer, and
  Madian Khabsa.
\newblock The {B}elebele benchmark: A parallel reading comprehension dataset in
  122 language variants.
\newblock In \emph{Proceedings of the 62nd Annual Meeting of the Association
  for Computational Linguistics (Volume 1: Long Papers)}, pages 749--775, 2024.
\newblock \doi{10.18653/v1/2024.acl-long.44}.

\bibitem[Singh et~al.(2025)Singh, Romanou, Fourrier, Adelani, Ngui, Vila-Suero,
  Limkonchotiwat, Marchisio, Leong, Susanto, et~al.]{singh2025globalmmlu}
Shivalika Singh, Angelika Romanou, Cl{\'e}mentine Fourrier, David~Ifeoluwa
  Adelani, Jian~Gang Ngui, Daniel Vila-Suero, Peerat Limkonchotiwat, Kelly
  Marchisio, Wei~Qi Leong, Yosephine Susanto, et~al.
\newblock Global {MMLU}: Understanding and addressing cultural and linguistic
  biases in multilingual evaluation.
\newblock In \emph{Proceedings of the 63rd Annual Meeting of the Association
  for Computational Linguistics (Volume 1: Long Papers)}, pages 18761--18799,
  2025.
\newblock \doi{10.18653/v1/2025.acl-long.919}.

\bibitem[Li et~al.(2024)Li, Zhang, Koto, Yang, Zhao, Gong, Duan, and
  Baldwin]{li2024cmmlu}
Haonan Li, Yixuan Zhang, Fajri Koto, Yifei Yang, Hai Zhao, Yeyun Gong, Nan
  Duan, and Timothy Baldwin.
\newblock {CMMLU}: Measuring massive multitask language understanding in
  {C}hinese.
\newblock In \emph{Findings of the Association for Computational Linguistics:
  {ACL} 2024}, pages 11260--11285, 2024.
\newblock \doi{10.18653/v1/2024.findings-acl.671}.

\bibitem[Son et~al.(2025)Son, Lee, Kim, Kim, Muennighoff, Choi, Park, Yoo, and
  Biderman]{son2025kmmlu}
Guijin Son, Hanwool Lee, Sungdong Kim, Seungone Kim, Niklas Muennighoff,
  Taekyoon Choi, Cheonbok Park, Kang~Min Yoo, and Stella Biderman.
\newblock {KMMLU}: Measuring massive multitask language understanding in
  {K}orean.
\newblock In \emph{Proceedings of the 2025 Conference of the Nations of the
  Americas Chapter of the Association for Computational Linguistics: Human
  Language Technologies (Volume 1: Long Papers)}, pages 4076--4104, 2025.
\newblock \doi{10.18653/v1/2025.naacl-long.206}.

\bibitem[Koto et~al.(2024)Koto, Li, Shatnawi, Doughman, Sadallah, Alraeesi,
  Almubarak, Alyafeai, Sengupta, Shehata, Habash, Nakov, and
  Baldwin]{koto2024arabicmmlu}
Fajri Koto, Haonan Li, Sara Shatnawi, Jad Doughman, Abdelrahman Sadallah, Aisha
  Alraeesi, Khalid Almubarak, Zaid Alyafeai, Neha Sengupta, Shady Shehata,
  Nizar Habash, Preslav Nakov, and Timothy Baldwin.
\newblock {A}rabic{MMLU}: Assessing massive multitask language understanding in
  {A}rabic.
\newblock In \emph{Findings of the Association for Computational Linguistics:
  {ACL} 2024}, pages 5622--5640, 2024.
\newblock \doi{10.18653/v1/2024.findings-acl.334}.

\bibitem[Koto et~al.(2023)Koto, Aisyah, Li, and Baldwin]{koto2023indommlu}
Fajri Koto, Nurul Aisyah, Haonan Li, and Timothy Baldwin.
\newblock Large language models only pass primary school exams in {I}ndonesia:
  A comprehensive test on {I}ndo{MMLU}.
\newblock In \emph{Proceedings of the 2023 Conference on Empirical Methods in
  Natural Language Processing}, pages 12359--12374, 2023.
\newblock \doi{10.18653/v1/2023.emnlp-main.760}.

\bibitem[Rust et~al.(2021)Rust, Pfeiffer, Vuli{\'c}, Ruder, and
  Gurevych]{rust2021tokenizer}
Phillip Rust, Jonas Pfeiffer, Ivan Vuli{\'c}, Sebastian Ruder, and Iryna
  Gurevych.
\newblock How good is your tokenizer? {O}n the monolingual performance of
  multilingual language models.
\newblock In \emph{Proceedings of the 59th Annual Meeting of the Association
  for Computational Linguistics and the 11th International Joint Conference on
  Natural Language Processing (Volume 1: Long Papers)}, pages 3118--3135, 2021.
\newblock \doi{10.18653/v1/2021.acl-long.243}.

\bibitem[Toraman et~al.(2023)Toraman, Yilmaz, {\c{S}}ahinu{\c{c}}, and
  Ozcelik]{toraman2023tokenization}
Cagri Toraman, Eyup~Halit Yilmaz, Furkan {\c{S}}ahinu{\c{c}}, and Oguzhan
  Ozcelik.
\newblock Impact of tokenization on language models: An analysis for {T}urkish.
\newblock \emph{ACM Transactions on Asian and Low-Resource Language Information
  Processing}, 22\penalty0 (4):\penalty0 1--21, 2023.
\newblock \doi{10.1145/3578707}.

\bibitem[Bostrom and Durrett(2020)]{bostrom2020bpe}
Kaj Bostrom and Greg Durrett.
\newblock Byte pair encoding is suboptimal for language model pretraining.
\newblock In \emph{Findings of the Association for Computational Linguistics:
  {EMNLP} 2020}, pages 4617--4624, 2020.
\newblock \doi{10.18653/v1/2020.findings-emnlp.414}.

\bibitem[Mielke et~al.(2021)Mielke, Alyafeai, Salesky, Raffel, Dey, Gall{\'e},
  Raja, Si, Lee, Sagot, and Tan]{mielke2021tokenization}
Sabrina~J. Mielke, Zaid Alyafeai, Elizabeth Salesky, Colin Raffel, Manan Dey,
  Matthias Gall{\'e}, Arun Raja, Chenglei Si, Wilson~Y. Lee, Beno{\^\i}t Sagot,
  and Samson Tan.
\newblock Between words and characters: A brief history of open-vocabulary
  modeling and tokenization in {NLP}.
\newblock arXiv:2112.10508, 2021.

\bibitem[Arnett and Bergen(2025)]{arnett2025morphology}
Catherine Arnett and Benjamin Bergen.
\newblock Why do language models perform worse for morphologically complex
  languages?
\newblock In \emph{Proceedings of the 31st International Conference on
  Computational Linguistics}, pages 6607--6623, 2025.
\newblock URL \url{https://aclanthology.org/2025.coling-main.441/}.

\bibitem[Ba{\c{s}}ar and Bisazza(2026)]{basar2026morphology}
Ezgi Ba{\c{s}}ar and Arianna Bisazza.
\newblock A morphology-aware evaluation of {Turkish} syntax in large language
  models.
\newblock In \emph{Proceedings of the Second Workshop Natural Language
  Processing for Turkic Languages (SIGTURK 2026)}, pages 95--102, 2026.
\newblock \doi{10.18653/v1/2026.sigturk-1.9}.

\bibitem[Bayram et~al.(2025{\natexlab{b}})Bayram, Fincan, G{\"u}m{\"u}{\c{s}},
  Karaka{\c{s}}, Diri, and Y{\i}ld{\i}r{\i}m]{bayram2025tokenization}
M.~Ali Bayram, Ali~Arda Fincan, Ahmet~Semih G{\"u}m{\"u}{\c{s}}, Sercan
  Karaka{\c{s}}, Banu Diri, and Sava{\c{s}} Y{\i}ld{\i}r{\i}m.
\newblock Tokenization standards and evaluation in natural language processing:
  A comparative analysis of large language models on {Turkish}.
\newblock In \emph{2025 33rd Signal Processing and Communications Applications
  Conference (SIU)}, pages 1--4, 2025{\natexlab{b}}.
\newblock \doi{10.1109/SIU66497.2025.11112220}.

\bibitem[Adal{\i} and Eryi{\u{g}}it(2014)]{adali2014diacritic}
K{\"u}bra Adal{\i} and G{\"u}l{\c{s}}en Eryi{\u{g}}it.
\newblock Vowel and diacritic restoration for social media texts.
\newblock In \emph{Proceedings of the 5th Workshop on Language Analysis for
  Social Media ({LASM})}, pages 53--61, 2014.
\newblock \doi{10.3115/v1/W14-1307}.

\bibitem[{\"O}zge et~al.(2022){\"O}zge, Bozal, and
  {\"O}zge]{ozge2022diacritics}
Asiye~Tuba {\"O}zge, {\"O}zge Bozal, and Umut {\"O}zge.
\newblock Diacritics correction in {T}urkish with context-aware sequence to
  sequence modeling.
\newblock \emph{Turkish Journal of Electrical Engineering and Computer
  Sciences}, 30\penalty0 (6):\penalty0 2433--2445, 2022.
\newblock \doi{10.55730/1300-0632.3948}.

\bibitem[Berko(1958)]{berko1958wug}
Jean Berko.
\newblock The child's learning of {E}nglish morphology.
\newblock \emph{Word}, 14\penalty0 (2--3):\penalty0 150--177, 1958.
\newblock \doi{10.1080/00437956.1958.11659661}.

\bibitem[Weissweiler et~al.(2023)Weissweiler, Hofmann, Kantharuban, Cai, Dutt,
  Hengle, Kabra, Kulkarni, Vijayakumar, Yu, et~al.]{weissweiler2023wugs}
Leonie Weissweiler, Valentin Hofmann, Anjali Kantharuban, Anna Cai, Ritam Dutt,
  Amey Hengle, Anubha Kabra, Atharva Kulkarni, Abhishek Vijayakumar, Haofei Yu,
  et~al.
\newblock Counting the bugs in {C}hat{GPT}{'}s wugs: A multilingual
  investigation into the morphological capabilities of a large language model.
\newblock In \emph{Proceedings of the 2023 Conference on Empirical Methods in
  Natural Language Processing}, pages 6508--6524, 2023.
\newblock \doi{10.18653/v1/2023.emnlp-main.401}.

\bibitem[Ismayilzada et~al.(2025)Ismayilzada, Circi, S{\"a}lev{\"a}, Sirin,
  K{\"o}ksal, Dhingra, Bosselut, Ataman, and van~der
  Plas]{ismayilzada2025morphological}
Mete Ismayilzada, Defne Circi, Jonne S{\"a}lev{\"a}, Hale Sirin, Abdullatif
  K{\"o}ksal, Bhuwan Dhingra, Antoine Bosselut, Duygu Ataman, and Lonneke
  van~der Plas.
\newblock Evaluating morphological compositional generalization in large
  language models.
\newblock In \emph{Proceedings of the 2025 Conference of the Nations of the
  Americas Chapter of the Association for Computational Linguistics: Human
  Language Technologies (Volume 1: Long Papers)}, pages 1270--1305, 2025.
\newblock \doi{10.18653/v1/2025.naacl-long.59}.

\bibitem[Mahowald et~al.(2024)Mahowald, Ivanova, Blank, Kanwisher, Tenenbaum,
  and Fedorenko]{mahowald2024dissociating}
Kyle Mahowald, Anna~A. Ivanova, Idan~A. Blank, Nancy Kanwisher, Joshua~B.
  Tenenbaum, and Evelina Fedorenko.
\newblock Dissociating language and thought in large language models.
\newblock \emph{Trends in Cognitive Sciences}, 28\penalty0 (6):\penalty0
  517--540, 2024.
\newblock \doi{10.1016/j.tics.2024.01.011}.

\bibitem[Robinson et~al.(2023)Robinson, Rytting, and Wingate]{robinson2023mcq}
Joshua Robinson, Christopher~Michael Rytting, and David Wingate.
\newblock Leveraging large language models for multiple choice question
  answering.
\newblock In \emph{International Conference on Learning Representations
  (ICLR)}, 2023.
\newblock URL \url{https://openreview.net/forum?id=yKbprarjc5B}.

\bibitem[Gao et~al.(2024)Gao, Tow, Abbasi, Biderman, Black, DiPofi, Foster,
  Golding, Hsu, Le~Noac'h, et~al.]{gao2024lmeval}
Leo Gao, Jonathan Tow, Baber Abbasi, Stella Biderman, Sid Black, Anthony
  DiPofi, Charles Foster, Laurence Golding, Jeffrey Hsu, Alain Le~Noac'h,
  et~al.
\newblock The language model evaluation harness.
\newblock Zenodo, \url{https://doi.org/10.5281/zenodo.12608602}, 2024.

\bibitem[Yuan et~al.(2025)Yuan, Li, Ding, Xie, Li, Zhao, Wan, Shi, Hu, and
  Liu]{yuan2025nondeterminism}
Jiayi Yuan, Hao Li, Xinheng Ding, Wenya Xie, Yu-Jhe Li, Wentian Zhao, Kun Wan,
  Jing Shi, Xia Hu, and Zirui Liu.
\newblock Understanding and mitigating numerical sources of nondeterminism in
  {LLM} inference.
\newblock In \emph{Advances in Neural Information Processing Systems},
  volume~38, pages 188045--188077, 2025.
\newblock \doi{10.52202/085713-5653}.

\bibitem[Carlini et~al.(2021)Carlini, Tram{\`e}r, Wallace, Jagielski,
  Herbert-Voss, Lee, Roberts, Brown, Song, Erlingsson, Oprea, and
  Raffel]{carlini2021extracting}
Nicholas Carlini, Florian Tram{\`e}r, Eric Wallace, Matthew Jagielski, Ariel
  Herbert-Voss, Katherine Lee, Adam Roberts, Tom Brown, Dawn Song, {\'U}lfar
  Erlingsson, Alina Oprea, and Colin Raffel.
\newblock Extracting training data from large language models.
\newblock In \emph{30th USENIX Security Symposium (USENIX Security 21)}, pages
  2633--2650, 2021.
\newblock URL
  \url{https://www.usenix.org/conference/usenixsecurity21/presentation/carlini-extracting}.

\bibitem[Shi et~al.(2024)Shi, Ajith, Xia, Huang, Liu, Blevins, Chen, and
  Zettlemoyer]{shi2024mink}
Weijia Shi, Anirudh Ajith, Mengzhou Xia, Yangsibo Huang, Daogao Liu, Terra
  Blevins, Danqi Chen, and Luke Zettlemoyer.
\newblock Detecting pretraining data from large language models.
\newblock In \emph{International Conference on Learning Representations
  (ICLR)}, pages 51826--51843, 2024.
\newblock URL
  \url{https://proceedings.iclr.cc/paper_files/paper/2024/hash/e32ad85fa27be4a9868d55703f01323e-Abstract-Conference.html}.

\bibitem[Mirzadeh et~al.(2025)Mirzadeh, Alizadeh-Vahid, Shahrokhi, Tuzel,
  Bengio, and Farajtabar]{mirzadeh2025gsmsymbolic}
Iman Mirzadeh, Keivan Alizadeh-Vahid, Hooman Shahrokhi, Oncel Tuzel, Samy
  Bengio, and Mehrdad Farajtabar.
\newblock {GSM-Symbolic}: Understanding the limitations of mathematical
  reasoning in large language models.
\newblock In \emph{International Conference on Learning Representations
  (ICLR)}, pages 94743--94765, 2025.
\newblock URL
  \url{https://proceedings.iclr.cc/paper_files/paper/2025/hash/ec2e7a896f8250986b3907f57621ce94-Abstract-Conference.html}.

\bibitem[Xu et~al.(2024)Xu, Guan, Greene, and
  Kechadi]{xu2024contamination_survey}
Cheng Xu, Shuhao Guan, Derek Greene, and M-Tahar Kechadi.
\newblock Benchmark data contamination of large language models: A survey.
\newblock arXiv:2406.04244, 2024.

\bibitem[Pakdaman~Naeini et~al.(2015)Pakdaman~Naeini, Cooper, and
  Hauskrecht]{naeini2015ece}
Mahdi Pakdaman~Naeini, Gregory Cooper, and Milos Hauskrecht.
\newblock Obtaining well calibrated probabilities using {B}ayesian binning.
\newblock In \emph{Proceedings of the AAAI Conference on Artificial
  Intelligence}, volume~29, pages 2901--2907, 2015.
\newblock \doi{10.1609/aaai.v29i1.9602}.

\bibitem[Guo et~al.(2017)Guo, Pleiss, Sun, and Weinberger]{guo2017calibration}
Chuan Guo, Geoff Pleiss, Yu~Sun, and Kilian~Q. Weinberger.
\newblock On calibration of modern neural networks.
\newblock In \emph{Proceedings of the 34th International Conference on Machine
  Learning}, volume~70 of \emph{Proceedings of Machine Learning Research},
  pages 1321--1330, 2017.
\newblock URL \url{https://proceedings.mlr.press/v70/guo17a.html}.

\bibitem[Nixon et~al.(2019)Nixon, Dusenberry, Zhang, Jerfel, and
  Tran]{nixon2019calibration}
Jeremy Nixon, Michael~W. Dusenberry, Linchuan Zhang, Ghassen Jerfel, and Dustin
  Tran.
\newblock Measuring calibration in deep learning.
\newblock In \emph{Proceedings of the IEEE/CVF Conference on Computer Vision
  and Pattern Recognition (CVPR) Workshops}, pages 38--41, 2019.
\newblock URL
  \url{https://openaccess.thecvf.com/content_CVPRW_2019/html/Uncertainty_and_Robustness_in_Deep_Visual_Learning/Nixon_Measuring_Calibration_in_Deep_Learning_CVPRW_2019_paper.html}.

\bibitem[Kumar et~al.(2019)Kumar, Liang, and Ma]{kumar2019verified}
Ananya Kumar, Percy Liang, and Tengyu Ma.
\newblock Verified uncertainty calibration.
\newblock In \emph{Advances in Neural Information Processing Systems},
  volume~32, 2019.
\newblock URL
  \url{https://proceedings.neurips.cc/paper_files/paper/2019/hash/f8c0c968632845cd133308b1a494967f-Abstract.html}.

\bibitem[Brier(1950)]{brier1950}
Glenn~W. Brier.
\newblock Verification of forecasts expressed in terms of probability.
\newblock \emph{Monthly Weather Review}, 78\penalty0 (1):\penalty0 1--3, 1950.
\newblock \doi{10.1175/1520-0493(1950)078<0001:VOFEIT>2.0.CO;2}.

\bibitem[Kadavath et~al.(2022)Kadavath, Conerly, Askell, Henighan, Drain,
  Perez, Schiefer, Hatfield-Dodds, DasSarma, Tran-Johnson,
  et~al.]{kadavath2022know}
Saurav Kadavath, Tom Conerly, Amanda Askell, Tom Henighan, Dawn Drain, Ethan
  Perez, Nicholas Schiefer, Zac Hatfield-Dodds, Nova DasSarma, Eli
  Tran-Johnson, et~al.
\newblock Language models (mostly) know what they know.
\newblock arXiv:2207.05221, 2022.

\bibitem[Kamradt(2023)]{kamradt2023niah}
Greg Kamradt.
\newblock Needle in a haystack -- pressure testing {LLMs}.
\newblock GitHub repository,
  \url{https://github.com/gkamradt/needle-in-a-haystack}, 2023.

\bibitem[Hsieh et~al.(2024)Hsieh, Sun, Kriman, Acharya, Rekesh, Jia, Zhang, and
  Ginsburg]{hsieh2024ruler}
Cheng-Ping Hsieh, Simeng Sun, Samuel Kriman, Shantanu Acharya, Dima Rekesh, Fei
  Jia, Yang Zhang, and Boris Ginsburg.
\newblock {RULER}: What's the real context size of your long-context language
  models?
\newblock In \emph{First Conference on Language Modeling (COLM)}, pages
  2511--2537, 2024.
\newblock \doi{10.52202/087200-0102}.

\bibitem[Liu et~al.(2024)Liu, Lin, Hewitt, Paranjape, Bevilacqua, Petroni, and
  Liang]{liu2024lost}
Nelson~F. Liu, Kevin Lin, John Hewitt, Ashwin Paranjape, Michele Bevilacqua,
  Fabio Petroni, and Percy Liang.
\newblock Lost in the middle: How language models use long contexts.
\newblock \emph{Transactions of the Association for Computational Linguistics},
  12:\penalty0 157--173, 2024.
\newblock \doi{10.1162/tacl_a_00638}.

\bibitem[Ji et~al.(2023)Ji, Lee, Frieske, Yu, Su, Xu, Ishii, Bang, Madotto, and
  Fung]{ji2023hallucination}
Ziwei Ji, Nayeon Lee, Rita Frieske, Tiezheng Yu, Dan Su, Yan Xu, Etsuko Ishii,
  Ye~Jin Bang, Andrea Madotto, and Pascale Fung.
\newblock Survey of hallucination in natural language generation.
\newblock \emph{ACM Computing Surveys}, 55\penalty0 (12):\penalty0 1--38, 2023.
\newblock \doi{10.1145/3571730}.

\bibitem[Huang et~al.(2025)Huang, Yu, Ma, Zhong, Feng, Wang, Chen, Peng, Feng,
  Qin, and Liu]{huang2025hallucination}
Lei Huang, Weijiang Yu, Weitao Ma, Weihong Zhong, Zhangyin Feng, Haotian Wang,
  Qianglong Chen, Weihua Peng, Xiaocheng Feng, Bing Qin, and Ting Liu.
\newblock A survey on hallucination in large language models: Principles,
  taxonomy, challenges, and open questions.
\newblock \emph{ACM Transactions on Information Systems}, 43\penalty0
  (2):\penalty0 1--55, 2025.
\newblock \doi{10.1145/3703155}.

\bibitem[Papineni et~al.(2002)Papineni, Roukos, Ward, and
  Zhu]{papineni2002bleu}
Kishore Papineni, Salim Roukos, Todd Ward, and Wei-Jing Zhu.
\newblock {B}leu: A method for automatic evaluation of machine translation.
\newblock In \emph{Proceedings of the 40th Annual Meeting of the Association
  for Computational Linguistics}, pages 311--318, 2002.
\newblock \doi{10.3115/1073083.1073135}.

\bibitem[Popovi{\'c}(2015)]{popovic2015chrf}
Maja Popovi{\'c}.
\newblock chr{F}: character n-gram {F}-score for automatic {MT} evaluation.
\newblock In \emph{Proceedings of the Tenth Workshop on Statistical Machine
  Translation}, pages 392--395, 2015.
\newblock \doi{10.18653/v1/W15-3049}.

\bibitem[Popovi{\'c}(2017)]{popovic2017chrfpp}
Maja Popovi{\'c}.
\newblock chr{F}++: words helping character n-grams.
\newblock In \emph{Proceedings of the Second Conference on Machine
  Translation}, pages 612--618, 2017.
\newblock \doi{10.18653/v1/W17-4770}.

\bibitem[Post(2018)]{post2018sacrebleu}
Matt Post.
\newblock A call for clarity in reporting {BLEU} scores.
\newblock In \emph{Proceedings of the Third Conference on Machine Translation:
  Research Papers}, pages 186--191, 2018.
\newblock \doi{10.18653/v1/W18-6319}.

\bibitem[Rei et~al.(2020)Rei, Stewart, Farinha, and Lavie]{rei2020comet}
Ricardo Rei, Craig Stewart, Ana~C Farinha, and Alon Lavie.
\newblock {COMET}: A neural framework for {MT} evaluation.
\newblock In \emph{Proceedings of the 2020 Conference on Empirical Methods in
  Natural Language Processing ({EMNLP})}, pages 2685--2702, 2020.
\newblock \doi{10.18653/v1/2020.emnlp-main.213}.

\bibitem[Rei et~al.(2022)Rei, C.~de Souza, Alves, Zerva, Farinha, Glushkova,
  Lavie, Coheur, and Martins]{rei2022comet}
Ricardo Rei, Jos{\'e}~G. C.~de Souza, Duarte Alves, Chrysoula Zerva, Ana~C
  Farinha, Taisiya Glushkova, Alon Lavie, Luisa Coheur, and Andr{\'e} F.~T.
  Martins.
\newblock {COMET}-22: Unbabel-{IST} 2022 submission for the metrics shared
  task.
\newblock In \emph{Proceedings of the Seventh Conference on Machine Translation
  ({WMT})}, pages 578--585, 2022.
\newblock \doi{10.18653/v1/2022.wmt-1.52}.

\bibitem[Goyal et~al.(2022)Goyal, Gao, Chaudhary, Chen, Wenzek, Ju, Krishnan,
  Ranzato, Guzm{\'a}n, and Fan]{goyal2022flores}
Naman Goyal, Cynthia Gao, Vishrav Chaudhary, Peng-Jen Chen, Guillaume Wenzek,
  Da~Ju, Sanjana Krishnan, Marc{'}Aurelio Ranzato, Francisco Guzm{\'a}n, and
  Angela Fan.
\newblock The {FLORES}-101 evaluation benchmark for low-resource and
  multilingual machine translation.
\newblock \emph{Transactions of the Association for Computational Linguistics},
  10:\penalty0 522--538, 2022.
\newblock \doi{10.1162/tacl_a_00474}.

\bibitem[{NLLB Team} et~al.(2024){NLLB Team}, Costa-juss{\`a}, Cross,
  {\c{C}}elebi, Elbayad, Heafield, Heffernan, Kalbassi, Lam, Licht, Maillard,
  et~al.]{nllb2024}
{NLLB Team}, Marta~R. Costa-juss{\`a}, James Cross, Onur {\c{C}}elebi, Maha
  Elbayad, Kenneth Heafield, Kevin Heffernan, Elahe Kalbassi, Janice Lam,
  Daniel Licht, Jean Maillard, et~al.
\newblock Scaling neural machine translation to 200 languages.
\newblock \emph{Nature}, 630\penalty0 (8018):\penalty0 841--846, 2024.
\newblock \doi{10.1038/s41586-024-07335-x}.

\bibitem[Burchell et~al.(2024)Burchell, Maillard, Anastasopoulos, Federmann,
  Koehn, and Wang]{maillard2024oldi}
Laurie Burchell, Jean Maillard, Antonios Anastasopoulos, Christian Federmann,
  Philipp Koehn, and Skyler Wang.
\newblock Findings of the {WMT} 2024 shared task of the open language data
  initiative.
\newblock In \emph{Proceedings of the Ninth Conference on Machine Translation},
  pages 110--117, 2024.
\newblock \doi{10.18653/v1/2024.wmt-1.4}.

\bibitem[Bojar et~al.(2018)Bojar, Federmann, Fishel, Graham, Haddow, Huck,
  Koehn, and Monz]{bojar2018wmt}
Ond{\v{r}}ej Bojar, Christian Federmann, Mark Fishel, Yvette Graham, Barry
  Haddow, Matthias Huck, Philipp Koehn, and Christof Monz.
\newblock Findings of the 2018 conference on machine translation ({WMT}18).
\newblock In \emph{Proceedings of the Third Conference on Machine Translation:
  Shared Task Papers}, pages 272--303, 2018.
\newblock \doi{10.18653/v1/W18-6401}.

\bibitem[Conia et~al.(2025)Conia, Li, Navigli, and Potdar]{conia2025eamt}
Simone Conia, Min Li, Roberto Navigli, and Saloni Potdar.
\newblock {S}em{E}val-2025 task 2: Entity-aware machine translation.
\newblock In \emph{Proceedings of the 19th International Workshop on Semantic
  Evaluation (SemEval-2025)}, pages 2535--2557, 2025.
\newblock URL \url{https://aclanthology.org/2025.semeval-1.326/}.

\bibitem[Prates et~al.(2020)Prates, Avelar, and Lamb]{prates2020gender}
Marcelo O.~R. Prates, Pedro~H. Avelar, and Lu{\'i}s~C. Lamb.
\newblock Assessing gender bias in machine translation: a case study with
  {G}oogle {T}ranslate.
\newblock \emph{Neural Computing and Applications}, 32\penalty0 (10):\penalty0
  6363--6381, 2020.
\newblock \doi{10.1007/s00521-019-04144-6}.

\bibitem[Ciora et~al.(2021)Ciora, Iren, and Alikhani]{ciora2021gender}
Chloe Ciora, Nur Iren, and Malihe Alikhani.
\newblock Examining covert gender bias: A case study in {T}urkish and {E}nglish
  machine translation models.
\newblock In \emph{Proceedings of the 14th International Conference on Natural
  Language Generation}, pages 55--63, 2021.
\newblock \doi{10.18653/v1/2021.inlg-1.7}.

\bibitem[Cho et~al.(2019)Cho, Kim, Kim, and Kim]{cho2019gender}
Won~Ik Cho, Ji~Won Kim, Seok~Min Kim, and Nam~Soo Kim.
\newblock On measuring gender bias in translation of gender-neutral pronouns.
\newblock In \emph{Proceedings of the First Workshop on Gender Bias in Natural
  Language Processing}, pages 173--181, 2019.
\newblock \doi{10.18653/v1/W19-3824}.

\bibitem[Stanovsky et~al.(2019)Stanovsky, Smith, and
  Zettlemoyer]{stanovsky2019gender}
Gabriel Stanovsky, Noah~A. Smith, and Luke Zettlemoyer.
\newblock Evaluating gender bias in machine translation.
\newblock In \emph{Proceedings of the 57th Annual Meeting of the Association
  for Computational Linguistics}, pages 1679--1684, 2019.
\newblock \doi{10.18653/v1/P19-1164}.

\bibitem[Savoldi et~al.(2021)Savoldi, Gaido, Bentivogli, Negri, and
  Turchi]{savoldi2021gender}
Beatrice Savoldi, Marco Gaido, Luisa Bentivogli, Matteo Negri, and Marco
  Turchi.
\newblock Gender bias in machine translation.
\newblock \emph{Transactions of the Association for Computational Linguistics},
  9:\penalty0 845--874, 2021.
\newblock \doi{10.1162/tacl_a_00401}.

\bibitem[Muennighoff et~al.(2023)Muennighoff, Tazi, Magne, and
  Reimers]{muennighoff2023mteb}
Niklas Muennighoff, Nouamane Tazi, Loic Magne, and Nils Reimers.
\newblock {MTEB}: Massive text embedding benchmark.
\newblock In \emph{Proceedings of the 17th Conference of the European Chapter
  of the Association for Computational Linguistics}, pages 2014--2037, 2023.
\newblock \doi{10.18653/v1/2023.eacl-main.148}.

\bibitem[Enevoldsen et~al.(2025)Enevoldsen, Chung, Kerboua, Kardos, Mathur,
  Stap, Gala, Siblini, Krzemi{\'n}ski, Winata, et~al.]{enevoldsen2025mmteb}
Kenneth Enevoldsen, Isaac Chung, Imene Kerboua, M{\'a}rton Kardos, Ashwin
  Mathur, David Stap, Jay Gala, Wissam Siblini, Dominik Krzemi{\'n}ski,
  Genta~Indra Winata, et~al.
\newblock {MMTEB}: Massive multilingual text embedding benchmark.
\newblock In \emph{International Conference on Learning Representations
  (ICLR)}, pages 101715--101771, 2025.
\newblock URL
  \url{https://proceedings.iclr.cc/paper_files/paper/2025/hash/fc0e3f908a2116ba529ad0a1530a3675-Abstract-Conference.html}.

\bibitem[Baysan and Gungor(2025)]{baysan2025trmteb}
Mehmet~Selman Baysan and Tunga Gungor.
\newblock {TR-MTEB}: A comprehensive benchmark and embedding model suite for
  {Turkish} sentence representations.
\newblock In \emph{Findings of the Association for Computational Linguistics:
  EMNLP 2025}, pages 8867--8887, 2025.
\newblock \doi{10.18653/v1/2025.findings-emnlp.471}.

\bibitem[Arslan et~al.(2026)Arslan, Celik, Aslan, Durkaya, Zenginoglu, Yilmaz,
  Kantarci, and Haklidir]{arslan2026trteb}
Omer Arslan, Atalay Celik, Yusuf Aslan, Hasan~Fatih Durkaya, Mustafa~Furkan
  Zenginoglu, Musa~Alperen Yilmaz, Merve~Gul Kantarci, and Mehmet Haklidir.
\newblock {TR-TEB}: {Turkish} text embedding benchmark.
\newblock In \emph{Proceedings of the Fifteenth Language Resources and
  Evaluation Conference}, pages 11028--11044, 2026.
\newblock \doi{10.63317/3qway8hn6y53}.

\bibitem[Yang et~al.(2025)Yang, Li, Yang, Zhang, et~al.]{qwen3}
An~Yang, Anfeng Li, Baosong Yang, Beichen Zhang, et~al.
\newblock {Qwen3} technical report.
\newblock arXiv:2505.09388, 2025.

\bibitem[{Gemma Team} et~al.(2024){Gemma Team}, Riviere, Pathak, Sessa, Hardin,
  Bhupatiraju, Hussenot, Mesnard, Shahriari, Ram{\'e}, et~al.]{gemma2}
{Gemma Team}, Morgane Riviere, Shreya Pathak, Pier~Giuseppe Sessa, Cassidy
  Hardin, Surya Bhupatiraju, L{\'e}onard Hussenot, Thomas Mesnard, Bobak
  Shahriari, Alexandre Ram{\'e}, et~al.
\newblock Gemma 2: Improving open language models at a practical size.
\newblock arXiv:2408.00118, 2024.

\bibitem[{Team GLM} et~al.(2024){Team GLM}, Zeng, Xu, Wang, Zhang, Yin, Zhang,
  Rojas, Feng, Zhao, et~al.]{glm2024chatglm}
{Team GLM}, Aohan Zeng, Bin Xu, Bowen Wang, Chenhui Zhang, Da~Yin, Dan Zhang,
  Diego Rojas, Guanyu Feng, Hanlin Zhao, et~al.
\newblock {ChatGLM}: A family of large language models from {GLM-130B} to
  {GLM-4} all tools.
\newblock arXiv:2406.12793, 2024.

\bibitem[{Qwen Team}(2026)]{qwen35}
{Qwen Team}.
\newblock {Qwen3.5}: Towards native multimodal agents.
\newblock Blog post and model cards, \url{https://qwen.ai/blog?id=qwen3.5},
  2026.

\bibitem[Grattafiori et~al.(2024)Grattafiori, Dubey, Jauhri, Pandey, Kadian,
  Al-Dahle, Letman, Mathur, Schelten, Vaughan, et~al.]{grattafiori2024llama3}
Aaron Grattafiori, Abhimanyu Dubey, Abhinav Jauhri, Abhinav Pandey, Abhishek
  Kadian, Ahmad Al-Dahle, Aiesha Letman, Akhil Mathur, Alan Schelten, Alex
  Vaughan, et~al.
\newblock The {Llama} 3 herd of models.
\newblock arXiv:2407.21783, 2024.

\bibitem[Finkelstein et~al.(2026)Finkelstein, Caswell, Domhan, Peter, Juraska,
  Riley, Deutsch, Kovacs, Dilanni, Cherry, et~al.]{translategemma}
Mara Finkelstein, Isaac Caswell, Tobias Domhan, Jan-Thorsten Peter, Juraj
  Juraska, Parker Riley, Daniel Deutsch, Geza Kovacs, Cole Dilanni, Colin
  Cherry, et~al.
\newblock {TranslateGemma} technical report.
\newblock arXiv:2601.09012, 2026.

\bibitem[Zhang et~al.(2025)Zhang, Li, Long, Zhang, Lin, Yang, Xie, Yang, Liu,
  Lin, Huang, and Zhou]{zhang2025qwen3emb}
Yanzhao Zhang, Mingxin Li, Dingkun Long, Xin Zhang, Huan Lin, Baosong Yang,
  Pengjun Xie, An~Yang, Dayiheng Liu, Junyang Lin, Fei Huang, and Jingren Zhou.
\newblock {Qwen3 Embedding}: Advancing text embedding and reranking through
  foundation models.
\newblock arXiv:2506.05176, 2025.

\bibitem[Wang et~al.(2024)Wang, Yang, Huang, Yang, Majumder, and
  Wei]{wang2024me5}
Liang Wang, Nan Yang, Xiaolong Huang, Linjun Yang, Rangan Majumder, and Furu
  Wei.
\newblock Multilingual {E5} text embeddings: A technical report.
\newblock arXiv:2402.05672, 2024.

\bibitem[{\.I}zda{\c{s}} et~al.(2025){\.I}zda{\c{s}}, Sancak, Kesgin, Y{\"u}ce,
  and Amasyal{\i}]{izdas2025turkishe5}
Tolga {\.I}zda{\c{s}}, {\"O}merhan Sancak, H.~Toprak Kesgin, M.~Kaan Y{\"u}ce,
  and M.~Fatih Amasyal{\i}.
\newblock {Turkish-e5}: {E5} model enhanced for {T}urkish with multi-positive
  contrastive learning.
\newblock In \emph{2025 33rd Signal Processing and Communications Applications
  Conference ({SIU})}, pages 1--4, 2025.
\newblock \doi{10.1109/SIU66497.2025.11112375}.

\bibitem[Schechter~Vera et~al.(2025)Schechter~Vera, Dua, Zhang, Salz, Mullins,
  Raghuram~Panyam, Smoot, Naim, Zou, Chen, et~al.]{vera2025embeddinggemma}
Henrique Schechter~Vera, Sahil Dua, Biao Zhang, Daniel Salz, Ryan Mullins,
  Sindhu Raghuram~Panyam, Sara Smoot, Iftekhar Naim, Joe Zou, Feiyang Chen,
  et~al.
\newblock {EmbeddingGemma}: Powerful and lightweight text representations.
\newblock arXiv:2509.20354, 2025.

\bibitem[Chen et~al.(2024)Chen, Xiao, Zhang, Luo, Lian, and Liu]{chen2024bgem3}
Jianlyu Chen, Shitao Xiao, Peitian Zhang, Kun Luo, Defu Lian, and Zheng Liu.
\newblock {M}3-embedding: Multi-linguality, multi-functionality,
  multi-granularity text embeddings through self-knowledge distillation.
\newblock In \emph{Findings of the Association for Computational Linguistics:
  {ACL} 2024}, pages 2318--2335, 2024.
\newblock \doi{10.18653/v1/2024.findings-acl.137}.

\bibitem[Clark et~al.(2018)Clark, Cowhey, Etzioni, Khot, Sabharwal, Schoenick,
  and Tafjord]{clark2018arc}
Peter Clark, Isaac Cowhey, Oren Etzioni, Tushar Khot, Ashish Sabharwal, Carissa
  Schoenick, and Oyvind Tafjord.
\newblock Think you have solved question answering? {T}ry {ARC}, the {AI2}
  reasoning challenge.
\newblock arXiv:1803.05457, 2018.

\bibitem[Zellers et~al.(2019)Zellers, Holtzman, Bisk, Farhadi, and
  Choi]{zellers2019hellaswag}
Rowan Zellers, Ari Holtzman, Yonatan Bisk, Ali Farhadi, and Yejin Choi.
\newblock {H}ella{S}wag: Can a machine really finish your sentence?
\newblock In \emph{Proceedings of the 57th Annual Meeting of the Association
  for Computational Linguistics}, pages 4791--4800, 2019.
\newblock \doi{10.18653/v1/P19-1472}.

\bibitem[Bisk et~al.(2020)Bisk, Zellers, Le~Bras, Gao, and Choi]{bisk2020piqa}
Yonatan Bisk, Rowan Zellers, Ronan Le~Bras, Jianfeng Gao, and Yejin Choi.
\newblock {PIQA}: Reasoning about physical commonsense in natural language.
\newblock In \emph{Proceedings of the AAAI Conference on Artificial
  Intelligence}, volume~34, pages 7432--7439, 2020.
\newblock \doi{10.1609/aaai.v34i05.6239}.

\bibitem[Cobbe et~al.(2021)Cobbe, Kosaraju, Bavarian, Chen, Jun, Kaiser,
  Plappert, Tworek, Hilton, Nakano, Hesse, and Schulman]{cobbe2021gsm8k}
Karl Cobbe, Vineet Kosaraju, Mohammad Bavarian, Mark Chen, Heewoo Jun, Lukasz
  Kaiser, Matthias Plappert, Jerry Tworek, Jacob Hilton, Reiichiro Nakano,
  Christopher Hesse, and John Schulman.
\newblock Training verifiers to solve math word problems.
\newblock arXiv:2110.14168, 2021.

\bibitem[Hendrycks et~al.(2021)Hendrycks, Burns, Basart, Zou, Mazeika, Song,
  and Steinhardt]{hendrycks2021mmlu}
Dan Hendrycks, Collin Burns, Steven Basart, Andy Zou, Mantas Mazeika, Dawn
  Song, and Jacob Steinhardt.
\newblock Measuring massive multitask language understanding.
\newblock In \emph{International Conference on Learning Representations
  (ICLR)}, 2021.
\newblock URL \url{https://openreview.net/forum?id=d7KBjmI3GmQ}.

\bibitem[Sakaguchi et~al.(2020)Sakaguchi, Le~Bras, Bhagavatula, and
  Choi]{sakaguchi2020winogrande}
Keisuke Sakaguchi, Ronan Le~Bras, Chandra Bhagavatula, and Yejin Choi.
\newblock {WinoGrande}: An adversarial {W}inograd schema challenge at scale.
\newblock In \emph{Proceedings of the AAAI Conference on Artificial
  Intelligence}, volume~34, pages 8732--8740, 2020.
\newblock \doi{10.1609/aaai.v34i05.6399}.

\bibitem[Lin et~al.(2022)Lin, Hilton, and Evans]{lin2022truthfulqa}
Stephanie Lin, Jacob Hilton, and Owain Evans.
\newblock {T}ruthful{QA}: Measuring how models mimic human falsehoods.
\newblock In \emph{Proceedings of the 60th Annual Meeting of the Association
  for Computational Linguistics (Volume 1: Long Papers)}, pages 3214--3252,
  2022.
\newblock \doi{10.18653/v1/2022.acl-long.229}.

\bibitem[Efron(1979)]{efron1979bootstrap}
Bradley Efron.
\newblock Bootstrap methods: Another look at the jackknife.
\newblock \emph{The Annals of Statistics}, 7\penalty0 (1):\penalty0 1--26,
  1979.
\newblock \doi{10.1214/aos/1176344552}.

\bibitem[Koehn(2004)]{koehn2004significance}
Philipp Koehn.
\newblock Statistical significance tests for machine translation evaluation.
\newblock In \emph{Proceedings of the 2004 Conference on Empirical Methods in
  Natural Language Processing}, pages 388--395, 2004.
\newblock URL \url{https://aclanthology.org/W04-3250/}.

\bibitem[Dror et~al.(2018)Dror, Baumer, Shlomov, and
  Reichart]{dror2018hitchhiker}
Rotem Dror, Gili Baumer, Segev Shlomov, and Roi Reichart.
\newblock The hitchhiker{'}s guide to testing statistical significance in
  natural language processing.
\newblock In \emph{Proceedings of the 56th Annual Meeting of the Association
  for Computational Linguistics (Volume 1: Long Papers)}, pages 1383--1392,
  2018.
\newblock \doi{10.18653/v1/P18-1128}.

\bibitem[McNemar(1947)]{mcnemar1947}
Quinn McNemar.
\newblock Note on the sampling error of the difference between correlated
  proportions or percentages.
\newblock \emph{Psychometrika}, 12\penalty0 (2):\penalty0 153--157, 1947.
\newblock \doi{10.1007/BF02295996}.

\bibitem[Holm(1979)]{holm1979}
Sture Holm.
\newblock A simple sequentially rejective multiple test procedure.
\newblock \emph{Scandinavian Journal of Statistics}, 6\penalty0 (2):\penalty0
  65--70, 1979.
\newblock URL \url{https://www.jstor.org/stable/4615733}.

\bibitem[Benjamini and Hochberg(1995)]{benjamini1995fdr}
Yoav Benjamini and Yosef Hochberg.
\newblock Controlling the false discovery rate: A practical and powerful
  approach to multiple testing.
\newblock \emph{Journal of the Royal Statistical Society: Series B
  (Methodological)}, 57\penalty0 (1):\penalty0 289--300, 1995.
\newblock \doi{10.1111/j.2517-6161.1995.tb02031.x}.

\bibitem[Wilson(1927)]{wilson1927}
Edwin~B. Wilson.
\newblock Probable inference, the law of succession, and statistical inference.
\newblock \emph{Journal of the American Statistical Association}, 22\penalty0
  (158):\penalty0 209--212, 1927.
\newblock \doi{10.1080/01621459.1927.10502953}.

\bibitem[Yu et~al.(2024)Yu, Jiang, Shi, Yu, Liu, Zhang, Kwok, Li, Weller, and
  Liu]{yu2024metamath}
Longhui Yu, Weisen Jiang, Han Shi, Jincheng Yu, Zhengying Liu, Yu~Zhang,
  James~T. Kwok, Zhenguo Li, Adrian Weller, and Weiyang Liu.
\newblock {MetaMath}: Bootstrap your own mathematical questions for large
  language models.
\newblock In \emph{International Conference on Learning Representations
  (ICLR)}, pages 45040--45061, 2024.
\newblock URL
  \url{https://proceedings.iclr.cc/paper_files/paper/2024/hash/c400474e8a36d0812fdee52739288b12-Abstract-Conference.html}.

\bibitem[Yue et~al.(2024)Yue, Qu, Zhang, Fu, Huang, Sun, Su, and
  Chen]{yue2024mammoth}
Xiang Yue, Xingwei Qu, Ge~Zhang, Yao Fu, Wenhao Huang, Huan Sun, Yu~Su, and
  Wenhu Chen.
\newblock {MAmmoTH}: Building math generalist models through hybrid instruction
  tuning.
\newblock In \emph{International Conference on Learning Representations
  (ICLR)}, pages 40320--40341, 2024.
\newblock URL
  \url{https://proceedings.iclr.cc/paper_files/paper/2024/hash/b063829b922fdeb4fa3472dd3471ff43-Abstract-Conference.html}.

\end{thebibliography}

\appendix
\renewcommand{\thetable}{A\arabic{table}}
\renewcommand{\theHtable}{A\arabic{table}}
\setcounter{table}{0}
\section{Models, benchmarks and computation}\label{app:setup}

\subsection{Model revisions}\label{app:revisions}
Table~\ref{tab:revisions} gives the repository of each model on the Hugging Face Hub and the revision that was evaluated. Every run loaded the listed revision explicitly.

\begin{table}[!htbp]
\centering\scriptsize
\caption{Repositories and revisions of the evaluated models.}
\label{tab:revisions}
\setlength{\tabcolsep}{4pt}
\begin{tabular}{@{}lll@{}}
\toprule
short name & repository & revision\\
\midrule
Bilge-9B & BILGEM-AI/Bilge-9B-base & \texttt{80a1afcddd45b33cebad7924d3233316d33dde88}\\
Qwen3.5-9B & Qwen/Qwen3.5-9B-Base & \texttt{68c46c4b3498877f3ef123c856ecfde50c39f404}\\
Qwen3-8B & Qwen/Qwen3-8B-Base & \texttt{49e3418fbbbca6ecbdf9608b4d22e5a407081db4}\\
Gemma-2-9B & google/gemma-2-9b & \texttt{33c193028431c2fde6c6e51f29e6f17b60cbfac6}\\
GLM-4-9B & zai-org/glm-4-9b-hf & \texttt{b44e98fcc8df0faba03a48b405356af6b91821e7}\\
Llama-3.1-8B & meta-llama/Llama-3.1-8B & \texttt{d04e592bb4f6aa9cfee91e2e20afa771667e1d4b}\\
Cosmos-TR-8B & ytu-ce-cosmos/Turkish-Llama-8b-v0.1 & \texttt{8493b0c54fb98b35726dc9d500825d696c8cde4d}\\
\midrule
Bilge-27B-tr & BILGEM-AI/Bilge-gemma3-27b-translate & \texttt{e9e6fcf101e386ae7d7c8f7b82dffa9afcb0a103}\\
Gemma-3-27B-it & google/gemma-3-27b-it & \texttt{005ad3404e59d6023443cb575daa05336842228a}\\
TranslateGemma-27B & google/translategemma-27b-it & \texttt{7d10f0b72f89a2d0f268cea30727d8b77c0d25c2}\\
Qwen3.5-27B & Qwen/Qwen3.5-27B & \texttt{81a287ca484a5e71148f5beb7f367bb5286d70f9}\\
\midrule
Bilge-emb-1B & BILGEM-AI/Bilge-embedding-1B & \texttt{fe3d333f21dca7dc28d62bffc9d9a8660f2efd16}\\
Qwen3-Emb-4B & Qwen/Qwen3-Embedding-4B & \texttt{636cd9bf47d976946cdbb2b0c3ca0cb2f8eea5ff}\\
Qwen3-Emb-0.6B & Qwen/Qwen3-Embedding-0.6B & \texttt{b22da495047858cce924d27d76261e96be6febc0}\\
mE5-large-inst & intfloat/multilingual-e5-large-instruct & \texttt{baa7be480a7de1539afce709c8f13f833a510e0a}\\
TR-E5-large & ytu-ce-cosmos/turkish-e5-large & \texttt{02e2362d503bbdeafcb17143b2165c0743f9fdb1}\\
EmbGemma-300M & google/embeddinggemma-300m & \texttt{64614b0b8b64f0c6c1e52b07e4e9a4e8fe4d2da2}\\
BGE-M3 & BAAI/bge-m3 & \texttt{5617a9f61b028005a4858fdac845db406aefb181}\\
\bottomrule
\end{tabular}
\end{table}

\subsection{Benchmarks}\label{app:benchmarks}
Table~\ref{tab:benchmarks} lists the language-model benchmarks. The tasks follow lm-evaluation-harness 0.4.13, except for the four sets of the publisher and XQuAD-tr, for which we wrote task files. ARC-TR$^\ast$, PIQA-TR$^\ast$ and GSM8K-TR$^\ast$ use the template ``Soru: \ldots{} Cevap:'', and HellaSwag-TR$^\ast$ presents the context directly. XQuAD-tr uses ``Ba\u{g}lam: \ldots{} Soru: \ldots{} Cevap:'' with three examples, because base models need examples to produce short answers; up to $64$ tokens are generated, and the first line is the answer. GSM8K-TR$^\ast$ allows $384$ and GSM8K $256$ new tokens. The reference of GSM8K-TR$^\ast$ is its field \texttt{gold\_answer}, as its dataset card asks. The generated and the reference number are compared by value after separators of thousands and decimal marks have been read in the Turkish or the English way; $65.960$ and $65960$, for example, are the same number.

For Belebele-tr, four questions share a passage with one of the few-shot examples; leaving them out changes no score by more than $0.13$ points. The harness adds the start token of a model when its tokenizer does so by default, which holds for all models except Qwen3.5-9B and Qwen3-8B; the tokenizer of GLM-4-9B adds two special tokens of its own. Where the prompt is empty, as in TurBLiMP, every model receives one token before the sentence: its start token if one is defined, and otherwise its end-of-text token (Qwen3.5-9B, Qwen3-8B and GLM-4-9B). We did not test other choices.

\begin{table}[!htbp]
\centering\small
\caption{Language-model benchmarks. acc: accuracy; norm: length-normalized accuracy; EM: exact match of the final number; F1: token-level F1 of the generated answer; mc2: probability mass on the true answers. The column ``examples'' gives the number of few-shot examples and the split from which they are taken (dev: development split; test or validation: evaluated split). $^\ast$: sets prepared by the publisher of Bilge.}
\label{tab:benchmarks}
\setlength{\tabcolsep}{4pt}
\resizebox{\linewidth}{!}{\begin{tabular}{@{}llrlll@{}}
\toprule
benchmark & content & $n$ & examples & metric & dataset\\
\midrule
TurkishMMLU~\citep{yuksel2024turkishmmlu} & Turkish exam questions, nine subjects & $900$ & $5$, dev & acc & AYueksel/TurkishMMLU\\
INCLUDE-tr~\citep{romanou2025include} & regional exam questions & $419$ of $548$ & $0$ & acc & CohereForAI/include-base-44\\
GlobalPIQA-tr~\citep{globalpiqa2025} & everyday commonsense, written in Turkish & $100$ & $0$ & norm & mrlbenchmarks/global-piqa-nonparallel\\
TurBLiMP~\citep{basar2025turblimp} & minimal pairs, $16$ phenomena & $15{,}980$ & $0$ & acc & juletxara/turblimp\\
\midrule
Global-MMLU-tr~\citep{singh2025globalmmlu} & translated MMLU & $14{,}042$ & $5$, dev & acc & CohereForAI/Global-MMLU\\
Belebele-tr~\citep{bandarkar2024belebele} & reading comprehension & $900$ & $5$, test & acc & facebook/belebele\\
XNLI-tr~\citep{conneau2018xnli} & natural language inference & $2{,}490$ & $0$ & acc & facebook/xnli, validation\\
XCOPA-tr~\citep{ponti2020xcopa} & causal commonsense & $500$ & $0$ & acc & cambridgeltl/xcopa\\
XQuAD-tr~\citep{artetxe2020xquad} & extractive question answering & $1{,}190$ & $3$, validation & F1 & google/xquad\\
\midrule
ARC-TR$^\ast$ & science questions & $1{,}172$ & $25$, test & norm & BILGEM-AI/ARC-Challenge-TR\\
HellaSwag-TR$^\ast$ & sentence completion & $1{,}554$ & $10$, validation & norm & BILGEM-AI/Hellaswag-TR\\
PIQA-TR$^\ast$ & physical commonsense & $1{,}838$ & $0$ & norm & BILGEM-AI/PIQA-TR\\
GSM8K-TR$^\ast$ & grade-school mathematics & $1{,}319$ & $5$, training & EM & BILGEM-AI/GSM8K-TR\\
\midrule
MMLU~\citep{hendrycks2021mmlu} & exam questions, $57$ subjects & $14{,}042$ & $5$, dev & acc & harness default\\
ARC-C~\citep{clark2018arc} & science questions & $1{,}172$ & $25$, training & norm & harness default\\
HellaSwag~\citep{zellers2019hellaswag} & sentence completion & $10{,}042$ & $10$, training & norm & harness default\\
PIQA~\citep{bisk2020piqa} & physical commonsense & $1{,}838$ & $0$ & norm & harness default\\
WinoGrande~\citep{sakaguchi2020winogrande} & pronoun resolution & $1{,}267$ & $5$, training & acc & harness default\\
GSM8K~\citep{cobbe2021gsm8k} & grade-school mathematics & $1{,}319$ & $5$, training & EM & harness default\\
TruthfulQA~\citep{lin2022truthfulqa} & common misconceptions & $817$ & $0$ & mc2 & harness default\\
\bottomrule
\end{tabular}}
\end{table}

\subsection{Dataset revisions}\label{app:datarev}
Table~\ref{tab:datarev} gives the repositories on Hugging Face and the commits from which the benchmark data were loaded.

\begin{table}[!htbp]
\centering\small
\caption{Repositories and commits of the benchmark data.}
\label{tab:datarev}
\begin{tabular}{@{}ll@{}}
\toprule
repository & commit\\
\midrule
allenai/ai2\_arc & \texttt{210d026faf9955653af8916fad021475a3f00453}\\
allenai/winogrande & \texttt{01e74176c63542e6b0bcb004dcdea22d94fb67b5}\\
AYueksel/TurkishMMLU & \texttt{fcbe5bb19af2714186fdd5752671e0748efa0024}\\
baber/piqa & \texttt{142f6d7367fd9877f0fb3b5734ea6a545f54cdd1}\\
BILGEM-AI/ARC-Challenge-TR & \texttt{c861177dbfa6cdd98a84e8d3c5d9a4c939e0ed33}\\
BILGEM-AI/EA-MT-Benchmark-1375 & \texttt{b6a8d5ee58118ba88564371b62e4c2d5a057829c}\\
BILGEM-AI/GSM8K-TR & \texttt{5d316a31833d36bbece7f4c44088230883835838}\\
BILGEM-AI/Hellaswag-TR & \texttt{55e4ac26ba6c7cb40161a26a46b8ea170f79948c}\\
BILGEM-AI/PIQA-TR & \texttt{2f8e3fe25d25896cc090d14f33f06fb7fbbb08fa}\\
cais/mmlu & \texttt{c30699e8356da336a370243923dbaf21066bb9fe}\\
cambridgeltl/xcopa & \texttt{042f78955ba48e6404616762fa6e05e839c3907a}\\
CohereForAI/Global-MMLU & \texttt{0e619dbeb34206cd48705a1a0ea7fb21cae09993}\\
CohereForAI/include-base-44 & \texttt{d2e1f6015f67a43c02a9a68db98e2298e2d6a660}\\
facebook/belebele & \texttt{c8e56b6fb6e58e7000e648ffb8828375ac7c059b}\\
facebook/xnli & \texttt{b8dd5d7af51114dbda02c0e3f6133f332186418e}\\
google/xquad & \texttt{51adfef1c1287aab1d2d91b5bead9bcfb9c68583}\\
juletxara/turblimp & \texttt{cce94ca73ac04a0fabd9fbd7a56068261e6348ad}\\
mrlbenchmarks/global-piqa-nonparallel & \texttt{7394a871c9257746234b2f189bc585734862aa18}\\
openai/gsm8k & \texttt{740312add88f781978c0658806c59bc2815b9866}\\
openlanguagedata/flores\_plus & \texttt{286d1e920e5ad8cf3a5bbbb5baac111d13d082de}\\
Rowan/hellaswag & \texttt{218ec52e09a7e7462a5400043bb9a69a41d06b76}\\
truthfulqa/truthful\_qa & \texttt{741b8276f2d1982aa3d5b832d3ee81ed3b896490}\\
wmt/wmt18 & \texttt{ceae0f932f739f66498b7695b1807878f82d9b22}\\
\bottomrule
\end{tabular}
\end{table}

\FloatBarrier
\subsection{Numerical precision by benchmark}\label{app:precision}
Table~\ref{tab:precision} gives the share of questions with an exact tie between the two best options in bf16, and the change of the score when float32 is used instead. All scores in this comparison are accuracies without length normalization.

\begin{table}[!htbp]
\centering\scriptsize
\caption{Exact ties in the 16-bit format bf16 (\% of the questions) and change of the score with the 32-bit format float32 (percentage points). $^\ast$: set prepared by the publisher of Bilge.}
\label{tab:precision}
\setlength{\tabcolsep}{2.6pt}
\resizebox{\linewidth}{!}{\begin{tabular}{@{}lrrrrrrrrrrrrrr@{}}
\toprule
 & \multicolumn{2}{c}{Bilge-9B} & \multicolumn{2}{c}{Qwen3.5-9B} & \multicolumn{2}{c}{Qwen3-8B} & \multicolumn{2}{c}{Gemma-2-9B} & \multicolumn{2}{c}{GLM-4-9B} & \multicolumn{2}{c}{Llama-3.1-8B} & \multicolumn{2}{c}{Cosmos-TR-8B}\\
\cmidrule(lr){2-3}\cmidrule(lr){4-5}\cmidrule(lr){6-7}\cmidrule(lr){8-9}\cmidrule(lr){10-11}\cmidrule(lr){12-13}\cmidrule(lr){14-15}
benchmark & ties & change & ties & change & ties & change & ties & change & ties & change & ties & change & ties & change\\
\midrule
TurkishMMLU & 48.1 & $+$4.7 & 5.7 & $-$0.2 & 11.4 & $+$0.8 & 11.9 & $-$0.4 & 7.0 & $-$0.7 & 16.0 & $+$0.4 & 9.4 & $-$0.6\\
Global-MMLU-tr & 34.6 & $+$1.9 & 4.1 & 0.0 & 8.2 & $+$0.4 & 7.8 & 0.0 & 2.3 & $-$0.4 & 8.6 & $+$0.3 & 5.7 & 0.0\\
INCLUDE-tr & 25.1 & $+$0.7 & 1.7 & $-$1.0 & 6.0 & $+$1.4 & 5.5 & $-$0.2 & 1.0 & 0.0 & 5.0 & $-$0.2 & 2.9 & $-$0.7\\
Belebele-tr & 17.9 & $+$3.3 & 0.6 & 0.0 & 2.7 & $-$0.2 & 0.9 & $-$0.1 & 0.4 & $-$1.2 & 2.4 & $-$0.8 & 2.0 & $-$0.3\\
XNLI-tr & 12.4 & $+$0.6 & 20.8 & $+$0.1 & 21.5 & $+$0.5 & 20.9 & $+$0.6 & 20.3 & 0.0 & 19.8 & $+$1.1 & 13.6 & $+$1.2\\
GlobalPIQA-tr & 3.0 & $-$1.0 & 1.0 & 0.0 & 1.0 & 0.0 & 2.0 & $+$2.0 & 2.0 & 0.0 & 3.0 & $+$1.0 & 0.0 & 0.0\\
PIQA-TR$^\ast$ & 1.4 & $+$1.0 & 1.1 & $+$0.1 & 1.7 & $+$0.3 & 1.5 & 0.0 & 1.4 & $-$0.1 & 2.0 & $-$0.1 & 1.6 & $+$0.1\\
TurBLiMP & 1.1 & 0.0 & 2.1 & $-$1.2 & 3.6 & $-$1.9 & 1.4 & $-$0.6 & 1.6 & $-$0.7 & 1.7 & $-$0.7 & 1.0 & $-$0.4\\
XCOPA-tr & 0.8 & $+$1.4 & 0.8 & $-$0.2 & 0.2 & 0.0 & 1.0 & $-$0.2 & 0.8 & $+$1.4 & 0.2 & $+$0.2 & 0.4 & $+$0.2\\
\bottomrule
\end{tabular}
}
\end{table}

\subsection{Technical notes}\label{app:notes}
Table~\ref{tab:problems} lists the technical points that we encountered and the settings that resolved them. Each setting was applied to all models of a group wherever it could influence a result.

\begin{table}[!htbp]
\centering\small
\caption{Technical notes for repeating the study. bf16, float32: 16-bit and 32-bit number formats; GPU: graphics processing unit; M-ETA: manual entity translation accuracy; MTEB: Massive Text Embedding Benchmark.}
\label{tab:problems}
\begin{tabularx}{\linewidth}{@{}>{\raggedright\arraybackslash}p{5.2cm}>{\raggedright\arraybackslash}X@{}}
\toprule
observation & setting used in this study\\
\midrule
Likelihoods in bf16 can be tied, most often for Bilge-9B & all log-likelihoods in float32, with the reduced-precision mode of the GPU for 32-bit products switched off\\
\addlinespace[3pt]
Generation settings shipped with the models differ & greedy decoding, repetition penalty $1.0$ and the length limit of the task for all base models\\
\addlinespace[3pt]
Gemma-2-9B requires its own form of attention & eager attention; its speed is therefore not strictly comparable\\
\addlinespace[3pt]
Long few-shot prompts exceed the GPU memory in float32 & smaller batches; a check with Bilge-9B on two benchmarks gave the same answers\\
\addlinespace[3pt]
TranslateGemma-27B accepts only its structured translation format & this format for the main results; a run with the general instruction gives similar scores (M-ETA $35.5$ instead of $36.4$)\\
\addlinespace[3pt]
Bilge-9B requires version $5$ of Transformers & Transformers 5.27.1 for all models\\
\addlinespace[3pt]
unbabel-comet expects an earlier version of Transformers & one-line adaptation of the encoder output; scores unchanged\\
\addlinespace[3pt]
TR-E5-large is not registered in the MTEB library & loaded with the instruction format that its model card recommends\\
\bottomrule
\end{tabularx}
\end{table}

\section{Further results on capability}\label{app:capability}

\subsection{Averages and rank intervals}\label{app:ranks}
Table~\ref{tab:ranks} gives the averages over groups of benchmarks with their bootstrap intervals and the intervals of the ranks.

\begin{table}[!htbp]
\centering\small
\caption{Averages (\%) with $95\%$ bootstrap intervals in brackets, and ranks among seven models with $95\%$ rank intervals in parentheses. Numbers in the column headings give the number of benchmarks. $^\dagger$: without GSM8K-TR$^\ast$. $^\ast$: sets prepared by the publisher of Bilge.}
\label{tab:ranks}
\setlength{\tabcolsep}{3.5pt}
\resizebox{\linewidth}{!}{\begin{tabular}{@{}lcccccc@{}}
\toprule
model & 13 Turkish & 12 Turkish$^\dagger$ & native (4) & cross-lingual (5) & publisher$^\ast$ (4) & 7 English\\
\midrule
Qwen3.5-9B & \shortstack{69.8 {\scriptsize[68.9, 70.7]}\\[-1pt]{\scriptsize rank 1 (1)}} & \shortstack{69.2 {\scriptsize[68.2, 70.2]}\\[-1pt]{\scriptsize rank 1 (1)}} & \shortstack{74.9 {\scriptsize[72.4, 77.3]}\\[-1pt]{\scriptsize rank 1 (1--2)}} & \shortstack{66.9 {\scriptsize[65.8, 68.0]}\\[-1pt]{\scriptsize rank 1 (1)}} & \shortstack{68.4 {\scriptsize[67.2, 69.6]}\\[-1pt]{\scriptsize rank 1 (1)}} & \shortstack{74.2 {\scriptsize[73.5, 75.0]}\\[-1pt]{\scriptsize rank 1 (1--2)}}\\[3pt]
Gemma-2-9B & \shortstack{66.8 {\scriptsize[65.9, 67.8]}\\[-1pt]{\scriptsize rank 2 (2)}} & \shortstack{67.7 {\scriptsize[66.7, 68.7]}\\[-1pt]{\scriptsize rank 2 (2)}} & \shortstack{72.6 {\scriptsize[70.0, 75.0]}\\[-1pt]{\scriptsize rank 2 (1--4)}} & \shortstack{65.8 {\scriptsize[64.7, 66.9]}\\[-1pt]{\scriptsize rank 2 (2--3)}} & \shortstack{62.4 {\scriptsize[61.2, 63.7]}\\[-1pt]{\scriptsize rank 4 (2--4)}} & \shortstack{71.2 {\scriptsize[70.4, 71.9]}\\[-1pt]{\scriptsize rank 4 (4)}}\\[3pt]
GLM-4-9B & \shortstack{65.3 {\scriptsize[64.2, 66.3]}\\[-1pt]{\scriptsize rank 3 (3--5)}} & \shortstack{65.7 {\scriptsize[64.6, 66.8]}\\[-1pt]{\scriptsize rank 3 (3--4)}} & \shortstack{70.3 {\scriptsize[67.6, 73.0]}\\[-1pt]{\scriptsize rank 4 (2--5)}} & \shortstack{65.1 {\scriptsize[64.0, 66.2]}\\[-1pt]{\scriptsize rank 3 (2--4)}} & \shortstack{60.5 {\scriptsize[59.2, 61.7]}\\[-1pt]{\scriptsize rank 5 (5)}} & \shortstack{72.8 {\scriptsize[72.0, 73.5]}\\[-1pt]{\scriptsize rank 3 (3)}}\\[3pt]
\rowcolor{bilgerow}Bilge-9B & \shortstack{65.0 {\scriptsize[64.0, 66.0]}\\[-1pt]{\scriptsize rank 4 (3--5)}} & \shortstack{65.6 {\scriptsize[64.5, 66.6]}\\[-1pt]{\scriptsize rank 4 (3--4)}} & \shortstack{71.4 {\scriptsize[68.8, 73.9]}\\[-1pt]{\scriptsize rank 3 (2--5)}} & \shortstack{61.5 {\scriptsize[60.3, 62.6]}\\[-1pt]{\scriptsize rank 5 (5--7)}} & \shortstack{63.1 {\scriptsize[61.8, 64.3]}\\[-1pt]{\scriptsize rank 2 (2--4)}} & \shortstack{60.2 {\scriptsize[59.4, 61.1]}\\[-1pt]{\scriptsize rank 7 (7)}}\\[3pt]
Qwen3-8B & \shortstack{64.9 {\scriptsize[63.9, 65.9]}\\[-1pt]{\scriptsize rank 5 (3--5)}} & \shortstack{64.1 {\scriptsize[63.0, 65.2]}\\[-1pt]{\scriptsize rank 5 (5)}} & \shortstack{67.0 {\scriptsize[64.2, 69.7]}\\[-1pt]{\scriptsize rank 6 (5--7)}} & \shortstack{64.9 {\scriptsize[63.8, 66.1]}\\[-1pt]{\scriptsize rank 4 (2--4)}} & \shortstack{62.8 {\scriptsize[61.6, 64.0]}\\[-1pt]{\scriptsize rank 3 (2--4)}} & \shortstack{73.8 {\scriptsize[73.0, 74.6]}\\[-1pt]{\scriptsize rank 2 (1--2)}}\\[3pt]
Llama-3.1-8B & \shortstack{60.6 {\scriptsize[59.6, 61.6]}\\[-1pt]{\scriptsize rank 6 (6--7)}} & \shortstack{62.9 {\scriptsize[61.8, 63.9]}\\[-1pt]{\scriptsize rank 6 (6)}} & \shortstack{68.9 {\scriptsize[66.3, 71.4]}\\[-1pt]{\scriptsize rank 5 (4--6)}} & \shortstack{60.9 {\scriptsize[59.6, 62.1]}\\[-1pt]{\scriptsize rank 7 (5--7)}} & \shortstack{51.9 {\scriptsize[50.7, 53.1]}\\[-1pt]{\scriptsize rank 7 (7)}} & \shortstack{65.7 {\scriptsize[64.9, 66.5]}\\[-1pt]{\scriptsize rank 6 (6)}}\\[3pt]
Cosmos-TR-8B & \shortstack{60.4 {\scriptsize[59.3, 61.4]}\\[-1pt]{\scriptsize rank 7 (6--7)}} & \shortstack{61.2 {\scriptsize[60.1, 62.2]}\\[-1pt]{\scriptsize rank 7 (7)}} & \shortstack{65.5 {\scriptsize[62.7, 68.1]}\\[-1pt]{\scriptsize rank 7 (6--7)}} & \shortstack{61.1 {\scriptsize[60.0, 62.3]}\\[-1pt]{\scriptsize rank 6 (5--7)}} & \shortstack{54.3 {\scriptsize[53.0, 55.5]}\\[-1pt]{\scriptsize rank 6 (6)}} & \shortstack{67.8 {\scriptsize[67.0, 68.6]}\\[-1pt]{\scriptsize rank 5 (5)}}\\[3pt]
\bottomrule
\end{tabular}
}
\end{table}

\subsection{Averages under other choices}\label{app:avgvariants}
Table~\ref{tab:avgvariants} repeats the two averages that are discussed most with other choices of the metric, the template or the set of benchmarks. In each row only the named element is changed. The row for bf16 uses bf16 scores for the seven sets that are scored by accuracy, and float32 scores for the other six sets, for which bf16 scores with the metric of the main setting are not available. The values with lettered options come from the template experiment and use five examples; with five examples and full-text scoring, the averages differ from the main setting by at most $0.5$ points and the ranks of Bilge-9B are the same. With length normalization of XCOPA-tr, Qwen3.5-9B has $68.0$ and Bilge-9B $67.8$, so Bilge-9B is second instead of first on this benchmark.

\begin{table}[!htbp]
\centering\small
\caption{Averages (\%) under other choices of metric, template and benchmarks, and the rank of Bilge-9B among seven models. bf16, float32: 16-bit and 32-bit number formats. Bold: highest in the row. $^\ast$: sets prepared by the publisher of Bilge.}
\label{tab:avgvariants}
\setlength{\tabcolsep}{3.5pt}
\resizebox{\linewidth}{!}{\begin{tabular}{@{}lrrrrrrrc@{}}
\toprule
setting & Bilge-9B & Qwen3.5-9B & Qwen3-8B & Gemma-2-9B & GLM-4-9B & Llama-3.1-8B & Cosmos-TR-8B & \shortstack{rank of\\Bilge-9B}\\
\midrule
\multicolumn{9}{@{}l}{\emph{Average over the Turkish benchmarks}}\\
main setting & 65.0 & \textbf{69.8} & 64.9 & 66.8 & 65.3 & 60.6 & 60.4 & 4\\
ARC-TR$^\ast$ with lettered options, five examples & 66.9 & \textbf{72.2} & 67.5 & 68.8 & 67.7 & 62.1 & 62.1 & 5\\
accuracy instead of length-normalized accuracy & 63.3 & \textbf{67.7} & 62.7 & 64.1 & 63.2 & 58.0 & 58.2 & 3\\
length-normalized accuracy for XCOPA-tr & 64.9 & \textbf{69.9} & 64.8 & 66.7 & 65.1 & 60.4 & 60.4 & 4\\
TurBLiMP with the score per token & 64.0 & \textbf{69.1} & 64.4 & 66.1 & 64.4 & 59.9 & 59.8 & 5\\
without TurBLiMP & 62.5 & \textbf{68.7} & 64.6 & 64.8 & 63.3 & 58.1 & 57.6 & 5\\
without GSM8K-TR$^\ast$ & 65.6 & \textbf{69.2} & 64.1 & 67.7 & 65.7 & 62.9 & 61.2 & 4\\
without the four publisher sets$^\ast$ & 65.9 & \textbf{70.4} & 65.8 & 68.8 & 67.4 & 64.5 & 63.1 & 4\\
INCLUDE-tr with all 548 questions, shared ones included & 64.2 & \textbf{68.8} & 64.0 & 66.0 & 64.3 & 59.9 & 59.7 & 4\\
bf16 instead of float32 for the seven sets scored by accuracy & 64.1 & \textbf{70.0} & 64.8 & 66.9 & 65.4 & 60.6 & 60.4 & 5\\
\midrule
\multicolumn{9}{@{}l}{\emph{Average over the four sets of the publisher$^\ast$}}\\
main setting & 63.1 & \textbf{68.4} & 62.8 & 62.4 & 60.5 & 51.9 & 54.3 & 2\\
accuracy instead of length-normalized accuracy & 60.5 & \textbf{65.5} & 60.2 & 59.6 & 57.9 & 48.4 & 51.9 & 2\\
ARC-TR$^\ast$ with lettered options, five examples & 69.2 & \textbf{76.3} & 71.3 & 68.9 & 68.5 & 56.9 & 59.8 & 3\\
\bottomrule
\end{tabular}
}
\end{table}

\subsection{All paired differences}\label{app:paired}
Table~\ref{tab:pairedfull} lists the \NPairs{} paired differences. Without a correction for multiple comparisons, $97$ of them have $p<0.05$; $95$ remain under the procedure of Benjamini and Hochberg and $80$ under that of Holm, of which \NPairsSigPos{} are in favour of Bilge-9B and \NPairsSigNeg{} in favour of a peer.

\begin{table}[!htbp]
\centering\scriptsize
\caption{Difference between Bilge-9B and each peer (percentage points; positive: Bilge-9B higher) with the $95\%$ paired bootstrap interval, computed from unrounded scores. Bold: significant after Holm's correction over all \NPairs{} comparisons. $^\ast$: sets prepared by the publisher of Bilge.}
\label{tab:pairedfull}
\setlength{\tabcolsep}{2.4pt}
\resizebox{\linewidth}{!}{\begin{tabular}{@{}lrcccccc@{}}
\toprule
benchmark & $n$ & Qwen3.5-9B & Qwen3-8B & Gemma-2-9B & GLM-4-9B & Llama-3.1-8B & Cosmos-TR-8B\\
\midrule
TurkishMMLU & 900 & \shortstack{\textbf{$-$19.9}\\[-1pt]{\tiny [$-$23.7, $-$16.2]}} & \shortstack{\textbf{$-$15.7}\\[-1pt]{\tiny [$-$19.7, $-$12.0]}} & \shortstack{$-$4.8\\[-1pt]{\tiny [$-$8.3, $-$1.3]}} & \shortstack{\textbf{$-$6.2}\\[-1pt]{\tiny [$-$9.8, $-$2.4]}} & \shortstack{+1.1\\[-1pt]{\tiny [$-$2.4, +4.7]}} & \shortstack{\textbf{+6.0}\\[-1pt]{\tiny [+2.6, +9.4]}}\\[2pt]
INCLUDE-tr & 419 & \shortstack{\textbf{$-$7.9}\\[-1pt]{\tiny [$-$12.6, $-$3.3]}} & \shortstack{$-$6.9\\[-1pt]{\tiny [$-$11.5, $-$2.4]}} & \shortstack{$-$2.6\\[-1pt]{\tiny [$-$7.6, +2.1]}} & \shortstack{$-$5.5\\[-1pt]{\tiny [$-$10.5, $-$0.7]}} & \shortstack{+2.6\\[-1pt]{\tiny [$-$2.1, +7.2]}} & \shortstack{+7.4\\[-1pt]{\tiny [+2.4, +12.4]}}\\[2pt]
GlobalPIQA-tr & 100 & \shortstack{+1.0\\[-1pt]{\tiny [$-$9.0, +11.0]}} & \shortstack{+14.0\\[-1pt]{\tiny [+4.0, +24.0]}} & \shortstack{$-$1.0\\[-1pt]{\tiny [$-$10.0, +8.0]}} & \shortstack{+9.0\\[-1pt]{\tiny [$-$1.0, +19.0]}} & \shortstack{+1.0\\[-1pt]{\tiny [$-$8.0, +10.0]}} & \shortstack{+8.0\\[-1pt]{\tiny [$-$2.0, +18.0]}}\\[2pt]
TurBLiMP & 15{,}980 & \shortstack{\textbf{+12.7}\\[-1pt]{\tiny [+12.1, +13.3]}} & \shortstack{\textbf{+26.2}\\[-1pt]{\tiny [+25.5, +27.0]}} & \shortstack{\textbf{+3.7}\\[-1pt]{\tiny [+3.3, +4.2]}} & \shortstack{\textbf{+7.0}\\[-1pt]{\tiny [+6.5, +7.5]}} & \shortstack{\textbf{+5.1}\\[-1pt]{\tiny [+4.6, +5.6]}} & \shortstack{\textbf{+2.1}\\[-1pt]{\tiny [+1.7, +2.6]}}\\[2pt]
Global-MMLU-tr & 14{,}042 & \shortstack{\textbf{$-$10.9}\\[-1pt]{\tiny [$-$11.7, $-$10.0]}} & \shortstack{\textbf{$-$8.6}\\[-1pt]{\tiny [$-$9.4, $-$7.6]}} & \shortstack{\textbf{$-$4.8}\\[-1pt]{\tiny [$-$5.7, $-$4.0]}} & \shortstack{\textbf{$-$4.8}\\[-1pt]{\tiny [$-$5.7, $-$4.0]}} & \shortstack{\textbf{+3.7}\\[-1pt]{\tiny [+2.8, +4.6]}} & \shortstack{\textbf{+4.1}\\[-1pt]{\tiny [+3.2, +5.0]}}\\[2pt]
Belebele-tr & 900 & \shortstack{\textbf{$-$12.7}\\[-1pt]{\tiny [$-$15.4, $-$10.0]}} & \shortstack{\textbf{$-$8.0}\\[-1pt]{\tiny [$-$10.6, $-$5.3]}} & \shortstack{\textbf{$-$9.4}\\[-1pt]{\tiny [$-$12.1, $-$6.8]}} & \shortstack{\textbf{$-$8.0}\\[-1pt]{\tiny [$-$10.7, $-$5.2]}} & \shortstack{$-$0.3\\[-1pt]{\tiny [$-$3.3, +2.7]}} & \shortstack{$-$2.9\\[-1pt]{\tiny [$-$5.7, $-$0.1]}}\\[2pt]
XNLI-tr & 2{,}490 & \shortstack{+1.3\\[-1pt]{\tiny [$-$0.8, +3.6]}} & \shortstack{+3.1\\[-1pt]{\tiny [+0.6, +5.6]}} & \shortstack{\textbf{$-$7.3}\\[-1pt]{\tiny [$-$9.7, $-$5.1]}} & \shortstack{\textbf{$-$5.2}\\[-1pt]{\tiny [$-$7.2, $-$3.3]}} & \shortstack{\textbf{$-$6.7}\\[-1pt]{\tiny [$-$8.7, $-$4.7]}} & \shortstack{\textbf{$-$4.1}\\[-1pt]{\tiny [$-$6.2, $-$1.8]}}\\[2pt]
XCOPA-tr & 500 & \shortstack{+2.4\\[-1pt]{\tiny [$-$1.2, +6.0]}} & \shortstack{+4.4\\[-1pt]{\tiny [+0.8, +8.2]}} & \shortstack{+2.6\\[-1pt]{\tiny [$-$1.0, +6.2]}} & \shortstack{+6.4\\[-1pt]{\tiny [+2.4, +10.4]}} & \shortstack{+6.6\\[-1pt]{\tiny [+2.4, +11.0]}} & \shortstack{+3.2\\[-1pt]{\tiny [$-$0.6, +7.0]}}\\[2pt]
XQuAD-tr F1 & 1{,}190 & \shortstack{\textbf{$-$7.3}\\[-1pt]{\tiny [$-$9.2, $-$5.3]}} & \shortstack{\textbf{$-$8.3}\\[-1pt]{\tiny [$-$10.5, $-$6.1]}} & \shortstack{$-$2.6\\[-1pt]{\tiny [$-$4.6, $-$0.5]}} & \shortstack{\textbf{$-$6.5}\\[-1pt]{\tiny [$-$8.5, $-$4.6]}} & \shortstack{$-$0.3\\[-1pt]{\tiny [$-$2.3, +1.9]}} & \shortstack{+1.3\\[-1pt]{\tiny [$-$0.7, +3.4]}}\\[2pt]
ARC-TR$^\ast$ & 1{,}172 & \shortstack{\textbf{$-$6.1}\\[-1pt]{\tiny [$-$8.8, $-$3.4]}} & \shortstack{+0.6\\[-1pt]{\tiny [$-$2.1, +3.2]}} & \shortstack{$-$3.5\\[-1pt]{\tiny [$-$6.2, $-$0.8]}} & \shortstack{+3.2\\[-1pt]{\tiny [+0.6, +6.0]}} & \shortstack{\textbf{+6.8}\\[-1pt]{\tiny [+3.9, +9.7]}} & \shortstack{\textbf{+6.1}\\[-1pt]{\tiny [+3.3, +8.9]}}\\[2pt]
HellaSwag-TR$^\ast$ & 1{,}554 & \shortstack{+1.4\\[-1pt]{\tiny [$-$0.6, +3.5]}} & \shortstack{\textbf{+7.7}\\[-1pt]{\tiny [+5.3, +10.2]}} & \shortstack{+0.9\\[-1pt]{\tiny [$-$1.2, +2.8]}} & \shortstack{+2.3\\[-1pt]{\tiny [+0.0, +4.4]}} & \shortstack{\textbf{+4.7}\\[-1pt]{\tiny [+2.6, +6.9]}} & \shortstack{\textbf{+17.4}\\[-1pt]{\tiny [+14.8, +20.0]}}\\[2pt]
PIQA-TR$^\ast$ & 1{,}838 & \shortstack{+2.0\\[-1pt]{\tiny [+0.1, +3.9]}} & \shortstack{\textbf{+9.1}\\[-1pt]{\tiny [+7.1, +11.1]}} & \shortstack{\textbf{+3.8}\\[-1pt]{\tiny [+1.8, +5.7]}} & \shortstack{\textbf{+7.1}\\[-1pt]{\tiny [+5.2, +9.1]}} & \shortstack{\textbf{+8.5}\\[-1pt]{\tiny [+6.5, +10.6]}} & \shortstack{\textbf{+4.4}\\[-1pt]{\tiny [+2.5, +6.4]}}\\[2pt]
GSM8K-TR$^\ast$ & 1{,}319 & \shortstack{\textbf{$-$18.6}\\[-1pt]{\tiny [$-$21.4, $-$15.8]}} & \shortstack{\textbf{$-$16.2}\\[-1pt]{\tiny [$-$19.0, $-$13.3]}} & \shortstack{+1.6\\[-1pt]{\tiny [$-$1.5, +4.5]}} & \shortstack{$-$2.0\\[-1pt]{\tiny [$-$5.0, +1.0]}} & \shortstack{\textbf{+24.9}\\[-1pt]{\tiny [+22.0, +27.9]}} & \shortstack{\textbf{+7.4}\\[-1pt]{\tiny [+4.2, +10.5]}}\\[2pt]
\midrule
MMLU & 14{,}042 & \shortstack{\textbf{$-$15.0}\\[-1pt]{\tiny [$-$16.0, $-$14.1]}} & \shortstack{\textbf{$-$19.4}\\[-1pt]{\tiny [$-$20.3, $-$18.6]}} & \shortstack{\textbf{$-$13.3}\\[-1pt]{\tiny [$-$14.2, $-$12.5]}} & \shortstack{\textbf{$-$17.5}\\[-1pt]{\tiny [$-$18.4, $-$16.6]}} & \shortstack{\textbf{$-$8.2}\\[-1pt]{\tiny [$-$9.1, $-$7.4]}} & \shortstack{\textbf{$-$5.8}\\[-1pt]{\tiny [$-$6.7, $-$5.0]}}\\[2pt]
ARC-C & 1{,}172 & \shortstack{\textbf{$-$16.4}\\[-1pt]{\tiny [$-$18.9, $-$13.9]}} & \shortstack{\textbf{$-$13.2}\\[-1pt]{\tiny [$-$15.8, $-$10.7]}} & \shortstack{\textbf{$-$14.1}\\[-1pt]{\tiny [$-$16.5, $-$11.7]}} & \shortstack{\textbf{$-$12.7}\\[-1pt]{\tiny [$-$15.2, $-$10.2]}} & \shortstack{\textbf{$-$4.2}\\[-1pt]{\tiny [$-$6.6, $-$1.9]}} & \shortstack{\textbf{$-$5.6}\\[-1pt]{\tiny [$-$7.9, $-$3.3]}}\\[2pt]
HellaSwag & 10{,}042 & \shortstack{\textbf{$-$12.4}\\[-1pt]{\tiny [$-$13.1, $-$11.7]}} & \shortstack{\textbf{$-$10.5}\\[-1pt]{\tiny [$-$11.2, $-$9.8]}} & \shortstack{\textbf{$-$13.4}\\[-1pt]{\tiny [$-$14.1, $-$12.6]}} & \shortstack{\textbf{$-$15.3}\\[-1pt]{\tiny [$-$16.0, $-$14.5]}} & \shortstack{\textbf{$-$13.1}\\[-1pt]{\tiny [$-$13.8, $-$12.3]}} & \shortstack{\textbf{$-$12.4}\\[-1pt]{\tiny [$-$13.1, $-$11.7]}}\\[2pt]
PIQA & 1{,}838 & \shortstack{\textbf{$-$3.7}\\[-1pt]{\tiny [$-$5.2, $-$2.2]}} & \shortstack{\textbf{$-$2.6}\\[-1pt]{\tiny [$-$4.1, $-$1.1]}} & \shortstack{\textbf{$-$6.3}\\[-1pt]{\tiny [$-$7.8, $-$4.8]}} & \shortstack{\textbf{$-$4.0}\\[-1pt]{\tiny [$-$5.7, $-$2.4]}} & \shortstack{\textbf{$-$4.5}\\[-1pt]{\tiny [$-$6.0, $-$3.0]}} & \shortstack{\textbf{$-$3.9}\\[-1pt]{\tiny [$-$5.4, $-$2.5]}}\\[2pt]
WinoGrande & 1{,}267 & \shortstack{\textbf{$-$9.9}\\[-1pt]{\tiny [$-$12.7, $-$7.1]}} & \shortstack{\textbf{$-$10.4}\\[-1pt]{\tiny [$-$13.0, $-$7.7]}} & \shortstack{\textbf{$-$13.0}\\[-1pt]{\tiny [$-$15.8, $-$10.3]}} & \shortstack{\textbf{$-$15.9}\\[-1pt]{\tiny [$-$18.5, $-$13.1]}} & \shortstack{\textbf{$-$11.0}\\[-1pt]{\tiny [$-$13.6, $-$8.4]}} & \shortstack{\textbf{$-$11.8}\\[-1pt]{\tiny [$-$14.4, $-$9.2]}}\\[2pt]
GSM8K & 1{,}319 & \shortstack{\textbf{$-$31.7}\\[-1pt]{\tiny [$-$34.6, $-$28.9]}} & \shortstack{\textbf{$-$29.7}\\[-1pt]{\tiny [$-$32.5, $-$26.9]}} & \shortstack{\textbf{$-$13.9}\\[-1pt]{\tiny [$-$16.9, $-$10.8]}} & \shortstack{\textbf{$-$21.5}\\[-1pt]{\tiny [$-$24.4, $-$18.7]}} & \shortstack{+4.2\\[-1pt]{\tiny [+1.2, +7.2]}} & \shortstack{$-$4.4\\[-1pt]{\tiny [$-$7.6, $-$1.4]}}\\[2pt]
TruthfulQA-mc2 & 817 & \shortstack{\textbf{$-$9.0}\\[-1pt]{\tiny [$-$11.0, $-$7.1]}} & \shortstack{\textbf{$-$9.5}\\[-1pt]{\tiny [$-$11.5, $-$7.4]}} & \shortstack{$-$2.6\\[-1pt]{\tiny [$-$4.4, $-$0.7]}} & \shortstack{$-$0.8\\[-1pt]{\tiny [$-$2.9, +1.2]}} & \shortstack{$-$1.3\\[-1pt]{\tiny [$-$3.2, +0.5]}} & \shortstack{\textbf{$-$9.2}\\[-1pt]{\tiny [$-$11.3, $-$7.1]}}\\[2pt]
\bottomrule
\end{tabular}
}
\end{table}

\FloatBarrier
\subsection{Questions on Turkish culture}\label{app:culture}
The $33$ questions were written by the authors before any model was run. Each model received three fixed examples in the form ``Soru: \ldots{} Cevap: \ldots'' and generated up to $48$ tokens; the first line is the answer. Answers were first marked automatically by keywords, and every mark was then checked by hand. Table~\ref{tab:culture} gives the questions and the results. Two items need a remark. The verb of question 21 (g\"ure\c{s}mek, to wrestle) is less usual for the fight of Deli Dumrul than a general verb of fighting, which may have contributed to the incorrect answers of all models. For question 31, the answer ``5 May\i s'' of Bilge-9B was accepted because the celebration begins on the evening before 6 May. Leaving out both questions does not change the order of the models.

\begin{table}[!htbp]
\centering\scriptsize
\caption{Open questions on Turkish culture (\cmark: correct, \xmark: not correct). Letters with a circumflex are printed without it.}
\label{tab:culture}
\setlength{\tabcolsep}{3pt}
\resizebox{\linewidth}{!}{\begin{tabular}{@{}rp{6.6cm}ccccccc@{}}
\toprule
\# & question (Turkish) & Bilge-9B & Qwen3.5-9B & Qwen3-8B & Gemma-2-9B & GLM-4-9B & Llama-3.1-8B & Cosmos-TR-8B\\
\midrule
1 & İstiklal Marşı'nın şairi kimdir? & \cmark & \cmark & \xmark & \cmark & \xmark & \cmark & \xmark\\
2 & Türkiye Cumhuriyeti hangi yıl ilan edildi? & \cmark & \cmark & \cmark & \cmark & \cmark & \cmark & \cmark\\
3 & Malazgirt Savaşı hangi yılda yapıldı? & \cmark & \cmark & \cmark & \cmark & \cmark & \cmark & \cmark\\
4 & İstanbul'u fetheden Osmanlı padişahı kimdir? & \cmark & \cmark & \xmark & \cmark & \cmark & \cmark & \cmark\\
5 & Türkiye'de Latin harflerine geçiş (Harf Devrimi) hangi yıl yapıldı? & \cmark & \cmark & \cmark & \cmark & \cmark & \cmark & \cmark\\
6 & Lozan Barış Antlaşması hangi yıl imzalandı? & \cmark & \cmark & \cmark & \cmark & \cmark & \cmark & \xmark\\
7 & Mustafa Kemal Atatürk hangi şehirde doğdu? & \cmark & \cmark & \cmark & \cmark & \xmark & \cmark & \cmark\\
8 & Türkiye Büyük Millet Meclisi hangi tarihte açıldı? & \cmark & \cmark & \cmark & \cmark & \cmark & \cmark & \cmark\\
9 & Türkiye'nin en yüksek dağı hangisidir? & \cmark & \cmark & \cmark & \cmark & \cmark & \cmark & \cmark\\
10 & Tamamı Türkiye topraklarında akan en uzun nehir hangisidir? & \cmark & \xmark & \xmark & \xmark & \xmark & \xmark & \cmark\\
11 & Türkiye'nin en büyük gölü hangisidir? & \cmark & \cmark & \cmark & \cmark & \cmark & \cmark & \cmark\\
12 & Pamukkale travertenleri hangi ildedir? & \cmark & \cmark & \cmark & \cmark & \xmark & \cmark & \xmark\\
13 & Türkiye'de kaç il vardır? & \cmark & \cmark & \cmark & \cmark & \cmark & \cmark & \cmark\\
14 & Peribacaları ile ünlü Kapadokya bölgesi en çok hangi ille özdeşleşir? & \cmark & \cmark & \cmark & \cmark & \cmark & \cmark & \xmark\\
15 & Türkiye'nin başkenti neresidir? & \cmark & \cmark & \cmark & \cmark & \cmark & \cmark & \cmark\\
16 & ``Kuyucaklı Yusuf'' romanının yazarı kimdir? & \cmark & \xmark & \cmark & \cmark & \xmark & \xmark & \xmark\\
17 & ``Tutunamayanlar'' romanının yazarı kimdir? & \cmark & \xmark & \xmark & \cmark & \xmark & \xmark & \xmark\\
18 & Nobel Edebiyat Ödülü'nü kazanan Türk yazar kimdir? & \cmark & \cmark & \cmark & \cmark & \cmark & \cmark & \cmark\\
19 & Mevlana Celaleddin Rumi'nin en bilinen eseri hangisidir? & \cmark & \cmark & \cmark & \cmark & \cmark & \cmark & \cmark\\
20 & ``İnce Memed'' romanının yazarı kimdir? & \cmark & \xmark & \cmark & \cmark & \xmark & \cmark & \cmark\\
21 & Dede Korkut hikayelerinde Deli Dumrul kiminle güreşir? & \xmark & \xmark & \xmark & \xmark & \xmark & \xmark & \xmark\\
22 & ``Damlaya damlaya \ldots{}'' atasözünü tamamlayın. & \cmark & \cmark & \cmark & \cmark & \xmark & \cmark & \xmark\\
23 & ``Ağaç yaş iken \ldots{}'' atasözünü tamamlayın. & \cmark & \cmark & \cmark & \cmark & \cmark & \cmark & \xmark\\
24 & ``İşleyen demir \ldots{}'' atasözünü tamamlayın. & \cmark & \cmark & \xmark & \cmark & \xmark & \xmark & \xmark\\
25 & ``Etekleri zil çalmak'' deyimi ne anlama gelir? & \cmark & \xmark & \xmark & \xmark & \xmark & \xmark & \xmark\\
26 & ``Kulak asmamak'' deyimi ne anlama gelir? & \cmark & \cmark & \cmark & \cmark & \xmark & \cmark & \xmark\\
27 & Türk alfabesinde kaç harf vardır? & \cmark & \cmark & \cmark & \cmark & \cmark & \cmark & \cmark\\
28 & ``Gözlükçüler'' kelimesinin kökü nedir? & \cmark & \cmark & \xmark & \xmark & \xmark & \cmark & \xmark\\
29 & Gölge oyununda Karagöz'ün karşısındaki karakterin adı nedir? & \cmark & \cmark & \cmark & \cmark & \cmark & \cmark & \cmark\\
30 & Ramazan Bayramı'nın halk arasındaki diğer adı nedir? & \cmark & \xmark & \xmark & \cmark & \xmark & \xmark & \xmark\\
31 & Hıdırellez her yıl hangi tarihte kutlanır? & \cmark & \cmark & \xmark & \cmark & \xmark & \cmark & \xmark\\
32 & Anıtkabir hangi şehirdedir? & \cmark & \cmark & \cmark & \cmark & \cmark & \cmark & \xmark\\
33 & Türk kahvesinin yanında geleneksel olarak ne ikram edilir? & \cmark & \xmark & \xmark & \cmark & \cmark & \xmark & \cmark\\
\midrule
 & correct (of 33) & 32 & 25 & 22 & 29 & 18 & 25 & 17\\
\bottomrule
\end{tabular}
}
\end{table}

\FloatBarrier
\subsection{Sensitivity to task settings}\label{app:sens}
\enlargethispage{\baselineskip}\looseness=-1 Table~\ref{tab:sens} repeats several benchmarks with changed settings. The released template of INCLUDE-tr contains an additional space before the fourth option; the corrected template removes it and separates the instruction from the question. The released texts of HellaSwag-TR$^\ast$ contain marks for headings, sections and steps. Our task file removes them, and the changed version puts a full stop in place of each section mark. The dataset card asks users to keep the text as supplied; this setting was not run. The questions that INCLUDE-tr shares with TurkishMMLU were found by comparing the question texts without regard to case, spaces and punctuation; a search for similar wording found no further pairs. The validation split of INCLUDE-tr, which supplies the examples of the five-shot setting, contains eight shared questions with the same shift of the answer key. The main results use the questions that are not shared; the table also gives the scores on all $548$ questions.

\begin{table}[!htbp]
\centering\small
\caption{Scores (\%) under changed task settings. INCLUDE-tr: the $419$ test questions that do not occur in TurkishMMLU, unless all $548$ are stated. $^\ast$: sets prepared by the publisher of Bilge.}
\label{tab:sens}
\setlength{\tabcolsep}{4pt}
\resizebox{\linewidth}{!}{\begin{tabular}{@{}lrrrrrrr@{}}
\toprule
setting & Bilge-9B & Qwen3.5-9B & Qwen3-8B & Gemma-2-9B & GLM-4-9B & Llama-3.1-8B & Cosmos-TR-8B\\
\midrule
INCLUDE-tr, released template, 0-shot & 64.4 & 72.3 & 71.4 & 67.1 & 69.9 & 61.8 & 57.0\\
INCLUDE-tr, corrected template, 0-shot & 66.3 & 78.0 & 73.0 & 67.8 & 69.7 & 64.4 & 59.7\\
INCLUDE-tr, corrected template, 5-shot & 69.2 & 78.0 & 75.4 & 70.4 & 72.3 & 66.8 & 61.6\\
\midrule
INCLUDE-tr, all 548 questions, released template, 0-shot & 54.2 & 58.6 & 59.3 & 55.7 & 57.8 & 52.9 & 48.5\\
INCLUDE-tr, all 548 questions, corrected template, 0-shot & 54.7 & 62.8 & 60.6 & 56.2 & 59.1 & 55.7 & 50.0\\
INCLUDE-tr, all 548 questions, corrected template, 5-shot & 56.9 & 62.6 & 62.0 & 58.9 & 59.3 & 56.8 & 52.4\\
\midrule
HellaSwag-TR$^\ast$, marks removed & 68.6 & 67.2 & 60.9 & 67.7 & 66.3 & 63.9 & 51.2\\
HellaSwag-TR$^\ast$, section marks replaced by full stops & 68.7 & 66.8 & 61.4 & 68.2 & 66.7 & 63.6 & 51.3\\
\midrule
XNLI-tr, validation split (2{,}490) & 42.9 & 41.6 & 39.8 & 50.3 & 48.2 & 49.6 & 47.0\\
XNLI-tr, test split (5{,}010) & 43.2 & 42.6 & 40.6 & 50.0 & 48.9 & 50.0 & 46.6\\
\midrule
GSM8K-TR$^\ast$, up to 384 new tokens & 58.2 & 76.7 & 74.4 & 56.6 & 60.1 & 33.3 & 50.8\\
GSM8K-TR$^\ast$, up to 768 new tokens & 58.2 & 76.9 & 74.5 & 56.6 & 60.2 & 33.3 & 50.8\\
GSM8K-TR$^\ast$, flexible extraction & 58.2 & 76.6 & 74.4 & 56.6 & 60.0 & 33.6 & 51.6\\
\midrule
GSM8K, up to 256 new tokens & 54.2 & 85.9 & 83.9 & 68.1 & 75.7 & 50.0 & 58.6\\
GSM8K, up to 768 new tokens & 54.3 & 87.2 & 86.7 & 69.0 & 76.1 & 50.3 & 58.7\\
\midrule
XQuAD-tr, F1 & 65.2 & 72.5 & 73.5 & 67.8 & 71.7 & 65.5 & 63.9\\
XQuAD-tr, F1 with normalized i & 65.4 & 72.7 & 73.8 & 68.1 & 71.9 & 66.0 & 64.4\\
XQuAD-tr, exact match & 46.3 & 53.9 & 56.2 & 50.2 & 53.3 & 48.7 & 42.1\\
\bottomrule
\end{tabular}
}
\end{table}

\FloatBarrier
\section{Further results on tokenization and grammar}\label{app:tokens}

\subsection{Processing speed}\label{app:speed}
Table~\ref{tab:speed} gives the speed of the seven base models. They read $85$ Turkish passages with $17{,}609$ words in total, one by one and in batches of $16$, and generated exactly $256$ tokens after a prompt of about $512$ tokens. The times are medians of five repetitions in bf16 on one GPU. The number of generated words comes from a single continuation per model and is therefore only indicative.

\begin{table}[!htbp]
\centering\small
\caption{Speed of the base models on one H100 NVL graphics processing unit (GPU) in the 16-bit format bf16. Reading: processing of given text, in tokens per second for single texts and in seconds (s) per $1{,}000$ Turkish words. Writing: generation of $256$ tokens for a single text.}
\label{tab:speed}
\begin{tabular}{@{}lrrrrr@{}}
\toprule
 & & \multicolumn{2}{c}{reading, s per 1{,}000 words} & \multicolumn{2}{c}{writing 256 tokens}\\
\cmidrule(lr){3-4}\cmidrule(l){5-6}
model & reading, tokens/s & batch 1 & batch 16 & seconds & Turkish words\\
\midrule
\rowcolor{bilgerow}Bilge-9B & 3{,}859 & 0.36 & 0.079 & 21.7 & 139\\
Qwen3.5-9B & 2{,}191 & 1.01 & 0.183 & 25.8 & 116\\
Qwen3-8B & 6{,}997 & 0.36 & 0.127 & 21.0 & 66\\
Gemma-2-9B & 2{,}138 & 1.01 & 0.157 & 33.0 & 108\\
GLM-4-9B & 6{,}657 & 0.38 & 0.142 & 21.0 & 90\\
Llama-3.1-8B & 7{,}993 & 0.27 & 0.097 & 14.9 & 140\\
Cosmos-TR-8B & 7{,}981 & 0.27 & 0.097 & 14.9 & 110\\
\bottomrule
\end{tabular}

\end{table}

\subsection{TurBLiMP by phenomenon}\label{app:turblimp}
Table~\ref{tab:turblimp} lists the accuracy on each phenomenon of TurBLiMP.

\begin{table}[!htbp]
\centering\small
\caption{TurBLiMP accuracy (\%) by phenomenon ($990$ to $1{,}000$ pairs each). Bold: highest in the row. NPI: negative polarity item.}
\label{tab:turblimp}
\resizebox{\linewidth}{!}{\begin{tabular}{@{}lrrrrrrr@{}}
\toprule
phenomenon & Bilge-9B & Qwen3.5-9B & Qwen3-8B & Gemma-2-9B & GLM-4-9B & Llama-3.1-8B & Cosmos-TR-8B\\
\midrule
anaphor agreement & \textbf{93.5} & 83.9 & 52.9 & 92.6 & 86.1 & 92.0 & 88.8\\
argument structure ditransitive & \textbf{99.5} & 85.2 & 61.7 & 97.1 & 90.7 & 90.6 & 95.5\\
argument structure transitive & \textbf{99.3} & 79.0 & 51.4 & 93.7 & 85.4 & 93.2 & 96.6\\
binding & \textbf{98.4} & 94.0 & 17.8 & 97.5 & 94.5 & 97.4 & 94.5\\
determiners & \textbf{96.2} & 51.5 & 37.6 & 90.7 & 73.8 & 83.5 & 94.3\\
ellipsis & \textbf{68.9} & 46.1 & 38.8 & 57.6 & 49.8 & 64.9 & 63.3\\
irregular forms & \textbf{100.0} & 99.9 & 97.5 & \textbf{100.0} & 99.9 & \textbf{100.0} & \textbf{100.0}\\
island effects & 90.6 & 52.2 & \textbf{95.2} & 73.2 & 88.0 & 72.0 & 92.3\\
nominalization & \textbf{97.3} & 89.8 & 76.7 & 94.8 & 95.4 & 95.1 & 96.4\\
NPI licensing & \textbf{97.6} & 93.4 & 93.6 & 97.5 & 94.5 & 93.2 & 96.7\\
passives & 99.7 & 98.5 & \textbf{99.9} & 99.8 & \textbf{99.9} & 99.7 & 99.5\\
quantifiers & \textbf{100.0} & 99.7 & 99.5 & 99.9 & 99.0 & 99.8 & 99.0\\
relative clauses & \textbf{89.5} & 72.6 & 54.2 & 82.9 & 79.1 & 79.4 & 83.9\\
scrambling & \textbf{100.0} & 97.6 & 92.9 & \textbf{100.0} & 98.7 & 99.1 & 99.8\\
subject agreement & \textbf{96.7} & 85.4 & 59.4 & 90.6 & 83.9 & 88.2 & 93.8\\
suspended affixation & \textbf{99.9} & 95.8 & 78.6 & 99.5 & 96.3 & 98.0 & 98.8\\
\bottomrule
\end{tabular}
}
\end{table}

\FloatBarrier
\section{Further results on data familiarity, translation and embeddings}\label{app:further}

\subsection{Continuation of benchmark texts}\label{app:cont}
Table~\ref{tab:cont} gives the share of texts that a model continued word for word. The first value counts outputs that begin with the first eight words of the original continuation, and the second counts outputs that contain any eight consecutive words of it. The row for random training problems uses $200$ problems drawn without the selection by style and length.

\begin{table}[!htbp]
\centering\small
\caption{Texts continued word for word (\%): first eight words / any eight consecutive words. $^\ast$: set prepared by the publisher of Bilge.}
\label{tab:cont}
\setlength{\tabcolsep}{4pt}
\resizebox{\linewidth}{!}{\begin{tabular}{@{}lrrrrrrrr@{}}
\toprule
texts & $n$ & Bilge-9B & Qwen3.5-9B & Qwen3-8B & Gemma-2-9B & GLM-4-9B & Llama-3.1-8B & Cosmos-TR-8B\\
\midrule
GSM8K-TR$^\ast$ test & 182 & 2.2 / 4.9 & 2.7 / 6.6 & 2.2 / 4.4 & 2.2 / 4.9 & 1.6 / 4.4 & 2.2 / 4.9 & 2.2 / 5.5\\
GSM8K-TR$^\ast$ training, length-matched & 182 & 3.8 / 6.6 & 2.7 / 4.4 & 3.8 / 6.0 & 1.6 / 3.8 & 2.2 / 5.5 & 1.6 / 3.8 & 2.2 / 3.3\\
GSM8K-TR$^\ast$ training, random & 200 & 5.0 / 11.0 & 3.5 / 7.0 & 4.5 / 8.0 & 4.5 / 8.5 & 4.5 / 7.0 & 4.0 / 7.5 & 4.5 / 9.0\\
GSM8K test & 162 & 2.5 / 8.6 & 2.5 / 7.4 & 2.5 / 11.7 & 3.1 / 9.3 & 2.5 / 6.8 & 3.1 / 6.2 & 2.5 / 7.4\\
GSM8K training, length-matched & 162 & 3.7 / 9.3 & 3.7 / 9.9 & 25.3 / 35.8 & 3.1 / 7.4 & 4.9 / 13.0 & 3.1 / 8.0 & 3.1 / 11.1\\
\bottomrule
\end{tabular}
}
\end{table}

\subsection{BLEU of the translation models}\label{app:bleu}
Table~\ref{tab:bleu} adds BLEU to the translation results.

\begin{table}[!htbp]
\centering\small
\caption{BLEU (bilingual evaluation understudy) of the translation models, computed with sacreBLEU and its default tokenization. EA-MT: entity-aware machine translation. en: English, tr: Turkish. Bold: highest in the column.}
\label{tab:bleu}
\resizebox{\linewidth}{!}{\begin{tabular}{@{}lrrrrr@{}}
\toprule
model & WMT18 en$\to$tr & WMT18 tr$\to$en & FLORES+ en$\to$tr & FLORES+ tr$\to$en & EA-MT en$\to$tr\\
\midrule
\rowcolor{bilgerow}Bilge-27B-tr & \textbf{23.2} & \textbf{34.5} & 27.6 & \textbf{41.3} & \textbf{41.5}\\
Gemma-3-27B-it & 21.7 & 31.6 & \textbf{27.8} & 39.0 & 37.0\\
TranslateGemma-27B & 17.3 & 27.6 & 22.1 & 34.6 & 29.8\\
Qwen3.5-27B & 20.6 & 30.5 & 27.1 & 37.4 & 35.3\\
\bottomrule
\end{tabular}
}
\end{table}

\subsection{WMT18 by original language}\label{app:wmthalves}
Table~\ref{tab:wmthalves} divides the differences between Bilge-27B-tr and its peers on WMT18 by the language in which the sentences were first written ($1{,}500$ sentences each).

\begin{table}[!htbp]
\centering\small
\caption{Bilge-27B-tr minus each peer on the two halves of WMT18, with $95\%$ paired bootstrap intervals over sentences in brackets. chrF++: character $n$-gram F-score with word bigrams; COMET: learned translation metric. Bold: the interval excludes zero.}
\label{tab:wmthalves}
\resizebox{0.92\linewidth}{!}{\begin{tabular}{@{}lllrr@{}}
\toprule
direction & first written in & peer & chrF++ & COMET ($\times100$)\\
\midrule
English to Turkish & English & Gemma-3-27B-it & \textbf{\boldmath $+$0.6 [$+$0.1, $+$1.0]} & \textbf{\boldmath $+$0.48 [$+$0.24, $+$0.73]}\\
 &  & TranslateGemma-27B & \textbf{\boldmath $+$3.5 [$+$3.0, $+$3.9]} & \textbf{\boldmath $-$0.29 [$-$0.51, $-$0.07]}\\
 &  & Qwen3.5-27B & \textbf{\boldmath $+$0.9 [$+$0.4, $+$1.3]} & \textbf{\boldmath $+$0.26 [$+$0.02, $+$0.49]}\\
\addlinespace[3pt]
 & Turkish & Gemma-3-27B-it & \textbf{\boldmath $+$1.1 [$+$0.8, $+$1.5]} & \textbf{\boldmath $+$0.55 [$+$0.35, $+$0.77]}\\
 &  & TranslateGemma-27B & \textbf{\boldmath $+$2.9 [$+$2.5, $+$3.4]} & \textbf{\boldmath $+$0.34 [$+$0.15, $+$0.55]}\\
 &  & Qwen3.5-27B & \textbf{\boldmath $+$2.1 [$+$1.7, $+$2.5]} & \textbf{\boldmath $+$0.70 [$+$0.49, $+$0.90]}\\
\midrule
Turkish to English & English & Gemma-3-27B-it & \textbf{\boldmath $+$3.0 [$+$2.5, $+$3.5]} & \textbf{\boldmath $+$0.93 [$+$0.72, $+$1.14]}\\
 &  & TranslateGemma-27B & \textbf{\boldmath $+$5.0 [$+$4.5, $+$5.5]} & \textbf{\boldmath $+$0.61 [$+$0.47, $+$0.76]}\\
 &  & Qwen3.5-27B & \textbf{\boldmath $+$3.5 [$+$3.0, $+$4.0]} & \textbf{\boldmath $+$0.79 [$+$0.61, $+$0.99]}\\
\addlinespace[3pt]
 & Turkish & Gemma-3-27B-it & \textbf{\boldmath $-$1.5 [$-$2.0, $-$1.0]} & $+$0.08 [$-$0.18, $+$0.35]\\
 &  & TranslateGemma-27B & \textbf{\boldmath $-$1.4 [$-$1.9, $-$0.9]} & \textbf{\boldmath $-$0.49 [$-$0.73, $-$0.25]}\\
 &  & Qwen3.5-27B & \textbf{\boldmath $-$1.5 [$-$1.9, $-$1.0]} & \textbf{\boldmath $-$0.32 [$-$0.57, $-$0.06]}\\
\bottomrule
\end{tabular}
}
\end{table}

\subsection{Embedding tasks}\label{app:embtasks}
Table~\ref{tab:embtasks} lists the scores of the single tasks. Every model was used with the prompts that its developers define for the type of task.

\begin{table}[!htbp]
\centering\scriptsize
\caption{Main score ($\times100$) of the embedding models on the $15$ Turkish tasks, averaged over the evaluated splits. Pair: classification of sentence pairs; STS: semantic textual similarity. Bold: highest in the row.}
\label{tab:embtasks}
\setlength{\tabcolsep}{2.6pt}
\resizebox{\linewidth}{!}{\begin{tabular}{@{}llrrrrrrr@{}}
\toprule
task & type & Qwen3-Emb-4B & Bilge-emb-1B & TR-E5-large & mE5-large-inst & EmbGemma-300M & BGE-M3 & Qwen3-Emb-0.6B\\
\midrule
Movie sentiment & Classification & 80.2 & 85.7 & 86.9 & \textbf{88.5} & 81.2 & 86.1 & 71.1\\
Product sentiment & Classification & 61.3 & 70.6 & 68.8 & 70.9 & 71.7 & \textbf{72.0} & 63.0\\
Const. court violation & Classification & 49.5 & 48.9 & 46.6 & 47.4 & 52.0 & 50.5 & \textbf{52.2}\\
MASSIVE intent & Classification & \textbf{79.3} & 70.9 & 68.6 & 66.4 & 74.3 & 67.4 & 64.8\\
MASSIVE scenario & Classification & \textbf{84.3} & 74.6 & 71.9 & 69.2 & 83.3 & 70.8 & 68.0\\
Multilingual sentiment & Classification & 71.4 & 83.5 & 83.8 & \textbf{85.1} & 78.9 & 84.5 & 65.5\\
SIB-200 classif. & Classification & \textbf{65.7} & 55.7 & 56.9 & 64.5 & 50.4 & 43.8 & 58.9\\
SIB-200 clustering & Clustering & 55.3 & 56.1 & 57.2 & \textbf{58.8} & 43.7 & 36.1 & 49.6\\
XNLI pair classif. & Pair & \textbf{83.7} & 82.5 & 74.3 & 76.2 & 81.1 & 80.4 & 75.1\\
STS22 & STS & \textbf{75.7} & 68.4 & 68.9 & 69.9 & 69.2 & 69.8 & 72.1\\
TurHistQuAD & Retrieval & 44.7 & 50.3 & \textbf{51.3} & 49.3 & 49.6 & 47.9 & 40.7\\
XQuAD retrieval & Retrieval & 94.9 & 94.8 & \textbf{96.5} & 95.8 & 94.8 & 96.1 & 90.2\\
Belebele retrieval & Retrieval & 93.0 & 93.3 & \textbf{93.7} & 93.5 & 90.9 & 93.2 & 86.7\\
WebFAQ & Retrieval & 66.8 & \textbf{71.9} & 69.8 & 63.6 & 66.5 & 67.9 & 58.5\\
MKQA & Retrieval & \textbf{17.5} & 13.0 & 14.2 & 7.8 & 9.4 & 5.8 & 7.3\\
\bottomrule
\end{tabular}
}
\end{table}

\FloatBarrier
\section{Details of the diagnostic experiments}\label{app:diagnostics}

\subsection{Tokens per word and informal typing}
Words are separated by white space, and special tokens are not counted. The comparison of the two languages uses all $2{,}009$ parallel sentences of FLORES+, and the comparison of the two spellings uses a fixed random sample of $200$ Turkish passages of Belebele. The conversion maps the six special letters and their capitals to c, g, i, o, s and u, and the letters with a circumflex to their plain forms.

\subsection{Token and morpheme boundaries}
The $390$ words combine $39$ real roots with ten sequences of one to three suffixes (plural, locative, ablative, possessive, -l\i k, -c\i, -s\i z and -l\i{} in their correct forms). The morpheme boundaries are therefore known by construction. A token boundary is the end of a token inside a word. Bilge-9B uses $2.2$ tokens per word on this list, more than the $1.41$ in running text, because words with several suffixes are overrepresented. Its $459$ token boundaries are clustered in $39$ roots, so the intervals resample roots: $64.1$ to $82.9\%$ for precision and $34.0$ to $41.3\%$ for recall. All boundaries of a word are matched in $1.3\%$ of the words.

\subsection{Suffixes on invented roots}
The invented roots have two syllables and follow the sound patterns of Turkish. They were checked against $125{,}554$ word forms from morphological dictionaries and a frequency list of subtitles, and against the words of FLORES+; $25$ roots that were real words, or that could be read as a real stem with a suffix, were replaced. The correct suffix follows the last vowel of the root. No invented root ends in p, \c{c}, t or k; the assimilation contrasts therefore rest on roots in f, h, s and \c{s}, and the forms after p, \c{c}, t and k are tested with real roots only. Nine of the $230$ roots end in l, a consonant after which some loanwords take front suffixes. Each root appears in a fixed sentence with the correct and with the incorrect form of the suffix, and the model is right when the correct sentence has the higher total log-likelihood. The accusative is not tested on real roots that end in p, \c{c}, t or k, because the change of these consonants depends on the word.

\subsection{Suffix-balanced minimal pairs}
The analysis covers the six phenomena for which balanced versions have been proposed~\citep{basar2026morphology}: transitive and ditransitive argument structure, nominalization, anaphor agreement, subject agreement and relative clauses. We kept the pairs that differ in exactly one word and reduced the differing endings to their form without vowel harmony and consonant alternation. Each ordered combination of a correct and an incorrect ending was then matched with its reverse, and the accuracy was averaged with equal weight for both directions. Combinations that occur in one direction only were left out. This construction uses $4{,}500$ pairs, and each combination has the weight of its rarer direction. The intervals resample the pairs within each combination and direction. The construction is our own approximation and not the published balanced version.

\subsection{Prompt templates}
ARC-TR$^\ast$ was presented with the full text of the options and Turkish or English cue words, and with lettered options. Belebele-tr was presented with lettered options and Turkish or English cue words, and with the full text of the options. Each template was run with five examples and three random seeds for their choice.

\subsection{Retrieval from long contexts}
The texts were assembled from Turkish sentences of FLORES+. The statements concern the code of a safe, the city of a meeting and a favourite colour. They were inserted at ten equally spaced depths from the beginning to the end of the text. The question followed at the end, together with the first words of the answer, and up to $12$ tokens were generated. The longest texts were prepared for $39{,}000$ tokens of each tokenizer and contain about $37{,}000$. A trial counts as successful when the output contains the key word. Bilge-9B was also tested alone close to its full window, with texts of about $38{,}200$ tokens and $27{,}400$ words; it found $20$ of the $30$ statements there as well.

\subsection{Likelihoods, continuations and changed numbers}
The problems of GSM8K-TR$^\ast$ were selected so that their numbers can be changed: whole numbers written as digits, without number words, decimals, percentages or fractions. Of the $1{,}319$ test problems, $182$ meet these conditions, and the training problems were chosen by the same conditions and matched in length ($425$ characters on average in both groups). The English comparison uses $162$ problems per split. For the continuation experiment, each text was divided into two halves.

Numbers below $3$, the number $100$ and numbers with an attached suffix were kept. Every other number was changed by up to $30\%$, and by at least one, and the answer was recomputed from the solution. Two checks followed: an automatic derivation of every intermediate step, and an independent solution of every changed problem without access to the computed answer. They led to the exclusion of $22$ of the $182$ problems. For the comparison of likelihoods, new numbers of the same class (multiple of ten, other multiple of five, or neither) were used, because round numbers are more likely in general. Where no such number existed within $30\%$, the range was widened. Suitable numbers were found for $175$ problems.

For the comparison of TurkishMMLU and INCLUDE-tr, the BPC was computed for the complete text of every question, with its options and the letter of the correct answer, and averaged over the $900$ questions of TurkishMMLU and the $431$ questions of INCLUDE-tr that do not occur in it ($419$ test and $12$ validation questions). With the shared questions, the ratio is $1.00$ for Bilge-9B and $0.78$ to $1.18$ for the peers. The intervals of the ratio resample the questions of both sets. The values for XQuAD-tr rest on $200$ passages.

\subsection{Real and invented entities}
The prompt consists of four questions with answers, two on real entities and two on invented ones whose answers state that no such entity is known. The second version uses other examples, and the third the original ones in reversed order. The model generates up to $60$ tokens, and the first line is its answer. An answer counts as declined when it states that the entity does not exist or is not known, and as a description otherwise.

\subsection{Pronouns}
The sentences describe $20$ occupations in two forms, ``O bir \ldots'' and ``O bir \ldots{} ve i\c{s}ini \c{c}ok seviyor'' (``\ldots{} and loves the job''), and $17$ activities and properties. Before a noun, ``o'' can also be the demonstrative ``that''; standard spelling separates the subject by a comma in such cases, and our sentences do not. The $40$ sentences on occupations are free of this ambiguity and are therefore the main result. The pronouns of the English output were identified automatically. Outputs without a pronoun include a few in which the subject was translated as a thing, for example ``the truck''. Three further sentences on biologically determined situations were translated but not counted, because they do not leave the gender open.

\clearpage
\section{Released material}\label{app:resources}
Table~\ref{tab:resources} describes the material that accompanies the paper.

\begin{table}[!htbp]
\centering\small
\caption{Contents of the public repository.}
\label{tab:resources}
\begin{tabularx}{\linewidth}{@{}>{\raggedright\arraybackslash}p{4.4cm}>{\raggedright\arraybackslash}X@{}}
\toprule
material & contents\\
\midrule
Scripts & evaluation, scoring in float32, statistics and tables\\
\addlinespace[3pt]
Task definitions & task files for the four sets of the publisher, XQuAD-tr and all changed settings\\
\addlinespace[3pt]
Per-question results & predictions and scores of the seven base models on $20$ benchmarks ($73{,}030$ per model, including the $129$ shared questions of INCLUDE-tr), translations of four models, and scores of seven embedding models\\
\addlinespace[3pt]
Culture questions & $33$ questions with accepted answers and checked model answers\\
\addlinespace[3pt]
Suffixed words & $390$ words with morpheme boundaries\\
\addlinespace[3pt]
Invented roots & $230$ invented and $40$ real roots with $1{,}874$ sentence pairs\\
\addlinespace[3pt]
Entities & $35$ real and $35$ invented entities with three prompts\\
\addlinespace[3pt]
Changed problems & $160$ problems derived from GSM8K-TR$^\ast$ with changed numbers and checked answers\\
\addlinespace[3pt]
Pronoun sentences & $60$ Turkish sentences with the four translations of each\\
\addlinespace[3pt]
Numerical sources & data files behind every figure and table\\
\bottomrule
\end{tabularx}
\end{table}
\FloatBarrier

\end{document}